%% file: main.tex
\makeatletter
\def\input@path{{./}{sections/}{figures/}{tables/}}
\makeatother
\documentclass[10pt,twocolumn,letterpaper]{article}
\ifdefined\pdfsuppressptexinfo\pdfsuppressptexinfo=-1\fi%
\usepackage[pagenumbers]{cvpr}

\usepackage{microtype}
\usepackage{graphicx}
\graphicspath{{./}{figures/}}
\usepackage{subcaption}
\usepackage{booktabs}
\usepackage{multirow}
\usepackage{longtable}
\usepackage{array}
\usepackage{capt-of}
\usepackage{placeins}
\usepackage{amsmath,amssymb,mathtools,amsthm,bm}
\usepackage{xcolor}
\usepackage{colortbl}
\usepackage{algorithm}
\usepackage{algorithmic}
\usepackage{tikz}
\usetikzlibrary{arrows.meta,positioning,fit,calc}
\usepackage{pgfplots}
\pgfplotsset{compat=1.18}
\definecolor{cvprblue}{rgb}{0.21,0.49,0.74}
\usepackage[pagebackref,breaklinks,colorlinks,allcolors=cvprblue]{hyperref}
\usepackage[capitalize,noabbrev]{cleveref}
\hypersetup{pdftitle={You Only Dream Once: Checking Where Imagination Errors Differ in World-Model Planning},pdfauthor={Bo Yan, Qi Zhang, Ziwen Kan, Zhen Tan, Tianlong Chen, Song Wang}}
\newcommand{\rthree}[1]{\pgfmathprintnumber[fixed,precision=3,fixed zerofill]{#1}}
\newcommand{\rone}[1]{\pgfmathprintnumber[fixed,precision=1,fixed zerofill]{#1}}
\newcommand{\pctz}[1]{\pgfmathparse{100*#1}\pgfmathprintnumber[fixed,precision=0]{\pgfmathresult}}

\providecommand{\theHalgorithm}{\arabic{algorithm}}

\theoremstyle{plain}
\newtheorem{theorem}{Theorem}
\newtheorem{proposition}[theorem]{Proposition}
\newtheorem{lemma}[theorem]{Lemma}
\newtheorem{corollary}[theorem]{Corollary}
\theoremstyle{definition}

\newcommand{\R}{\mathbb{R}}
\newcommand{\E}{\mathbb{E}}
\newcommand{\ours}{YODO}
\newcommand{\dmark}{}%

\input{numbers}
\definecolor{oursc}{RGB}{213,94,0}
\definecolor{randc}{RGB}{110,110,110}
\definecolor{diskc}{RGB}{0,114,178}
\definecolor{oursbg}{RGB}{252,234,222}

\def\confName{CVPR}
\def\confYear{2027}

\title{You Only Dream Once: Checking Where Imagination Errors Differ in World-Model Planning}
\author{
Bo Yan$^{1}$\quad Qi Zhang$^{2}$\quad Ziwen Kan$^{1}$\quad Zhen Tan$^{3}$\quad Tianlong Chen$^{4}$\quad Song Wang$^{1}$\\[4pt]
$^{1}$University of Central Florida\quad $^{2}$Independent Researcher\quad $^{3}$Stevens Institute of Technology\\
$^{4}$University of North Carolina at Chapel Hill\\[2pt]
{\tt\small bo.yan@ucf.edu, owl.zqq@gmail.com, ziwen.kan@ucf.edu,}\\
{\tt\small ztan12@stevens.edu, tianlong@cs.unc.edu, song.wang@ucf.edu}
}

\begin{document}
\maketitle

\input{00_abstract}
\begin{figure}[t]
\centering
\includegraphics[width=\columnwidth]{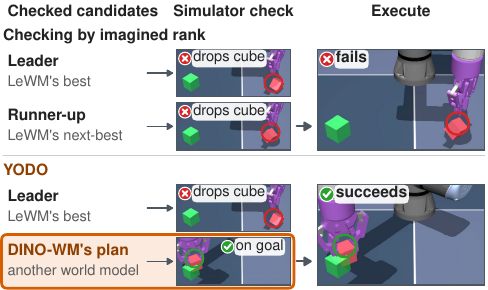}
\caption[Checking candidates ranked by imagination repeats the leader's failure, and YODO checks a candidate from another source]{\input{figures/fig_teaser_caption}}
\label{fig:teaser}
\end{figure}
\input{01_introduction}
\input{06_related}
\begin{figure*}[t]
\centering
\includegraphics[width=0.92\textwidth]{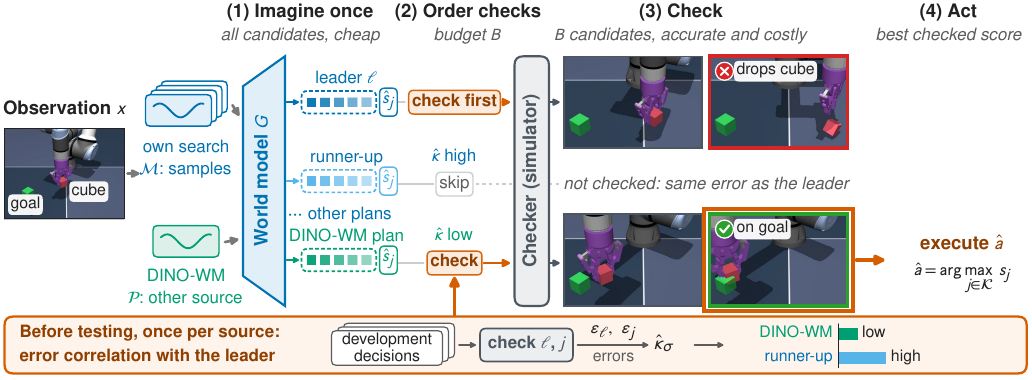}
\caption[YODO imagines every candidate once, checks the leader first and gives the remaining checks to sources in order of increasing error correlation]{\input{figures/fig_method_caption}}
\label{fig:method}
\end{figure*}
\input{02_setting}
\input{04_method}

\input{03_theory}
\input{05_experiments}

\input{07_conclusion}
\FloatBarrier

\input{08_llm_usage}

{
\small
\bibliographystyle{ieeenat_fullname}
\bibliography{refs}
}

\clearpage
\appendix
\setcounter{figure}{0}\setcounter{table}{0}\setcounter{theorem}{0}\setcounter{equation}{0}
\renewcommand{\thefigure}{S\arabic{figure}}\renewcommand{\theHfigure}{S\arabic{figure}}
\renewcommand{\thetable}{S\arabic{table}}\renewcommand{\theHtable}{S\arabic{table}}
\renewcommand{\thetheorem}{S\arabic{theorem}}\renewcommand{\theHtheorem}{S\arabic{theorem}}
\renewcommand{\theequation}{S\arabic{equation}}\renewcommand{\theHequation}{S\arabic{equation}}
\onecolumn
\begin{center}{\Large\bfseries Supplementary Material}\end{center}
\input{A_independence}
\input{D_algorithms}
\input{B_protocols}
\input{F_results}
\input{H_related}
\end{document}

%% file: numbers.tex
\newcommand{\mechEightWorlds}{8} %
\newcommand{\mechTrustAllSmallFirstDrop}{7.3} %
\newcommand{\mechTrustDraftOnlyFirstDrop}{15.0} %
\newcommand{\evBaseNone}{246} %
\newcommand{\evBaseRandOne}{288} %
\newcommand{\evBaseSlOne}{375} %
\newcommand{\evBaseAll}{418} %
\newcommand{\evBaseDedupROne}{351} %
\newcommand{\evHoldNone}{226} %
\newcommand{\evHoldRandOne}{319} %
\newcommand{\evHoldSlOne}{374} %
\newcommand{\evHoldAll}{418} %
\newcommand{\evHoldDedupROne}{353} %
\newcommand{\evNoisyNone}{196} %
\newcommand{\evNoisyRandOne}{295} %
\newcommand{\evNoisySlOne}{360} %
\newcommand{\evNoisyAll}{419} %
\newcommand{\evNoisyDedupROne}{348} %
\newcommand{\evBaseRecRandOne}{0.24} %
\newcommand{\evBaseRecSlOne}{0.75} %
\newcommand{\evBaseRecDedupROne}{0.61} %
\newcommand{\evHoldRecRandOne}{0.48} %
\newcommand{\evHoldRecSlOne}{0.77} %
\newcommand{\evHoldRecDedupROne}{0.66} %
\newcommand{\evNoisyRecRandOne}{0.44} %
\newcommand{\evNoisyRecSlOne}{0.74} %
\newcommand{\evNoisyRecDedupROne}{0.68} %
\newcommand{\evSumRecRandOnePct}{45} %
\newcommand{\evSumRecRandTwoPct}{62} %
\newcommand{\evSumRecSlOnePct}{74} %
\newcommand{\evSumRecDedupROnePct}{69} %
\newcommand{\evBaseSlOneVsDedupROneGain}{34} %
\newcommand{\evBaseSlOneVsDedupROneLoss}{10} %
\newcommand{\evHoldSlOneVsDedupROneGain}{31} %
\newcommand{\evHoldSlOneVsDedupROneLoss}{10} %
\newcommand{\evNoisySlOneVsDedupROneGain}{29} %
\newcommand{\evNoisySlOneVsDedupROneLoss}{17} %
\newcommand{\evCheckShareOne}{12.5} %
\newcommand{\geoNone}{331} %
\newcommand{\geoRandOne}{354} %
\newcommand{\geoRandTwo}{377} %
\newcommand{\geoAll}{418} %
\newcommand{\compCgns}{280} %
\newcommand{\compIgn}{280} %
\newcommand{\compCalls}{400} %
\newcommand{\oursCalls}{32} %
\newcommand{\instrCgnsNone}{329} %
\newcommand{\geoNoneLo}{325} %
\newcommand{\geoNoneHi}{331} %
\newcommand{\evNoneRerunLo}{225} %
\newcommand{\evNoneRerunHi}{246} %
\newcommand{\fidCgnsAll}{291} %
\newcommand{\fidCgnsShufAll}{361} %
\newcommand{\menuEightyNone}{340} %
\newcommand{\geoSlOne}{374} %
\newcommand{\geoSlOneChecks}{1.7} %
\newcommand{\geoPropLeadPct}{31} %
\newcommand{\oursNoiseOne}{379} %
\newcommand{\oursNoiseFour}{372} %
\newcommand{\oursNoiseSixteen}{359} %
\newcommand{\dinoCands}{768} %
\newcommand{\dinoDecisions}{48} %
\newcommand{\compCgnsSec}{1{,}230} %
\newcommand{\compIgnSec}{858} %
\newcommand{\compSteps}{46{,}200--49{,}620} %
\newcommand{\costBreakOne}{8} %
\newcommand{\costFreeChecksOne}{6} %
\newcommand{\costBreakTwo}{11} %
\newcommand{\costFreeChecksTwo}{6} %
\newcommand{\tdScriptAlone}{52} %
\newcommand{\tdPriorAlone}{93} %
\newcommand{\tdNone}{95} %
\newcommand{\tdOfficial}{95} %
\newcommand{\mwScriptNoise}{1.5}\newcommand{\mwScriptDev}{6}\newcommand{\mwNoneDev}{7} %
\newcommand{\srMseLo}{1.6}\newcommand{\srMseHi}{4.1} %
\newcommand{\tdcNone}{88} %
\newcommand{\tdcSlTwoRec}{99} %
\newcommand{\dtOrdLo}{0.88}\newcommand{\dtOrdHi}{0.95} %
\renewcommand{\tdNone}{80} %
\renewcommand{\tdOfficial}{76} %
\renewcommand{\tdScriptAlone}{43} %
\renewcommand{\tdPriorAlone}{74} %
\renewcommand{\tdcNone}{70} %
\renewcommand{\tdcSlTwoRec}{99} %
\newcommand{\tdEEps}{323}\newcommand{\tdOEps}{164}\newcommand{\tdcEps}{164} %
\newcommand{\indShareTDRun}{15}%
\newcommand{\indShareTDRand}{10}%
\newcommand{\indShareTDScr}{64}%
\newcommand{\indShareTDPri}{57}%
\newcommand{\indShareJWRun}{15}%
\newcommand{\indShareJWRand}{19}%
\newcommand{\rereadOneMinusZetaMax}{\ensuremath{7.6\times10^{-4}}}%
\newcommand{\rereadOneMinusZetaMin}{\ensuremath{7.8\times10^{-6}}}%
\newcommand{\rereadFirstStepLo}{0.044}%
\newcommand{\rereadFirstStepHi}{0.054}%
\newcommand{\rereadDecisions}{47{,}925}%
\newcommand{\swFirstGainLo}{15}%
\newcommand{\swFirstGainHi}{35}%
\newcommand{\swRereadMaxAbs}{8}%
\newcommand{\wallAll}{34}%
\newcommand{\wallSrcTwo}{35}%
\newcommand{\wallEps}{50}%
\newcommand{\wallDevStarts}{16}%
\newcommand{\wallNoiseAmp}{3.0}%
\newcommand{\ssAnnealLo}{85}%
\newcommand{\ssAnnealHi}{104}%
\newcommand{\ssDiffLo}{685}%
\newcommand{\ssDiffHi}{696}%
\newcommand{\ssAnnealSteps}{65{,}568}%
\newcommand{\ssDiffSteps}{409{,}600}%
\newcommand{\ssMemGB}{0.3}%
\newcommand{\tdESlTwoVsDedupTwoGain}{84}%
\newcommand{\tdESlTwoVsDedupTwoLoss}{30}%
\newcommand{\tdcDedupTwoRec}{27}%
\newcommand{\wallCemHorizon}{6}%
\newcommand{\wallCemIters}{30}%
\newcommand{\wallCemSamples}{300}%
\newcommand{\wallCemElites}{10}%
\newcommand{\wallExecActions}{6}%
\newcommand{\wallMppiIters}{15}%
\newcommand{\wallMppiSamples}{300}%
\newcommand{\wallTestSeedLo}{124}%
\newcommand{\wallTestSeedHi}{133}%
\newcommand{\wallTestPerSeed}{5}%
\newcommand{\wallDevSeed}{123}%
\newcommand{\wallDevEpLo}{0}%
\newcommand{\wallDevEpHi}{15}%
\newcommand{\wallDevAmps}{0, 0.5, 1, 1.5, 2 and 3}%
\newcommand{\wallDevSucc}{16, 16, 16, 15, 13 and 8}%
\newcommand{\wallRollPerStart}{9{,}030}%
\newcommand{\wallRollTwoPerStart}{13{,}545}%
\newcommand{\wallExtraRollPct}{50}%
\newcommand{\wallChecksPerStart}{3}%
\newcommand{\wallHashMeasure}{d2d55fc2}%
\newcommand{\wallHashHooks}{33a4a4c8}%
\newcommand{\wallHashLauncher}{c6958c2b}%
\newcommand{\wallHashNoise}{6e943465}%
\newcommand{\wallSuccRadius}{4.5}%
\newcommand{\keyTestCount}{20}%
\newcommand{\keyCombosIdentical}{0}%
\newcommand{\keyCombosTotal}{80}%
\newcommand{\keyCoincideDevTest}{0.0052}%
\newcommand{\keyCoincideTestTest}{0.0064}%
\newcommand{\twKapTDScr}{0.66}%
\newcommand{\twKapTDPri}{0.74}%
\newcommand{\twKapTDRun}{0.985}%
\newcommand{\twKapTDRand}{0.988}%
\newcommand{\twKapJWRun}{0.991}%
\newcommand{\twKapJWRand}{0.981}%
\newcommand{\qualWallGain}{5}
\newcommand{\qualWallSwap}{4}
\newcommand{\pushReadLeaders}{48}
\newcommand{\msEps}{200}
\newcommand{\msPropAlone}{0} %
\newcommand{\lwPYodo}{146} %
\newcommand{\lwCYodo}{117} %
\newcommand{\lwEps}{150} %
\newcommand{\lwPDevSameDec}{158} %
\newcommand{\alDevProp}{50}
\providecommand{\twinFormalPhysicalTenViewOneOursSuccess}{377} %
\providecommand{\twinFormalPhysicalTenViewOneRandomSuccess}{355} %
\providecommand{\twinFormalPhysicalThirtyViewOneOursSuccess}{363} %
\providecommand{\twinFormalPhysicalThirtyViewOneRandomSuccess}{343} %
\providecommand{\twinFormalStateNoiseOneViewOneOursSuccess}{381} %
\providecommand{\twinFormalStateNoiseOneViewOneRandomSuccess}{332} %
\providecommand{\twinFormalPhysicalTenViewOneOursPct}{78.5}%
\providecommand{\twinFormalPhysicalTenViewOneRandomPct}{74.0}%
\providecommand{\twinFormalPhysicalThirtyViewOneOursPct}{75.6}%
\providecommand{\twinFormalPhysicalThirtyViewOneRandomPct}{71.5}%
\providecommand{\twinFormalStateNoiseOneViewOneOursPct}{79.4}%
\providecommand{\twinFormalStateNoiseOneViewOneRandomPct}{69.2}%
\newcommand{\nwmFiveImagGainCm}{1.9}%
\newcommand{\nwmFiveRandGainCm}{1.5}%
\newcommand{\nwmFivePlannerGainCm}{4.5}%
\newcommand{\nwmFiveFortyThreeOneImaginedLowSeg}{-3.919354} %
\newcommand{\nwmFiveFortyThreeOneImaginedHighSeg}{-0.178220} %
\newcommand{\nwmFiveFortyThreeOneRandomLowSeg}{-2.727957} %
\newcommand{\nwmFiveFortyThreeOneRandomHighSeg}{-0.335425} %
\newcommand{\nwmFiveFortyThreeOneRerankLowSeg}{-3.991442} %
\newcommand{\nwmFiveFortyThreeOneRerankHighSeg}{-0.118719} %
\newcommand{\nwmFiveFortyThreeOnePlannerLowSeg}{-6.700020} %
\newcommand{\nwmFiveFortyThreeOnePlannerHighSeg}{-2.563824} %
\providecommand{\wallAll}{}
\renewcommand{\wallAll}{102}%
\providecommand{\wallSrcTwo}{}
\renewcommand{\wallSrcTwo}{108}%
\providecommand{\wallEps}{}
\renewcommand{\wallEps}{150}%
\providecommand{\wallDevStarts}{}
\renewcommand{\wallDevStarts}{16}%
\providecommand{\wallNoiseAmp}{}
\renewcommand{\wallNoiseAmp}{3.0}%
\providecommand{\wallExtraRollPct}{}
\renewcommand{\wallExtraRollPct}{50}%
\providecommand{\wallRollPerStart}{}
\renewcommand{\wallRollPerStart}{9{,}030}%
\providecommand{\wallRollTwoPerStart}{}
\renewcommand{\wallRollTwoPerStart}{13{,}545}%
\providecommand{\qualWallGain}{}
\renewcommand{\qualWallGain}{15}%
\providecommand{\qualWallSwap}{}
\renewcommand{\qualWallSwap}{12}%
\renewcommand{\wallTestSeedHi}{153}%
\newcommand{\msTwXaPhysThirtyYodoPct}{68.5} %
\newcommand{\msTwXaPhysThirtyRandPct}{53.5} %
\newcommand{\tdTimeEYodoMs}{485}
\newcommand{\tdTimeENoneMs}{426}
\newcommand{\tdTimeEAllMs}{673}
\newcommand{\tdTimeECheckMs}{9}
\newcommand{\tdTimeEImagineMs}{322}
\newcommand{\evBaseSlOneSameProg}{371}
\newcommand{\lwRYodo}{148} %
\newcommand{\msKapXaHold}{0.887}%
\newcommand{\msKapXaRun}{0.998}%
\newcommand{\nwmPaperRpe}{0.3488}
\newcommand{\nwmSearchTwoRpe}{0.3546}
\newcommand{\nwmYodoTwoRpe}{0.2952}
\newcommand{\nwmYodoTwoVsSearchBetter}{36}
\newcommand{\nwmPositions}{54}
\newcommand{\nwmDistinctRecordings}{35}
\newcommand{\nwmPaperAteCm}{27.9}  %
\newcommand{\nwmAloneAteCm}{28.2}  %
\newcommand{\nwmSearchOneAteCm}{29.0}  %
\newcommand{\nwmSearchTwoAteCm}{29.3}  %
\newcommand{\nwmSearchFourAteCm}{29.7}  %
\newcommand{\nwmRandOneAteCm}{29.5}  %
\newcommand{\nwmRandTwoAteCm}{30.8}  %
\newcommand{\nwmRandFourAteCm}{32.2}  %
\newcommand{\nwmYodoOneAteCm}{26.9}  %
\newcommand{\nwmYodoTwoAteCm}{25.0}  %
\newcommand{\nwmYodoFourAteCm}{24.6}  %
\newcommand{\nwmTopkOneAteCm}{32.0}  %
\newcommand{\nwmTopkTwoAteCm}{31.1}  %
\newcommand{\nwmTopkFourAteCm}{31.5}  %
\newcommand{\nwmShOneAteCm}{29.2}  %
\newcommand{\nwmShTwoAteCm}{29.4}  %
\newcommand{\nwmShFourAteCm}{28.8}  %
\newcommand{\nwmOcbaOneAteCm}{29.5}  %
\newcommand{\nwmOcbaTwoAteCm}{27.5}  %
\newcommand{\nwmOcbaFourAteCm}{28.4}  %
\newcommand{\nwmEnsOneAteCm}{28.7}  %
\newcommand{\nwmEnsTwoAteCm}{30.0}  %
\newcommand{\nwmEnsFourAteCm}{30.3}  %
\newcommand{\nwmDivOneAteCm}{33.9}  %
\newcommand{\nwmDivTwoAteCm}{36.4}  %
\newcommand{\nwmDivFourAteCm}{32.1}  %
\renewcommand{\twKapTDScr}{0.674}%
\renewcommand{\twKapTDPri}{0.754}%
\renewcommand{\twKapTDRun}{0.976}%
\renewcommand{\twKapTDRand}{0.984}%
\renewcommand{\indShareTDRun}{17}%
\renewcommand{\indShareTDRand}{16}%
\renewcommand{\indShareTDScr}{61}%
\renewcommand{\indShareTDPri}{52}%
\newcommand{\visDevKapAllSecondR}{0.999}
\newcommand{\visDevKapAllExternalR}{0.39}
\newcommand{\visDevStartsAll}{60}
\newcommand{\msoStabTwoPct}{49.2}
\newcommand{\msoStabFivePct}{56.2}
\newcommand{\msoStabTenPct}{60.8}
\newcommand{\msoStabTwoRank}{0.68}
\newcommand{\msoStabFiveRank}{0.76}
\newcommand{\tdMidOneNoise}{1.6}
\newcommand{\tdMidTwoNoise}{0.8}
\newcommand{\tdMidThreeNoise}{0.6}
\newcommand{\tdMidFourNoise}{0.4}
\newcommand{\tdMidOneKappaR}{0.76}
\newcommand{\tdMidOneSharePct}{38}
\newcommand{\tdMidTwoKappaR}{0.87}
\newcommand{\tdMidTwoSharePct}{30}
\newcommand{\tdMidThreeKappaR}{0.91}
\newcommand{\tdMidThreeSharePct}{25}
\newcommand{\tdMidFourKappaR}{0.95}
\newcommand{\tdMidFourSharePct}{19}
\providecommand{\msPropAlone}{}\renewcommand{\msPropAlone}{0}%
\providecommand{\msPaYodo}{}\renewcommand{\msPaYodo}{177}%
\providecommand{\msPeYodo}{}\renewcommand{\msPeYodo}{159}%
\newcommand{\simTimeOursTwoS}{0.31}
\newcommand{\simTimeRerankTwoS}{0.30}
\newcommand{\simTimeHalvingTwoS}{0.31}
\providecommand{\nwmYodoOneAteCm}{}
\renewcommand{\nwmYodoOneAteCm}{22.1}
\providecommand{\nwmRerankOneAteCm}{}
\renewcommand{\nwmRerankOneAteCm}{26.2}
\providecommand{\nwmYodoTwoAteCm}{}
\renewcommand{\nwmYodoTwoAteCm}{22.4}
\providecommand{\nwmYodoTwoRpe}{}
\renewcommand{\nwmYodoTwoRpe}{0.2629}
\providecommand{\nwmRerankTwoAteCm}{}
\renewcommand{\nwmRerankTwoAteCm}{27.0}
\providecommand{\nwmYodoTwoVsSearchBetter}{}
\renewcommand{\nwmYodoTwoVsSearchBetter}{37}
\providecommand{\nwmYodoFourAteCm}{}
\renewcommand{\nwmYodoFourAteCm}{23.2}
\providecommand{\nwmRerankFourAteCm}{}
\renewcommand{\nwmRerankFourAteCm}{27.0}
\newcommand{\lwCostPExternalSeconds}{227.51}
\newcommand{\lwCostPForwards}{1055}
\newcommand{\lwCostPNoCheck}{135}
\newcommand{\lwCostPNoCheckSeconds}{16.37}
\newcommand{\lwCostCNoCheck}{98}
\newcommand{\lwCostRNoCheck}{127}
\newcommand{\surKGKGOne}{37.61}
\newcommand{\surKGTaskKappaOne}{60.75}
\newcommand{\kapBinPlannerTwoCount}{2412}
\newcommand{\kapBinPlannerTwo}{0.97921593}
\newcommand{\kapBinOutsideTwoCount}{2170}
\newcommand{\kapBinOutsideTwo}{0.85930716}
\providecommand{\visMechPushTSecondRecover}{}
\renewcommand{\visMechPushTSecondRecover}{0.1210}
\providecommand{\visMechPushTNearRecover}{}
\renewcommand{\visMechPushTNearRecover}{0.1788}
\providecommand{\visMechPushTExternalRecover}{}
\renewcommand{\visMechPushTExternalRecover}{0.5512}
\providecommand{\visMechCubeSecondRecover}{}
\renewcommand{\visMechCubeSecondRecover}{0.1346}
\providecommand{\visMechCubeNearRecover}{}
\renewcommand{\visMechCubeNearRecover}{0.1485}
\providecommand{\visMechCubeExternalRecover}{}
\renewcommand{\visMechCubeExternalRecover}{0.6384}
\providecommand{\visMechReacherSecondRecover}{}
\renewcommand{\visMechReacherSecondRecover}{0.0527}
\providecommand{\visMechReacherNearRecover}{}
\renewcommand{\visMechReacherNearRecover}{0.1619}
\providecommand{\visMechReacherExternalRecover}{}
\renewcommand{\visMechReacherExternalRecover}{0.2116}
\providecommand{\visAblPushTSkipRepeat}{}
\renewcommand{\visAblPushTSkipRepeat}{0.2018}
\providecommand{\visAblPushTExternalFirst}{}
\renewcommand{\visAblPushTExternalFirst}{0.5512}
\providecommand{\visAblCubeSkipRepeat}{}
\renewcommand{\visAblCubeSkipRepeat}{0.1434}
\providecommand{\visAblCubeExternalFirst}{}
\renewcommand{\visAblCubeExternalFirst}{0.6384}
\providecommand{\visAblReacherSkipRepeat}{}
\renewcommand{\visAblReacherSkipRepeat}{0.1936}
\providecommand{\visAblReacherExternalFirst}{}
\renewcommand{\visAblReacherExternalFirst}{0.2116}
\providecommand{\visKapPushTSecond}{}
\renewcommand{\visKapPushTSecond}{0.9436}
\providecommand{\visKapPushTNear}{}
\renewcommand{\visKapPushTNear}{0.8688}
\providecommand{\visKapPushTExternal}{}
\renewcommand{\visKapPushTExternal}{0.0825}
\providecommand{\visKapCubeSecond}{}
\renewcommand{\visKapCubeSecond}{0.9656}
\providecommand{\visKapCubeNear}{}
\renewcommand{\visKapCubeNear}{0.9651}
\providecommand{\visKapCubeExternal}{}
\renewcommand{\visKapCubeExternal}{0.4603}
\providecommand{\visKapReacherSecond}{}
\renewcommand{\visKapReacherSecond}{0.9923}
\providecommand{\visKapReacherNear}{}
\renewcommand{\visKapReacherNear}{0.8072}
\providecommand{\visKapReacherExternal}{}
\renewcommand{\visKapReacherExternal}{0.7015}
\newcommand{\visKapSecondLo}{0.94}\newcommand{\visKapSecondHi}{0.99}
\newcommand{\visKapExternalLo}{0.08}\newcommand{\visKapExternalHi}{0.70}
\newcommand{\visRecSecondLo}{5}\newcommand{\visRecSecondHi}{13}
\newcommand{\visRecExternalLo}{21}\newcommand{\visRecExternalHi}{64}
\newcommand{\ubSevenNewGap}{252}
\newcommand{\ubSevenNewConditional}{232}
\newcommand{\ubSevenNewLearned}{259}
\newcommand{\ubSevenNewHalving}{270}
\newcommand{\ubSevenNewShared}{241}
\newcommand{\mwFourDialBase}{71} %
\newcommand{\mwFourDialYodo}{97} %
\newcommand{\mwFourDialRandom}{83} %
\newcommand{\mwFourDialTop}{79} %
\newcommand{\mwFourDialHalving}{78} %
\newcommand{\mwFourDialBudget}{87} %
\newcommand{\mwFourDialDisagreement}{93} %
\newcommand{\mwFourDialDiversity}{81} %
\newcommand{\mwFourDialRerank}{76} %
\newcommand{\mwFourDialAll}{96} %
\newcommand{\mwFourDialPrior}{0} %
\newcommand{\mwFourDialScript}{97} %
\newcommand{\mwFourDialDisagreementWin}{6} %
\newcommand{\mwFourDialDisagreementLoss}{2} %
\newcommand{\mwFourSideBase}{12} %
\newcommand{\mwFourSideYodo}{53} %
\newcommand{\mwFourSideRandom}{24} %
\newcommand{\mwFourSideTop}{13} %
\newcommand{\mwFourSideHalving}{12} %
\newcommand{\mwFourSideBudget}{16} %
\newcommand{\mwFourSideDisagreement}{23} %
\newcommand{\mwFourSideDiversity}{16} %
\newcommand{\mwFourSideRerank}{31} %
\newcommand{\mwFourSideAll}{43} %
\newcommand{\mwFourSidePrior}{45} %
\newcommand{\mwFourSideScript}{0} %
\newcommand{\mwFourSideRerankWin}{27} %
\newcommand{\mwFourSideRerankLoss}{5} %
\newcommand{\sameStartWLMWaWin}{52}
\newcommand{\sameStartWLMWaLoss}{33}
\newcommand{\sameStartWLMWbWin}{41}
\newcommand{\sameStartWLMWbLoss}{22}
\newcommand{\sameStartWLMWSetThreeWin}{38}
\newcommand{\sameStartWLMWSetThreeLoss}{33}
\newcommand{\sameStartWLMWcWin}{22}
\newcommand{\sameStartWLMWcLoss}{14}
\newcommand{\sameStartWLWallWin}{2}
\newcommand{\sameStartWLWallLoss}{1}
\newcommand{\sameStartWLXArmWin}{21}
\newcommand{\sameStartWLXArmLoss}{6}
\newcommand{\sameStartWLPushTWin}{2}
\newcommand{\sameStartWLPushTLoss}{0}
\newcommand{\sameStartWLReacherWin}{16}
\newcommand{\sameStartWLReacherLoss}{0}
\newcommand{\wallRescueLeaderFailed}{54}
\newcommand{\wallRescueAllPlannerFailed}{48}
\newcommand{\wallRescueExternal}{12}
\newcommand{\wallRescuePlanner}{6}
\newcommand{\wallRescueNoCheckMeanFailed}{56}
\newcommand{\msoFigAloneOne}{49.00} %
\newcommand{\msoFigRandomOne}{44.91} %
\newcommand{\msPaSH}{180}
\newcommand{\msPeSH}{163}
\newcommand{\msPaVH}{177}
\newcommand{\msPeVH}{160}
\newcommand{\msPaEliteYodo}{171}%
\newcommand{\msPaEliteSH}{186}%
\newcommand{\msPeEliteYodo}{154}%
\newcommand{\msPeEliteTopk}{167}%
\newcommand{\tvAvgNoCheck}{60.0}%
\newcommand{\tvAvgGain}{5.0}%
\newcommand{\tvGainMin}{0.7}%
\newcommand{\tvGainMax}{10.7}%
\newcommand{\tvNoCheckXArm}{54.0}%
\newcommand{\tvRandomMWa}{63.8}%
\newcommand{\tvYodoMWa}{80.5}%
\newcommand{\tvYodoXArm}{67.5}%
\newcommand{\tvRecYodoPushT}{100}%
\newcommand{\tvRecBestOtherPushT}{86}%
\newcommand{\tvRecYodoCube}{86}%
\newcommand{\tvRecBestOtherCube}{41}%
\newcommand{\tvRecYodoReacher}{92}%
\newcommand{\tvRecBestOtherReacher}{28}%
\newcommand{\tvPriorRandMWa}{81.1}%
\newcommand{\tvKinNoCheck}{51.3}%
\newcommand{\tvKinRandom}{73.1}%
\newcommand{\tvKinFlip}{57.5}%
\newcommand{\tvKinEntropy}{68.8}%
\newcommand{\tvKinSeed}{59.6}%
\newcommand{\tvKinSeedUcb}{51.0}%
\newcommand{\tvKinYodo}{78.1}%
\newcommand{\tvKinCheckAll}{87.1}%
\newcommand{\msoClCount}{323}
\newcommand{\msoClOtherSourceSuccess}{237}
\newcommand{\msoClPlannerSuccess}{173}
\newcommand{\msoClOtherVsPlannerWins}{87}
\newcommand{\msoClOtherVsPlannerLosses}{23}
\newcommand{\noiseCkAssemblyYodo}{8}
\newcommand{\noiseCkAssemblyRandom}{5}
\newcommand{\noiseCkAssemblyEnsemble}{4}
\newcommand{\noiseCkAssemblyUnchecked}{6}
\newcommand{\noiseCkButtonYodo}{9}
\newcommand{\noiseCkButtonRandom}{6}
\newcommand{\noiseCkButtonEnsemble}{5}
\newcommand{\noiseCkButtonUnchecked}{7}
\newcommand{\noiseCkPickWallYodo}{6}
\newcommand{\noiseCkPickWallRandom}{4}
\newcommand{\noiseCkPickWallEnsemble}{6}
\newcommand{\noiseCkPickWallUnchecked}{5}
\newcommand{\noiseCkPushWallYodo}{6}
\newcommand{\noiseCkPushWallRandom}{5}
\newcommand{\noiseCkPushWallEnsemble}{6}
\newcommand{\noiseCkPushWallUnchecked}{5}
\newcommand{\noiseCkPushYodo}{10}
\newcommand{\noiseCkPushRandom}{9}
\newcommand{\noiseCkPushEnsemble}{7}
\newcommand{\noiseCkPushUnchecked}{8}
\newcommand{\noiseCkPickHoleYodo}{7}
\newcommand{\noiseCkPickHoleRandom}{4}
\newcommand{\noiseCkPickHoleEnsemble}{6}
\newcommand{\noiseCkPickHoleUnchecked}{8}
\newcommand{\noiseCkDrawerYodo}{10}
\newcommand{\noiseCkDrawerRandom}{7}
\newcommand{\noiseCkDrawerEnsemble}{10}
\newcommand{\noiseCkDrawerUnchecked}{10}
\newcommand{\noiseCkWindowYodo}{9}
\newcommand{\noiseCkWindowRandom}{3}
\newcommand{\noiseCkWindowEnsemble}{8}
\newcommand{\noiseCkWindowUnchecked}{4}
\newcommand{\noiseCkAllYodo}{65}
\newcommand{\noiseCkAllRandom}{43}
\newcommand{\noiseCkAllEnsemble}{52}
\newcommand{\noiseCkAllUnchecked}{53}
\newcommand{\noiseCkAllVsRandomWins}{25}
\newcommand{\noiseCkAllVsRandomLosses}{3}
\newcommand{\noiseCkAllVsEnsembleWins}{24}
\newcommand{\noiseCkAllVsEnsembleLosses}{11}
\newcommand{\wallEqRounds}{9689} %
\newcommand{\wallEqStarts}{150} %
\newcommand{\wallEqLargeSuccess}{134} %
\newcommand{\wallEqYodoSuccess}{146} %
\providecommand{\lewmEstN}{}\renewcommand{\lewmEstN}{150}
\providecommand{\lewmEstDirectN}{}\renewcommand{\lewmEstDirectN}{125}
\providecommand{\lewmEstRandomN}{}\renewcommand{\lewmEstRandomN}{121}
\providecommand{\lewmEstOursN}{}\renewcommand{\lewmEstOursN}{137}
\providecommand{\lewmEstOursPct}{}\renewcommand{\lewmEstOursPct}{91.3}
\providecommand{\lewmEstRerankN}{}\renewcommand{\lewmEstRerankN}{127}
\providecommand{\lewmEstRerankGain}{}\renewcommand{\lewmEstRerankGain}{16}
\providecommand{\lewmEstRerankLoss}{}\renewcommand{\lewmEstRerankLoss}{6}
\providecommand{\tvAvgAlone}{}\renewcommand{\tvAvgAlone}{52.8}
\newcommand{\tvAvgYodoOverNoCheck}{22.7}
\newcommand{\caseLeaderFailN}{228}%
\newcommand{\caseRunnerFailN}{211}%
\newcommand{\caseOutsideWinN}{73}%

%% file: sections/00_abstract.tex
\begin{abstract}
Planning with a learned world model has become a common way for robots to act: the planner imagines the outcomes of many candidate plans and executes the one with the best imagined score, called the leader.
However, imagination is imperfect, and near contact a small imagination error can make the leader fail when executed.
A slower but more accurate checker, such as a simulator, a digital twin or a larger world model, can expose such failures, yet its cost allows only a few checks per decision.
The planner must therefore decide which candidates to check before knowing which of them can improve on the leader.
Existing allocation rules check the candidates that the world model ranks highest, re-imagine them, or rerank them using the world model's own outputs.
All of these share the world model's error, and a check can change the decision only where the checked candidate errs differently from the leader.
To address this gap, we introduce YODO (You Only Dream Once), a training-free check-allocation algorithm that imagines every candidate once, checks the leader, and gives the remaining checks to candidates from other sources, such as scripts, policies or other planners, whose proposals are produced without the world model's ranking.
When these sources compete for checks, YODO orders them by how weakly their errors correlate with the leader's on a few development episodes.
Even a script that holds the arm still, which never succeeds on its own, becomes useful: at the steps where holding still beats the leader, the planner executes it instead.
Across ten settings and five world models, YODO outperforms random checking, published check-allocation rules and a learned reranker at equal checks, raising average success by \tvAvgYodoOverNoCheck{} points over planning without checks.
On recorded real-world navigation, its routes also stay closer to the driven routes than those of the official planner.
\end{abstract}

%% file: figures/fig_teaser_caption.tex
\textbf{Checking candidates ranked by imagination repeats the leader's failure, whereas \ours{} checks a candidate from another source.}
Both rows show one decision of the world model LeWM~\citep{maes2026lewm} on OGBench Cube~\citep{park2025ogbench} and check the leader, the plan that LeWM scores highest in imagination.
The top row also checks LeWM's runner-up, the next plan in this ranking, while \ours{} checks the plan of DINO-WM~\citep{zhou2024dinowm}, another world model.
All frames come from the simulator, and each row executes the checked plan with the higher simulator score.%

%% file: sections/01_introduction.tex
\section{Introduction}
\label{sec:intro}

\begin{figure*}[t]
\centering
\includegraphics[width=\textwidth]{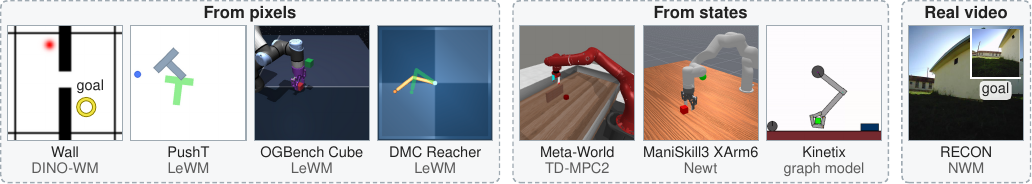}
\caption[The settings span planning from pixels, from states and on real-world video]{\input{figures/fig_tasks_caption}}
\label{fig:tasks}
\vspace{-1em}
\end{figure*}

Learned world models allow a robot to plan by imagination: the planner samples many candidate plans, predicts their outcomes with the world model, and executes the candidate with the best imagined score, which we call the \emph{leader} \citep{finn2017deep,hafner2019planet,hansen2024tdmpc2,zhou2024dinowm}.
Because it avoids costly trial and error during planning, this recipe is now widely used for manipulation from pixels and from states as well as for real-world navigation \citep{zhou2024dinowm,hansen2024tdmpc2,bar2025navigation}.
However, imagination is imperfect.
Near contact, a small prediction error decides whether a grasp holds, and a leader that succeeds in imagination can fail when executed \citep{lambert2020objective,bhamidipaty2026imperfect}.
For example, on OGBench Cube \citep{park2025ogbench}, LeWM \citep{maes2026lewm} imagines that the leader's grasp holds, whereas the cube drops in the simulator (\cref{fig:teaser}).
To expose such failures before acting, a slower but more accurate checker, such as a simulator \citep{howell2022predictive}, a digital twin or a larger world model \citep{quevedo2025worldgym,geminirobotics2025veo}, can run a candidate over a short horizon.
Each check is expensive, however, and only a few candidates can be checked per decision.
Moreover, a checked candidate is trusted over the leader only when the checker scores it higher than the leader. As a result, one check must always be spent on the leader itself, leaving only a few checks to look for a better plan.
\emph{The challenge is to allocate these remaining checks before knowing which candidates can actually improve on the leader.}

Existing rules spend the remaining checks on the candidates that the planner ranks highest \citep{bai2026visualpatchworld,chen2000simulation,karnin2013almost}, on candidates that the world model is uncertain about \citep{lakshminarayanan2017simple}, or on candidates favored by a reranker built on the world model's own outputs \citep{nakamoto2024steering}.
All of them decide where to look through the world model itself, and the ranking-based rules further treat its errors on different candidates as independent noise, an assumption that does not hold in world-model planning.
In particular, when a sampling search \citep{rubinstein1999cross,williams2017information} concentrates on similar actions, the top-ranked candidates lie close to the leader in action space and inherit its imagination error.
Such shared error makes a check useless.
Suppose the world model scores the leader 0.2 above a candidate. A check then switches the decision to that candidate only if the leader's imagination error exceeds the candidate's by more than 0.2 (\cref{sec:theory}), and error that the two share cancels in this comparison.
In the decision of \cref{fig:teaser}, the planner's runner-up drops the cube just as the leader does, and on the pixel tasks it fails in most decisions where the leader fails (\cref{fig:shared-error}).
Consequently, the existing rules spend their checks on candidates that repeat the leader's failure.

We therefore propose a training-free check-allocation algorithm called \textbf{\textit{Y}}ou \textbf{\textit{O}}nly \textbf{\textit{D}}ream \textbf{\textit{O}}nce (\ours{}), which allocates checks by where imagination errors differ rather than by where imagined scores are high (\cref{fig:method}).
\ours{} checks the leader first and gives the remaining checks to outside proposals from sources such as scripts, policies \citep{matthews2024kinetix,sridhar2024nomad} or other planners.
Since these proposals are produced without the world model's ranking, their errors are less correlated with the leader's, and a check on them is more likely to reveal a better plan.
When the remaining checks cannot cover all outside proposals, \ours{} checks first the sources whose errors correlate least with the leader's, measured once on a few development episodes without any training.
Finally, because a second imagination of the same candidate largely repeats the first, \ours{} imagines each candidate once and spends the saved computation on checks, hence its name.

We evaluate \ours{} on ten simulated settings with five world models, covering planning from pixels \citep{chi2023diffusion,tassa2018deepmind}, from states \citep{yu2019metaworld,tao2025maniskill3,matthews2024kinetix}, and on recorded real-world video (\cref{fig:tasks}).
At the same number of checks, \ours{} achieves the highest success among random checking, published check-allocation rules \citep{chen2000simulation,karnin2013almost,lakshminarayanan2017simple} and a learned reranker \citep{nakamoto2024steering}, with an average gain of 14.9 points over random checking (\cref{tab:breadth}).
With one remaining check on Meta-World decision records, ordering sources by error correlation recovers more of the gain from checking every candidate than choosing a source at random or by its imagined score (\cref{par:multisource}).
On recorded real-world navigation in RECON \citep{shah2021rapid}, \ours{} further lowers the route error of the official planner \citep{bar2025navigation} by about a fifth (\cref{par:nwm}).

Our contributions can be summarized as follows.
\begin{itemize}
\item We derive an upper bound on the gain from checking one additional candidate, which falls to zero as the error correlation of its source with the leader approaches one (\cref{sec:theory}).
We also analyze how repeated imagination, checking the runner-up, and using a learned substitute checker can preserve shared errors (\cref{sec:method,sec:analysis}).
\item We propose \ours{}, a training-free rule that checks the leader first and prioritizes outside proposals.
When outside proposals compete for the remaining checks, \ours{} orders their sources by error correlation with the leader, estimated on development episodes (\cref{sec:method}).
\item We show via experiments that outside-proposal priority improves closed-loop success under matched check budgets (\cref{tab:breadth}).
Separate comparisons on Meta-World decision records and offline RECON navigation evaluate source ordering when only one check remains (\cref{par:multisource,par:nwm}).
\end{itemize}

%% file: figures/fig_tasks_caption.tex
\textbf{The settings span planning from pixels, from states and on real-world video.}
Each cell shows one frame and, below it, the setting and its world model (\cref{tab:setup}).
Frames of the four settings from pixels and of ManiSkill3 are simulator renders of test episodes.
The Meta-World frame shows the reach-wall task of our JEPA-WM pixel runs, in the scene of the TD-MPC2 contact tasks.
The Kinetix frame is taken from the Kinetix repository~\citep{matthews2024kinetix}.
The RECON frame is a camera image of a recorded robot run~\citep{shah2021rapid}, with the goal image inset.
In the settings from states, the world model takes the simulator state as input, and the frame illustrates the scene.%

%% file: sections/06_related.tex
\section{Related Work}
\label{sec:related}

\paragraph{World models for planning.}
Learned world models let a planner imagine the outcome of candidate actions and search over them with the cross-entropy method, MPPI or gradients \citep{rubinstein1999cross,williams2017information,zhou2024dinowm,terver2025jepawm,hansen2024tdmpc2}.
Many robot systems propose actions with a policy and rank them with a learned model \citep{bar2025navigation,nakamoto2024steering,wu2025foresight}, and sampling planners mix samples of a policy prior or an auxiliary controller into the candidates \citep{hansen2024tdmpc2,trevisan2024biased}.
Recent systems rank the proposals of a diffusion policy \citep{qi2025inference} or of a vision-language-action model \citep{cui2026dreamsteer} with a latent world model.
All of them rank the candidates by imagined score, although a model trained to predict well can still rank plans poorly \citep{lambert2020objective}.
In these systems, a proposal from another source is executed only if the world model already scores it highest, whereas \ours{} uses such proposals as candidates for a costly check.

\vspace{-1em}
\paragraph{Test-time computation and overlapping errors.}
A second evaluation helps in proportion to how little its errors overlap with those of the first.
In language models, self-correction without outside feedback rarely improves answers \citep{huang2024cannot}, whereas checking sampled answers with an outside critic \citep{snell2024scaling,brown2024monkeys} or a complementary prover \citep{setlur2025rewarding} does.
The same holds for evaluators of AI systems \citep{goel2025great,kim2025correlated}, ensembles \citep{krogh1995neural} and forecast combinations \citep{bates1969combination}.

\vspace{-1em}
\paragraph{Choosing what to evaluate.}
Rules for spending costly evaluations come from metareasoning \citep{russell1991principles}, ranking and selection \citep{bechhofer1954single,chick2001new} and best-arm identification \citep{evendar2006action} and rank candidates by estimated value.
Expected improvement and the knowledge gradient value an option by its joint uncertainty with the current best \citep{jones1998efficient,frazier2009knowledge}.
In multi-fidelity optimization, the correlation between the cheap and the costly evaluation decides the value of a costly query \citep{kandasamy2016gaussian,poloczek2017multi}.
\ours{} estimates this correlation once per source and needs no surrogate fit at test time.
Planners that run imagined plans in a simulator run the plans rated highest \citep{bai2026visualpatchworld}, which is the top-$k$ rule of \cref{tab:breadth}.
The supplement discusses contemporaneous work (\cref{app:connections,app:related}).

%% file: figures/fig_method_caption.tex
\textbf{\ours{} imagines all candidates once, checks the leader first and orders the other sources from low to high error correlation, measured before testing.}
In the decision of \cref{fig:teaser}, \ours{} skips the runner-up of LeWM's own search ($\mathcal M$) and checks the plan of DINO-WM ($\mathcal P$), because outside proposals come before the planner's own candidates.
On Cube's development decisions, the error correlation with the leader is high for the runner-up and low for DINO-WM's plans.
A high error correlation means that a candidate repeats the leader's imagination error, and a low error correlation means that the candidate's error is unrelated to the leader's.
Dashed boxes are imagined in LeWM's latent space, frames are simulated (cross: failure; tick: success), and orange shows the parts that \ours{} adds to the planner.%

\vspace{-1em}

%% file: sections/02_setting.tex
\section{Method}
\label{sec:method-all}

\subsection{Problem Setting}
\label{sec:setting}
\phantomsection\label{app:from-main}\label{app:from-main-support}

We first formalize the allocation problem that \ours{} addresses: which candidates should receive the few available checks at each planning step.

\paragraph{Candidates and the leader.}
At each decision, the planner compares a finite set of candidates, each an
action or a short action sequence.
The \emph{source} of a candidate is the mechanism that produced it.
The planner's own candidates are the final search samples, for example from
the cross-entropy method (CEM) or model predictive path integral control (MPPI). An \emph{outside proposal} comes from another source, such as
a scripted controller, a pretrained policy, or another planner.
The \emph{leader} $\ell$ is the plan that the planner executes without checks: its own candidate with the highest imagined score, or, for MPPI, a weighted average of its final samples.
Outside proposals are scored with the same objective but never become the leader. Consequently, without checks the planner executes the same plan as its released version.

\vspace{-1.5em}
\paragraph{Scores and the selection objective.}
The world model scores each candidate $j$ using the planner's
objective, giving an \emph{imagined score} $\hat s_j$, where higher is better.
A \emph{check} rolls out candidate $j$ from the current state
for a short horizon $H$ in a checker, such as a physics simulator,
a digital twin, or a larger world model.
It returns a \emph{checked score} $s_j$ without a learned value.
\phantomsection\label{sec:waste-checker}%
We assume that the checker’s error is mostly independent of the world model’s, as for a physics simulator. A checker learned from the world model’s data would copy part of its error, and the value of checking falls as the copied part grows (\cref{cor:ind-checker,fig:waste}).
Given a set $\mathcal K$ of $B$ checked candidates
that includes the leader, the planner executes
the action associated with
\begin{equation}
j^\star = \arg\max_{j\in\mathcal K} s_j .
\label{eq:setting-choice}
\end{equation}
Since $\mathcal K$ contains the leader, the executed plan is never worse than the leader by the checker’s score.
The \emph{imagination error} $\varepsilon_j=\hat s_j-s_j$ is positive when the world model rates $j$ above the checker, and it can reflect both prediction error within the horizon and differences in how the two scores account for outcomes beyond it.
An episode runs from a fixed initial state, called a start, and each planning step in it is a decision. We split the starts into development and test starts, and tune \ours{} and every baseline on the decisions of development episodes only.
Since the planner chooses only among checked candidates, a candidate other than the leader can be executed only if it outscores the leader in the checker, and this comparison requires the leader itself to be checked. Consequently, one of the $B$ checks is always reserved for the leader. The allocation problem is to decide which candidates receive the remaining $B-1$ checks when $B$ is much smaller
than the number of candidates.

%% file: sections/04_method.tex
\subsection{\ours{}: Imagining Once and Checking Other Sources}
\label{sec:method}

\paragraph{Design idea.}
A check can replace the leader only when the two imagination errors differ by more than their imagined gap, and error that the candidates share cancels (\cref{sec:theory}).
\phantomsection\label{sec:waste}\label{sec:waste-menu}%
The planner's own candidates share much of the leader's error, because a converged sampler such as CEM or MPPI concentrates them near the leader and nearby actions have similar errors (\cref{prop:ind-disp,fig:shared-error}).
Outside proposals, in contrast, are produced without the world model's ranking and err more independently.
\ours{} therefore checks the leader, gives the remaining checks to the sources least correlated with it, and spends on checks the computation that repeated imagination would waste (\cref{alg:yodo-main,fig:method}).

\vspace{-1em}
\paragraph{Before testing: ordering sources by error correlation.}
When the outside proposals outnumber the remaining checks, \ours{} must decide which sources come first.
By the design idea, the right criterion is how strongly a source's errors follow the leader's, and this can be measured only with checks.
For this reason, we measure it once, on the development decisions that are already used to tune every baseline.
On each development decision, the checker scores the leader and, for each source $\sigma$, the one candidate $j_\sigma$ that Step~2 would check from it: the proposal with the highest imagined score for an outside source, and the runner-up for the planner's own search.
The error correlation of source $\sigma$ is
\begin{equation}
\kappa_\sigma=\frac{2\,\E[\varepsilon_\ell\varepsilon_{j_\sigma}]}{\E[\varepsilon_\ell^2]+\E[\varepsilon_{j_\sigma}^2]}\in[-1,1],
\label{eq:kappa-main}
\end{equation}
where the expectations run over development decisions.
It equals 1 when the two errors are identical, 0 when they are unrelated and average zero, and becomes negative when they point in opposite directions.
We use this quantity rather than a Pearson correlation because it keeps the mean errors: a bias that both candidates share also cancels when the check compares them, and it should therefore count as shared error and move the source later in the order.
\ours{} estimates $\hat\kappa_\sigma$ with sample averages, sorts the outside sources by increasing $\hat\kappa_\sigma$, and keeps this order fixed at test time.
Since the estimate reuses the development checks of the baselines, it requires no additional checks, and two development starts per task suffice to fix the order (\cref{par:multisource,app:kappa-est}).

\vspace{-1em}
\paragraph{Step 1: imagining each candidate once.}
\phantomsection\label{sec:waste-reread}%
Some world models refine their prediction with a correction pass, and applying this pass repeatedly is a natural way to spend extra computation.
However, a repeated pass starts from the first prediction and changes it, together with its error, only slightly (\cref{cor:ind-reread,fig:reread-pusht}), and it therefore rarely changes which candidate looks best.
\ours{} instead imagines every candidate once and scores it as
\begin{equation}
\hat s_j=r\bigl(F(G(x,a_j))\bigr),
\label{eq:m-leader}
\end{equation}
where $G$ rolls the world model forward from the observation $x$ under action $a_j$, $r$ is the planner's objective, and $F$ is the model's correction pass when one exists and the identity otherwise.
The computation saved in this way is spent on checks.

\vspace{-1em}
\paragraph{Step 2: deciding what to check.}
The order of the checks follows directly from the design idea.
The leader is checked first, since no other candidate can be executed without beating it in the checker.
The outside proposals come next, source by source in the order fixed before testing, because a lower error correlation leaves more room for a check to reveal a better plan.
Within one source, the error correlation is the same for all proposals, whereas a smaller imagined gap is easier for the error difference to overcome. The proposal with the higher imagined score is therefore checked first.
If checks remain, they go to the planner's own candidates.
Their error correlations are all close to 1 (\cref{fig:kappa-law}), and ranking them by imagined score would only favor the candidates closest to the leader, which leads \ours{} to draw them at random.
Repeats of the leader, namely candidates whose action equals the leader's or whose imagined score equals it up to numerical precision, are skipped, because a repeat has exactly the leader's error and its check can never change the decision.

\vspace{-1em}
\paragraph{Steps 3 and 4: checking and choosing.}
\ours{} checks the selected candidates over the horizon $H$, and the planner executes the best checked candidate by \cref{eq:setting-choice}.
Because the choice is made only among checked candidates, the executed plan is never worse than the leader by the checker's score.

\vspace{-1em}
\paragraph{Scope.}
\ours{} needs at least one outside source, which many robot systems already have in the form of a scripted controller, a pretrained policy or a second planner.
Without one, Step~2 checks the planner's own candidates at random, and \ours{} reduces to random checking.

%% file: sections/03_theory.tex
\begin{algorithm}[!t]
\caption{\ours{} at one planning decision}
\label{alg:yodo-main}
\small
\begin{algorithmic}[1]
\REQUIRE Set of candidates with source labels, the leader $\ell$, check budget $B$, and the order of outside sources fixed before testing.
\STATE \textbf{Imagine.} Score each candidate once
by \cref{eq:m-leader}.
Write $\hat g_j=\hat s_\ell-\hat s_j$ for the imagined gap.
\STATE \textbf{Allocate.} Initialize the checked set $\mathcal K$
with the leader $\ell$.
Add outside proposals up to budget in source order, highest imagined
score first within each source.
Fill any remaining slots by randomly sampling the planner's own
candidates other than repeats of the leader.
\STATE \textbf{Check.} Roll out each $j\in\mathcal K$
from the current state over horizon $H$ to obtain $s_j$.
\STATE \textbf{Act.} Execute the action associated with $j^\star$
in \cref{eq:setting-choice}.
\end{algorithmic}
\end{algorithm}

\subsection{\texorpdfstring{Theoretical Motivation for Check
Allocation}{Theoretical Motivation for Check Allocation}}
\label{sec:theory}
\label{sec:ind}

To motivate Step~2, we bound the expected gain from checking one additional candidate alongside the leader. The bound explains why outside proposals come before the planner's own candidates and why their sources are ordered by error correlation.

Fix a source $\sigma$ and let $j$ be its candidate $j_\sigma$ (\cref{sec:method}), the one Step~2 would check, and let $D_j=s_j-s_\ell$ be how much better $j$ scores in the check.
Let $\delta_j=\varepsilon_\ell-\varepsilon_j$, the \emph{error difference}, be how much more the world model overrates the leader than $j$.
With the imagined gap $\hat g_j$ of Step~1, the definitions give at every decision
\begin{equation}
D_j=\delta_j-\hat g_j .
\label{eq:ind-identity}
\end{equation}
The gap is known before any check, the error difference is what a check reveals, and $j$ is better in the check exactly when $\delta_j>\hat g_j$.
Error that two candidates share, such as an object misplaced by a centimeter in both imagined futures, cancels in $\delta_j$.
A repeat of the leader has $\delta_j=0$ and hence $D_j=-\hat g_j\le0$. Therefore, its check never improves the decision, and Step~2 skips repeats.
By the definition of $\kappa_\sigma$ in \cref{eq:kappa-main}, $\E[\delta_j^2]=\bigl(\E[\varepsilon_\ell^2]+\E[\varepsilon_j^2]\bigr)(1-\kappa_\sigma)$. Hence, at a fixed error size the error difference grows as the error correlation falls.
\phantomsection\label{eq:u-main}
Since the planner executes the better of the two, checking $j$ next to the leader adds $\max(D_j,0)$ to the checked score of the executed plan.
We call its expectation the \emph{gain} of the check.

\begin{theorem}[informal; formal version: \cref{thm:ind-formal}]
\label{thm:ind}
Check the candidate $j$ of source $\sigma$ next to the leader.
Let $\pi_j$ be the probability that $j$ is better in the check.
(i)~\emph{The error correlation caps the gain,} for any distribution of the scores:
\begin{equation}
\begin{aligned}
\E\bigl[\max(D_j,0)\bigr]\le{}&\Bigl(\pi_j\bigl(\E[\varepsilon_\ell^2]+\E[\varepsilon_j^2]\bigr)(1-\kappa_\sigma)\Bigr)^{1/2}\\
&+\E\bigl[\max(-\hat g_j,0)\bigr],
\end{aligned}
\label{eq:thm-cap}
\end{equation}
(ii)~\emph{Lower error correlation, larger gain.} Let imagined and checked scores be jointly Gaussian under the conditions of \cref{thm:ind-formal}, part~(iii). If source $\sigma$ has the same mean checked score and the same error size as the leader's source, the gain given the imagined scores increases at every gap as their error correlation falls.
\end{theorem}

The second term is zero when $\hat g_j\ge 0$, that is, for every candidate that the world model ranks below the leader.
For such a candidate the gain vanishes as $\kappa_\sigma\to1$
at a fixed error size $\E[\varepsilon_\ell^2]+\E[\varepsilon_j^2]$.
Part~(i) follows from the Cauchy--Schwarz inequality on the event $D_j>0$, and \cref{app:ind} gives the formal statement and all proofs.
The planner's own candidates have error correlations near 1 (\cref{fig:kappa-law}) and fail together with the leader (\cref{fig:shared-error}). For this reason, the bound motivates checking outside proposals before them in Step~2. Part~(ii) motivates ordering the outside sources by error correlation.

%% file: sections/05_experiments.tex
\section{Experiments}
\label{sec:experiments}

Our experiments address five questions.
(1)~With the same number of checks, does \ours{} achieve higher success than existing allocation rules, in simulation and on real-world data (\cref{sec:results})?
(2)~Which mechanisms produce the gain (\cref{sec:cases})?
(3)~Does the gain of a check depend on the error correlation as \cref{sec:theory} predicts (\cref{sec:analysis})?
(4)~Is each component of \ours{} necessary (\cref{sec:ablations})?
(5)~Does \ours{} remain effective with an inexact checker, and at what cost (\cref{sec:twins,sec:cost})?

\providecommand{\pctone}[1]{\pgfmathparse{100*(#1)}\pgfmathprintnumber[fixed,precision=1,fixed zerofill]{\pgfmathresult}}

\input{tables/tab_main}

\subsection{Experimental Setup}
\label{sec:setup}
\phantomsection\label{app:from-main-setup}

\paragraph{Settings.}
To test \ours{} across different world models, input types and tasks, we select ten simulated settings.
The ten simulated settings use five world models and plan from states or from pixels (\cref{fig:tasks,tab:setup}).
A graph world model plans 2D contact scenes in Kinetix \citep{matthews2024kinetix}, and TD-MPC2 \citep{hansen2024tdmpc2} plans three groups of eight Meta-World tasks \citep{yu2019metaworld} with MPPI.
In a fourth TD-MPC2 setting, its 317M model replaces the simulator as the checker.
Newt \citep{hansen2025newt} plans ManiSkill3 pick-cube \citep{tao2025maniskill3} with an XArm6 arm.
From pixels, DINO-WM \citep{zhou2024dinowm} plans on Wall, a navigation task with a door, and LeWM \citep{maes2026lewm} plans on PushT \citep{chi2023diffusion}, OGBench Cube \citep{park2025ogbench} and DeepMind Control Reacher \citep{tassa2018deepmind}.

\vspace{-1em}\paragraph{Outside proposals.}
The outside proposals are existing controllers and models (\cref{tab:setup}).
Kinetix uses a public policy, Meta-World the scripted controller and the 317M policy prior, and Wall a noisy route and an MPPI plan.
ManiSkill3 uses a hold-still script, and PushT, Cube and Reacher use the plan of DINO-WM, a world model of another family.

\vspace{-1em}\paragraph{Checkers and rules.}
All methods differ only in which candidates they check.
The methods share the checker, the candidates, the number of checks, the test starts and the final choice, and every rule can check the outside proposals.
A check rolls the candidate out over a short horizon from the decision's true simulator state.
This state is restored from a saved copy, or in ManiSkill3 rebuilt by replaying the episode's actions.
From pixels, the checker starts from the simulator state, as a digital twin would after state estimation, and \cref{sec:twins} replaces this state with noisy and image-estimated states.
\ours{} is compared with no check, random checking of candidates other than repeats, top-$k$ by imagined score, successive halving \citep{karnin2013almost}, optimal computing budget allocation (OCBA) \citep{chen2000simulation}, ensemble disagreement \citep{lakshminarayanan2017simple} and a learned reranker after value-guided policy steering \citep{nakamoto2024steering}.
All methods, including the error correlations of \ours{}, are fixed on development starts (\cref{app:protocols,app:prot-rules}).

\vspace{-1em}\paragraph{Metrics.}
We report the success rate on the test starts.
Decision records are logged decisions on which every candidate was checked.
On them, the \emph{decision-level recovered fraction} of a kind of candidate divides the mean checked-score gain of executing the better of the leader and one such candidate by the mean gain of executing the best candidate.

\subsection{Main Results}
\label{sec:results}

\begin{figure}[t]
\centering
\includegraphics[width=.9\columnwidth]{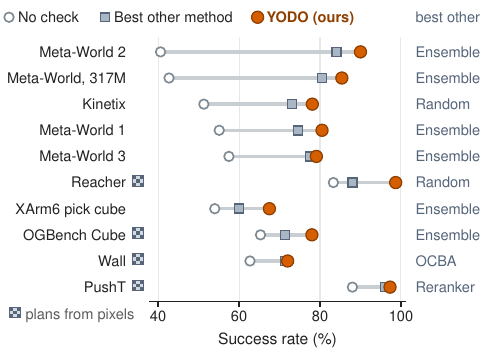}
\caption[With the same number of checks, YODO has the highest success rate in all ten settings]{\input{figures/fig_main_dots_caption}}
\label{fig:main-dots}
\end{figure}

\paragraph{Comparison in ten settings.}
We first test the central claim of this paper: with the same checker, candidates and number of checks, giving the remaining checks to outside proposals in the order of error correlation leads to higher closed-loop success than existing allocation rules.
We therefore run every method on the test starts of all ten settings and report the success rate.
With the same number of checks, \ours{} has the highest success rate in all ten settings (\cref{fig:main-dots}), averaging 14.9 points above random checking and \tvAvgGain{} points above the strongest other method, with leads from \tvGainMin{} points on Wall to \tvGainMax{} points on Reacher (\cref{tab:breadth}).
The outside proposal alone averages only \tvAvgAlone\%, below the planner without checks (\tvAvgNoCheck\%).
Checking every candidate is a reference, not an upper bound, as its top short-horizon score often belongs to a candidate that fails later. \ours{} matches or exceeds it on the second Meta-World group, Wall and PushT (\cref{app:moved-results}).
\ours{} also leads on two hard Meta-World tasks added later (\mwFourSideYodo{} vs.\ \mwFourSideRerank{} successes on plate slide side, \mwFourDialYodo{} vs.\ \mwFourDialDisagreement{} on dial turn, \cref{app:res-mwfour}) and wins more of the starts only one method solves (\cref{fig:samestart}).
Success rises with how often a method checks an outside proposal, which top-k, successive halving and OCBA never do on the first Meta-World group, as they rank by imagined score (\cref{fig:allocators}), while the order among outside sources is tested in \cref{par:multisource,par:nwm}.

\begin{figure}[t]
\centering
\includegraphics[width=.9\columnwidth]{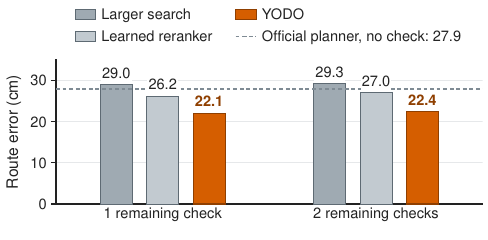}
\vspace{-1em}
\caption[On recorded real-world navigation, checking NoMaD's routes lowers the route error]{\input{figures/fig_nwm_bars_caption}}
\label{fig:nwm-main}
\vspace{-1em}
\end{figure}

\vspace{-1em}\paragraph{Recorded real-world navigation.}
\phantomsection\label{par:nwm}
The settings above are simulated, and the checker there is a simulator.
To examine whether the benefit carries over to real-world data and to a learned checker, we evaluate \ours{} on recorded real-world navigation.
As in the official planner of Navigation World Models (NWM) \citep{bar2025navigation}, a small NWM imagines candidate routes on RECON \citep{shah2021rapid}, the large NWM checks them, and the policy NoMaD \citep{sridhar2024nomad} proposes the outside routes.
Since the recordings cannot be replayed with a new action, we measure the route error, the distance between the chosen and the recorded route.
Checking the outside routes improves navigation on these real scenes (\cref{fig:nwm-main}).
The route error falls by about a fifth from the official planner with \ours{} and stays below every other rule (\cref{tab:nwm,fig:nwm-routes}).
With ViNT \citep{shah2023vint} and GNM \citep{shah2023gnm} as further outside policies, checking the source with the lowest error correlation beats checking the best-looking source by \nwmFiveImagGainCm\,cm.

\subsection{Case Studies}
\label{sec:cases}
Success rates show that \ours{} helps but not why.
To make the mechanism concrete, we examine individual decisions selected by explicit rules.
Three cases show where the gain of \ours{} comes from: the planner's own candidates fail together, a script that never succeeds alone is still worth checking, and on a real recording the large NWM tells two routes apart.

\begin{figure}[t]
\centering
\includegraphics[width=.9\columnwidth]{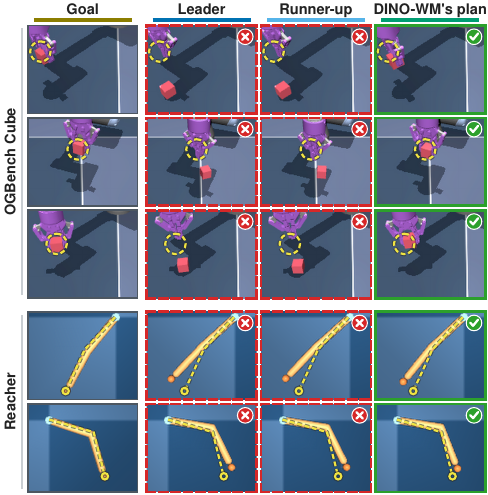}
\caption[Across decisions and tasks, the planner's runner-up fails where the leader fails, and a plan from another world model succeeds]{\input{figures/fig_shared_error_caption}}
\label{fig:shared-error}
\vspace{-1em}
\end{figure}

\vspace{-1em}\paragraph{The planner's own candidates fail together.}
When the leader fails, the runner-up almost always fails too, while a plan from another world model succeeds about four times as often (\cref{fig:shared-error}).
On PushT, OGBench Cube and Reacher, the leader fails in \caseLeaderFailN{} test decisions. The runner-up also fails in \caseRunnerFailN{} of them, and DINO-WM's plan succeeds in \caseOutsideWinN{}.
Of the 60 decisions where only DINO-WM's plan succeeds, \cref{fig:shared-error} shows the five whose leader and runner-up err most alike. On Reacher, DINO-WM's plan reaches the goal early and the arm moves on.

\begin{figure}[t]
\centering
\includegraphics[width=.9\columnwidth]{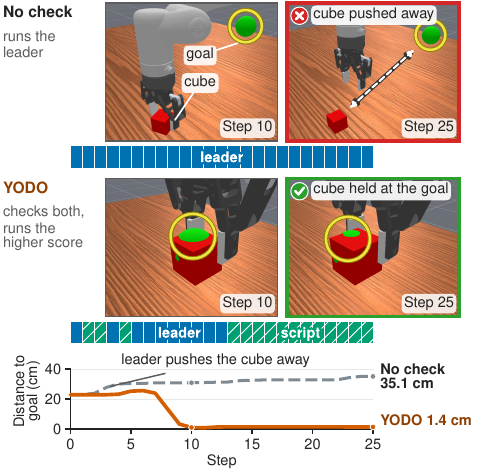}
\caption[A hold-still script that never succeeds on its own lets the planner carry the cube to the goal once YODO checks it]{\input{figures/fig_holdstill_caption}}
\label{fig:holdstill}
\vspace{-1em}
\end{figure}

\vspace{-1em}\paragraph{A script that never succeeds alone.}
\phantomsection\label{sec:qual}
An outside proposal that fails alone can still be the best candidate to check.
On ManiSkill3, a hold-still script never succeeds by itself, yet checking it raises XArm6 success from \tvNoCheckXArm\% to \tvYodoXArm\% (\cref{fig:holdstill}).
Its error correlation with the leader is \msKapXaHold{}, against \msKapXaRun{} for Newt's other candidate. This means that \ours{} checks it first, comparing the two with a four-step simulator rollout at every step.
\cref{fig:holdstill} shows, among the 35 starts that \ours{} solves but the planner without checks fails, the one where the cube ends farthest from the goal without checks.
Even a noisy copy of the leader's action helps more as the noise lowers its error correlation (diamonds in \cref{fig:kappa-law}), though it adds no task information.

\begin{figure}[t]
\centering
\includegraphics[width=.95\columnwidth]{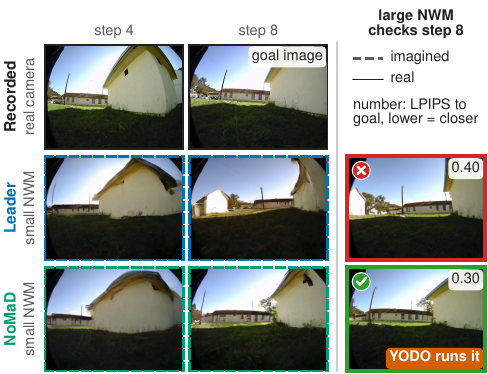}
\caption[On a real recording, the large NWM's check ranks NoMaD's route above the leader]{\input{figures/fig_nwm_firstperson_caption}}
\label{fig:nwm-firstperson}
\vspace{-1em}
\end{figure}

\vspace{-1em}\paragraph{Two routes on a real recording.}
On a RECON recording, the official planner's leader ends facing away from the goal view, while the large NWM's check ranks a NoMaD route ending with this view higher (\cref{fig:nwm-firstperson}).
\ours{} executes this route, staying 10.7\,cm from the recorded route against 26.8\,cm for the leader.
A rule fixed before selection kept held-out positions where \ours{} with two remaining checks beats both the larger search and top-$k$ by imagined score. Ranked by the smaller margin, we took this turn, a pole pass and a straight route from the top (\cref{fig:nwm-routes}).

\subsection{Testing the Analysis on Decision Records}
\label{sec:analysis}

\begin{figure}[t]
\centering
\includegraphics[width=.9\columnwidth]{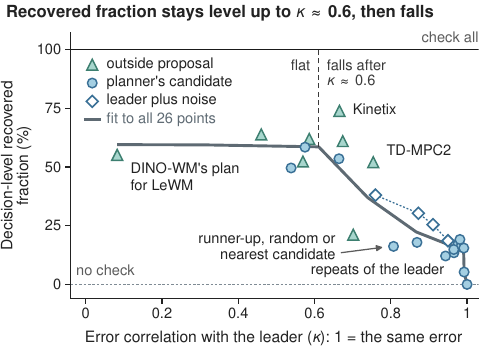}
\vspace{-1em}
\caption[The recovered fraction of one check stays level up to an error correlation of about 0.6 and then falls toward zero]{\input{figures/fig_law_a_caption}}
\label{fig:kappa-law}
\vspace{-1em}
\end{figure}

\Cref{sec:theory} predicts that the gain of checking a candidate shrinks as its error correlation with the leader rises, and the source order of \ours{} relies on this prediction.
Closed-loop success mixes this effect with the dynamics of whole episodes, and we therefore test the prediction directly on decision records, logged decisions on which the checker scored every candidate.
On these records, the gain of checking any candidate next to the leader can be computed exactly and compared with the gain of checking every candidate, which gives the recovered fraction of \cref{sec:setup}.

\vspace{-1em}\paragraph{Error correlation and the gain of a check.}
We first measure, for candidates of different sources, the recovered fraction of one check against their error correlation with the leader.
The gain of one check falls toward zero as the error correlation approaches 1, as \cref{thm:ind} predicts (\cref{fig:kappa-law}). It stays level up to about 0.6, and repeats of the leader gain nothing.
Correction passes and learned checkers repeat the world model's error (\cref{fig:waste,app:moved-analysis}).
Outside proposals have a lower error correlation than the planner's own candidates and gain several times more.
In TD-MPC2, one check of the MPPI runner-up (error correlation \twKapTDRun{}) recovers \indShareTDRun\% of the check-all gain, against \indShareTDScr\% for the scripted controller (\twKapTDScr{}).

\begin{figure}[t]
\centering
\includegraphics[width=.9\columnwidth]{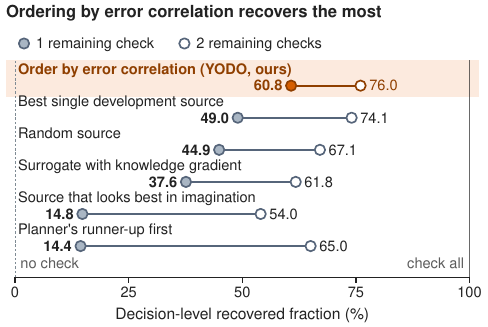}
\vspace{-1em}
\caption[Among seven sources, ordering them by error correlation recovers the most of the check-all gain]{\input{figures/fig_law_b_caption}}
\label{fig:seven-source}
\vspace{-1em}
\end{figure}

\vspace{-1em}\paragraph{Choosing among seven sources.}
\phantomsection\label{par:multisource}
The ten settings above have few outside sources, and every outside proposal fits into the remaining checks.
The ordering step of \ours{} is designed for the opposite case, in which sources outnumber the remaining checks.
To test it in this regime, we give TD-MPC2 on the first Meta-World group seven sources (the scripted controller, five policy priors of 1M--317M parameters and the MPPI runner-up) but only one remaining check per decision.
We compare the order by error correlation with checking a random source, the source that looks best in imagination, and the source with the highest gain on development starts.
The order by error correlation, fixed from two development starts per task, recovers more of the check-all gain than a random source or the best development source (\cref{fig:seven-source,app:kappa-est}).
The source that looks best in imagination recovers as little as the runner-up, since a high imagined score can reflect an error shared with the leader (\cref{eq:ind-identity}).
To confirm that this advantage also holds in closed loop, we additionally run whole episodes.
Over \msoClCount{} full episodes, checking an outside source succeeds on 237 starts, against 173 for the MPPI runner-up.

\subsection{Ablation Study}
\label{sec:ablations}

To measure the contribution of each component, we start from the planner without checks and add the components of \ours{} one at a time: a random check, skipping repeats of the leader, and checking outside proposals first.
In addition, we take out or replace one part of \ours{} at a time: the world model's ranking, the checks on outside proposals (which are then ranked by imagined score instead), and the error-correlation order (replaced by the development gain of each source).
All variants run on the first Meta-World group and on Kinetix with the same number of checks as \ours{}.
Each component raises the success rate, and removing or replacing any one lowers it (\cref{tab:ablation}).
Of the components added one at a time, checking outside proposals first adds the most on Meta-World, and skipping repeats of the leader adds the most in Kinetix.
Letting unchecked candidates compete on imagined score also lowers success (\cref{app:moved-ablation,app:res-checked}).

\input{tables/tab_ablation}

\subsection{Inexact Checkers}
\label{sec:twins}

The experiments above check candidates in the true simulator from the true state.
A real robot, however, would check them in a digital twin whose physics and starting state are only estimated.
We therefore test \ours{} under three kinds of inexact checkers: wrong physics, noisy starting states, and starting states estimated from images.
For wrong physics, the twins have friction and density off by up to 30\%, a heavier T-block on PushT, lighter links on Reacher, or noisy state (\cref{tab:twin}).
With these twins as checkers, \ours{} stays ahead of random checking (\cref{fig:twin}).
For noisy starting states, every position that the checker starts from on Meta-World carries Gaussian noise of half a centimeter per axis, and \ours{} keeps its lead.
On ten test starts of each of eight tasks, \ours{} succeeds on \noiseCkAllYodo{}, ensemble disagreement on \noiseCkAllEnsemble{}, random checking on \noiseCkAllRandom{} and no check on \noiseCkAllUnchecked{}.
For image-estimated states, the checker on Reacher starts from joint angles that a small network, trained on development episodes, estimates from the image, and \ours{} again leads.
On the test starts of \cref{tab:breadth}, \ours{} succeeds on \lewmEstOursN{}, the learned reranker on \lewmEstRerankN{}, random checking on \lewmEstRandomN{} and no check on \lewmEstDirectN{} (\cref{app:moved-twins}).

\subsection{Computational Cost}
\label{sec:cost}
\phantomsection\label{app:from-main-cost}

Since checks and outside proposals cost time, we finally compare the computation of \ours{} with that of the alternatives.
Apart from the outside proposals, \ours{} adds no world-model computation, and choosing which candidates to check adds no measurable time (\cref{app:moved-cost}).
The outside proposal adds its own running time, the main cost of \ours{} when the proposal is another world model's plan.
Given at least this time, a larger LeWM search succeeds on \wallEqLargeSuccess{} of the \wallEqStarts{} PushT test starts and \ours{} on \wallEqYodoSuccess{} (\cref{app:prot-cost}).

%% file: tables/tab_main.tex
\begin{table*}[!t]
\centering
\caption{\textbf{With the same number of checks, \ours{} is the best method in all ten settings, on average 5.0 points above the best other method of each setting.} Success rate (\%) on 150 to 480 test starts per setting. Within a column, all methods share the test starts, the checker, the candidates and the number of checks per decision, the leader's check included (\cref{tab:setup}). Every method may check the outside proposals, except top-$k$ and \emph{Check all} on Wall (\cref{app:protocols}). Grey rows are references: \emph{Outside proposal alone} executes the stronger outside proposal without the world model, and \emph{Check all} checks every candidate, with the multiple of checks in the row below. Bold: best; underline: best other method; n/a: the world model has no ensemble; --: not run under this protocol. Avg.\ is the mean over the ten settings.}
\label{tab:breadth}
\footnotesize
\setlength{\tabcolsep}{1.9pt}
\begin{tabular}{l>{\centering\arraybackslash}b{26.0pt}>{\centering\arraybackslash}b{26.0pt}>{\centering\arraybackslash}b{26.0pt}>{\centering\arraybackslash}b{41.0pt}>{\centering\arraybackslash}b{38.0pt}>{\centering\arraybackslash}b{37.0pt}>{\centering\arraybackslash}b{26.0pt}>{\centering\arraybackslash}b{33.0pt}>{\centering\arraybackslash}b{27.0pt}>{\centering\arraybackslash}b{41.0pt}>{\centering\arraybackslash}b{21.0pt}}
\toprule
 & \multicolumn{4}{c}{TD-MPC2 on Meta-World} & DINO-WM & Newt & \multicolumn{3}{c}{LeWM} & graph model & \\
\cmidrule(lr){2-5}\cmidrule(lr){6-6}\cmidrule(lr){7-7}\cmidrule(lr){8-10}\cmidrule(lr){11-11}
Method & group 1 & group 2 & group 3 & larger model\newline checks & Wall & ManiSkill3\newline XArm6 & PushT & OGBench\newline Cube & Reacher & Kinetix & Avg.\\
\addlinespace[1pt]{\scriptsize\itshape checks per decision} & {\scriptsize 3} & {\scriptsize 3} & {\scriptsize 3} & {\scriptsize 3} & {\scriptsize 3} & {\scriptsize 2} & {\scriptsize 2} & {\scriptsize 2} & {\scriptsize 2} & {\scriptsize 2} & \\
\midrule
No check (planner as is) & 55.1 & 40.6 & 57.5 & 42.7 & 62.7 & 54.0 & 88.0 & 65.3 & 83.3 & 51.3 & 60.0\\
\textcolor{randc}{Outside proposal alone} & \textcolor{randc}{62.2} & \textcolor{randc}{51.3} & \textcolor{randc}{69.1} & \textcolor{randc}{45.1} & \textcolor{randc}{1.3} & \textcolor{randc}{0.0} & \textcolor{randc}{88.7} & \textcolor{randc}{71.3} & \textcolor{randc}{96.0} & \textcolor{randc}{43.1} & \textcolor{randc}{52.8}\\
\midrule
\multicolumn{12}{l}{\scriptsize\itshape Same number of checks as \ours{}}\\
Random checking & 63.8 & 58.4 & 67.5 & 54.3 & 65.3 & 53.0 & 90.0 & 64.7 & \underline{88.0} & \underline{73.1} & 67.8\\
Top-$k$ by imagined score \citep{bai2026visualpatchworld} & 58.2 & 48.8 & 57.5 & 48.2 & 65.3 & 53.0 & 90.0 & 68.7 & 86.0 & 61.5 & 63.7\\
Successive halving \citep{karnin2013almost} & 60.1 & 46.6 & 61.9 & 51.2 & 63.3 & 59.5 & 87.3 & 66.0 & 84.7 & 60.0 & 64.1\\
OCBA \citep{chen2000simulation} & 57.0 & 48.4 & 57.5 & 48.8 & \underline{71.3} & 56.0 & 90.0 & 68.7 & 86.0 & 71.7 & 65.5\\
Ensemble disagreement \citep{hansen2024tdmpc2,lakshminarayanan2017simple} & \underline{74.6} & \underline{84.1} & \underline{77.5} & \underline{80.5} & {\scriptsize\textcolor{randc}{n/a}} & \underline{60.0} & 91.3 & \underline{71.3} & 86.7 & -- & --\\
Learned reranker \citep{nakamoto2024steering} & 73.7 & 60.9 & 70.3 & 59.8 & 65.3 & 58.5 & \underline{96.0} & 70.7 & 87.3 & 57.9 & \underline{70.0}\\
\midrule
Best other method of each setting & 74.6 & 84.1 & 77.5 & 80.5 & 71.3 & 60.0 & 96.0 & 71.3 & 88.0 & 73.1 & 77.6\\
\rowcolor{oursbg}\ours{} (ours) & \textbf{80.5} & \textbf{90.0} & \textbf{79.1} & \textbf{85.4} & \textbf{72.0} & \textbf{67.5} & \textbf{97.3} & \textbf{78.0} & \textbf{98.7} & \textbf{78.1} & \textbf{82.7}\\
Lead of \ours{} over that method & \textcolor{oursc}{+5.9} & \textcolor{oursc}{+5.9} & \textcolor{oursc}{+1.6} & \textcolor{oursc}{+4.9} & \textcolor{oursc}{+0.7} & \textcolor{oursc}{+7.5} & \textcolor{oursc}{+1.3} & \textcolor{oursc}{+6.7} & \textcolor{oursc}{+10.7} & \textcolor{oursc}{+5.0} & \textcolor{oursc}{+5.0}\\
\midrule
\multicolumn{12}{l}{\scriptsize\itshape\textcolor{randc}{Reference rows: more checks, or no world model}}\\
\textcolor{randc}{Check all (short-horizon check)} & \textcolor{randc}{82.4} & \textcolor{randc}{89.4} & \textcolor{randc}{80.0} & \textcolor{randc}{86.0} & \textcolor{randc}{68.0} & \textcolor{randc}{76.5} & \textcolor{randc}{97.3} & \textcolor{randc}{80.0} & \textcolor{randc}{100.0} & \textcolor{randc}{87.1} & \textcolor{randc}{84.7}\\
\quad{\scriptsize\textcolor{randc}{checks relative to \ours{}}} & {\scriptsize\textcolor{randc}{6$\times$}} & {\scriptsize\textcolor{randc}{6$\times$}} & {\scriptsize\textcolor{randc}{6$\times$}} & {\scriptsize\textcolor{randc}{6$\times$}} & {\scriptsize\textcolor{randc}{100$\times$}} & {\scriptsize\textcolor{randc}{5$\times$}} & {\scriptsize\textcolor{randc}{151$\times$}} & {\scriptsize\textcolor{randc}{151$\times$}} & {\scriptsize\textcolor{randc}{151$\times$}} & {\scriptsize\textcolor{randc}{8$\times$}} & \\
\bottomrule
\end{tabular}
\vspace{-1em}
\end{table*}

%% file: figures/fig_main_dots_caption.tex
\textbf{With the same number of checks, \ours{} has the highest success rate in all ten settings.}
Rows: the settings of \cref{tab:breadth}, sorted by the gain of \ours{} over no check; grid icon: planning from pixels.
Squares: the best other method of each setting, named at the right.%

%% file: figures/fig_nwm_bars_caption.tex
\textbf{On recorded real-world navigation, checking NoMaD's routes lowers the route error.}
RECON, route error in cm (lower is better); the small NWM imagines and the large NWM checks; the larger search uses comparable compute. \Cref{tab:nwm} lists every rule.%

%% file: figures/fig_shared_error_caption.tex
\textbf{Across decisions and tasks, the planner's runner-up fails where the leader fails, and a plan from another world model succeeds four times as often.}
Each row is one decision of LeWM~\citep{maes2026lewm}: the goal frame, then the last simulator frame of the leader, the runner-up and the plan of DINO-WM~\citep{zhou2024dinowm}.
Dashed yellow: goal position; green frame and tick: success; dashed red frame and cross: failure.%

%% file: figures/fig_holdstill_caption.tex
\textbf{A hold-still script never succeeds alone, yet once \ours{} checks it beside the leader, the cube reaches the goal and stays there.}
Frames follow the gripper; under each row, the candidate run at each step.
Top: no checks; the leader pushes the cube away (grey curve).
Bottom: \ours{}; hatched green: the script scores higher and runs.
Goal: green sphere in a yellow ring.%

%% file: figures/fig_nwm_firstperson_caption.tex
\textbf{On a real recording, the large NWM's check ranks NoMaD's route, which ends with the view of the goal image, above the leader.}
Top: camera images of the recorded RECON route; the last one is the goal image.
Middle and bottom: what the small NWM imagines along the leader, the official planner's route, and along a NoMaD route.
Right: the large NWM's image at the last step and its LPIPS distance to the goal image (lower is closer).%

%% file: figures/fig_law_a_caption.tex
\textbf{The decision-level recovered fraction of one check stays level up to an error correlation of about 0.6, then falls toward zero.}
Triangles: outside proposals; circles: the planner's own candidates; diamonds: the TD-MPC2 leader's action plus Gaussian noise.%

%% file: figures/fig_law_b_caption.tex
\textbf{Among seven sources, ordering them by error correlation (\ours{}) recovers the most of the check-all gain, with one or two remaining checks.}
Recorded decisions of TD-MPC2 on eight Meta-World tasks; each row is one rule for which source to check.
Filled dots: one remaining check; open dots: two; \cref{fig:sevensource} adds 95\% intervals.%

%% file: tables/tab_ablation.tex
\begin{table}[t]
\centering
\caption{\textbf{Each component of \ours{} adds success, and checking outside proposals first adds 5.0 to 16.7 points.} Success rate (\%) at equal checks; parentheses: change from the row above, or from \ours{} in the lower group.}
\label{tab:ablation}
\vspace{-1em}
\footnotesize
\setlength{\tabcolsep}{6pt}
\begin{tabular}{lr@{\,}lr@{\,}l}
\toprule
Variant & \multicolumn{2}{@{}c@{}}{{\scriptsize \begin{tabular}[b]{@{}c@{}}Meta-World\\group 1\end{tabular}}} & \multicolumn{2}{@{}c@{}}{{\scriptsize Kinetix}}\\
{\scriptsize\textcolor{randc}{checks per decision}} & \multicolumn{2}{c}{{\scriptsize\textcolor{randc}{3}}} & \multicolumn{2}{c}{{\scriptsize\textcolor{randc}{2}}}\\
\midrule
No check & 55.1 &  & 51.3 & \\
+ random check & 62.2 & (+7.1) & 60.0 & (+8.7)\\
+ skip repeats & 63.8 & (+1.6) & 73.1 & (+13.1)\\
\rowcolor{oursbg}+ outside proposals first (\ours{}) & \textbf{80.5} & (+16.7) & \textbf{78.1} & (+5.0)\\
\midrule
\multicolumn{5}{l}{\scriptsize\itshape One part of \ours{} taken out or replaced}\\
no world-model ranking & -- &  & 60.2 & ($-$17.9)\\
proposals not checked & 56.3 & ($-$24.2) & 51.3 & ($-$26.8)\\
order by development gain & 69.3 & ($-$11.2) & 65.2 & ($-$12.9)\\
\bottomrule
\end{tabular}
\vspace{-1.5em}
\end{table}

%% file: sections/07_conclusion.tex
\section{Conclusion}
\label{sec:conclusion}
This paper studies which candidate plans a world-model planner should check when costly checks are limited.
A check helps only where a candidate's imagination error differs from the leader's. As a result, the planner's own runner-up adds little.
Based on this, \ours{} checks the leader first and gives the remaining checks to outside proposals, ordered by their error correlation with the leader, without any training.
It achieves the highest success in all ten settings at equal checks and also improves navigation on real-world recordings.

%% file: sections/08_llm_usage.tex
\section*{LLM Usage Statement}

We use Claude (Anthropic) to coordinate the experiment schedule and revise the text.
Codex with GPT models (OpenAI) is used to run the experiment code under the authors' direction, and each script was reviewed before its results were used.
The authors set the research question, the method and the claims, checked every reported number against the experiment records and every citation against its source, and take full responsibility for the content.

%% file: sections/A_independence.tex
\nocite{karlin1968total}
\section{Proofs}
\label{app:ind}

This appendix states Theorem~1 formally and proves it, together with the three results that \cref{sec:setting,sec:method} cite for the design of \ours{}.

\subsection{Notation and the identity}
\label{app:ind-statement}

At one decision, candidate $i$ has imagined score $\hat s_i$, checked score $s_i$ and imagination error $\varepsilon_i=\hat s_i-s_i$.
For the leader $\ell$ and a candidate $j$ checked next to it, write $\hat g_j=\hat s_\ell-\hat s_j$, $D_j=s_j-s_\ell$ and $\delta_j=\varepsilon_\ell-\varepsilon_j$.
Expectations are over decisions, with $\ell$ and $j$ the candidates that the rule picks at each decision; all scores have finite second moments, and $m_j=\E[\varepsilon_\ell^2]+\E[\varepsilon_j^2]>0$.
The error correlation is $\kappa_j=2\,\E[\varepsilon_\ell\varepsilon_j]/m_j$, which equals $\kappa_\sigma$ of \cref{eq:kappa-main} for $j=j_\sigma$.

\begin{lemma}[Identity and error correlation]
\label{lem:identity}
(i)~At every decision,
\begin{equation}
D_j=\delta_j-\hat g_j .
\label{eq:ind-identity-app}
\end{equation}
(ii)~$\kappa_j\in[-1,1]$ and $\E[\delta_j^2]=m_j(1-\kappa_j)$.
(iii)~$\kappa_j=1$ exactly when $\delta_j=0$ almost surely, and then $D_j=-\hat g_j$.
\end{lemma}

\begin{proof}
Subtracting $\hat s_j=s_j+\varepsilon_j$ from $\hat s_\ell=s_\ell+\varepsilon_\ell$ gives $\hat g_j=-D_j+\delta_j$, which is~(i).
Expanding the square, $\E[\delta_j^2]=m_j-2\,\E[\varepsilon_\ell\varepsilon_j]=m_j(1-\kappa_j)$; Cauchy--Schwarz and $2xy\le x^2+y^2$ give $|2\,\E[\varepsilon_\ell\varepsilon_j]|\le m_j$, hence $|\kappa_j|\le1$.
Part~(iii) follows from~(ii) and~(i).
\end{proof}

Errors shared by the whole decision, such as an error in the value of the current state, cancel in $\delta_j$ and count as shared in $\kappa_j$.
Selection alone also raises $\kappa_j$ for the runner-up: with checked scores and errors independent standard Gaussian over 16 candidates, the runner-up of the imagined scores has $\kappa_j\approx0.67$, since given $\hat s_i$ the error $\varepsilon_i$ is $\mathcal N(\hat s_i/2,1/2)$ independently across candidates.

\subsection{Formal version of Theorem 1}
\label{app:thm1}

The gain of checking $j$ is $G_j=\E[\max(D_j,0)]$, and $\pi_j=\Pr[D_j>0]$.
Given all imagined scores $\hat s$ of a decision, let
\begin{equation}
\Delta_j=\E[D_j\mid\hat s],\qquad \tau_j^2=\operatorname{Var}(D_j\mid\hat s),
\label{eq:ind-tau}
\end{equation}
and let $\phi$ and $\Phi$ be the standard normal density and distribution function.
We use two models.
(G)~The menu and its labels do not depend on the scores, the checked and imagined scores of the $K$ candidates are jointly Gaussian, and the rule picks $\ell$ and $j$ as functions of $\hat s$.
(T)~Every pair of labels $(a,b)$ that the rule can pick as $(\ell,j)$ has $(s_a,s_b)$ independent of $(\varepsilon_a,\varepsilon_b)$; $s_a,s_b$ with means $\mu_a,\mu_b$, common variance $\sigma_s^2$ and correlation $\varsigma_{ab}<1$; $\varepsilon_a,\varepsilon_b$ with mean zero, common variance $\sigma_\varepsilon^2$ and correlation $\kappa_{ab}<1$; and $s_b-s_a$ and $\varepsilon_a-\varepsilon_b$ uncorrelated with the imagined score of every other candidate.
Write $V_{ab}=2(1-\varsigma_{ab})\sigma_s^2$ and $U_{ab}=2(1-\kappa_{ab})\sigma_\varepsilon^2$ for the variances of these two differences, and $\omega_{ab}=V_{ab}/(V_{ab}+U_{ab})$.

\begin{theorem}[Formal version of Theorem~1]
\label{thm:ind-formal}
(i)~For any distribution of the scores,
$G_j\le\bigl(\pi_j\,m_j(1-\kappa_j)\bigr)^{1/2}+\E[\max(-\hat g_j,0)]$,
and $G_j=0$ when $\hat g_j\ge0$ almost surely and $\kappa_j=1$.

\noindent(ii)~Under (G),
\begin{equation}
G_j=\E\bigl[f(\Delta_j,\tau_j)\bigr],\qquad f(\Delta,\tau)=\tau\,\phi(\Delta/\tau)+\Delta\,\Phi(\Delta/\tau),
\label{eq:ind-gauss}
\end{equation}
with $f(\Delta,0)=\max(\Delta,0)$, and $f$ increases in both arguments.

\noindent(iii)~Under (G) and (T), on the event $\{\ell=a,\,j=b\}$,
$\Delta_j=(1-\omega_{ab})(\mu_b-\mu_a)-\omega_{ab}\hat g_j$ and $\tau_j^2=\omega_{ab}U_{ab}$.
If $\mu_a=\mu_b$ and $\kappa_{ab}$ falls with $\sigma_s^2$, $\varsigma_{ab}$ and $\sigma_\varepsilon^2$ fixed, the conditional gain increases at every gap $\hat g_j\ge0$.
For a menu of the two candidates $a,b$, $G_j=\phi(0)\sqrt{V_{ab}}\,(1-\sqrt{\omega_{ab}})$; for an exchangeable menu of $K$ candidates with $\ell,j$ the two highest imagined scores, $G_j$ also increases as $\kappa$ falls.
\end{theorem}

\begin{proof}
\emph{(i).}
By \cref{eq:ind-identity-app}, $\max(D_j,0)\le\delta_j\mathbf 1\{D_j>0\}+\max(-\hat g_j,0)$.
Cauchy--Schwarz gives $\E[\delta_j\mathbf 1\{D_j>0\}]\le(\pi_j\E[\delta_j^2])^{1/2}$, and \cref{lem:identity}(ii) gives the bound.
If $\kappa_j=1$ and $\hat g_j\ge0$, then $D_j=-\hat g_j\le0$ by \cref{lem:identity}(iii).

\emph{(ii).}
For fixed labels $(a,b)$, $s_b-s_a$ given $\hat s$ is Gaussian with a variance that does not depend on the value of $\hat s$.
Since the picked pair is a function of $\hat s$, $D_j$ given $\hat s$ is $\mathcal N(\Delta_j,\tau_j^2)$.
For $X\sim\mathcal N(\Delta,\tau^2)$, $\E[\max(X,0)]=f(\Delta,\tau)$, using $\int_{-c}^\infty z\phi(z)\,dz=\phi(c)$.
With $\phi'(z)=-z\phi(z)$, $\partial_\Delta f=\Phi(\Delta/\tau)>0$ and $\partial_\tau f=\phi(\Delta/\tau)>0$.

\emph{(iii).}
Write $D=s_b-s_a$ and $\hat g=\hat s_a-\hat s_b=\delta-D$ with $\delta=\varepsilon_a-\varepsilon_b$.
By (T), $D$ and $\hat g$ are uncorrelated with $\hat s_a+\hat s_b$ (both covariances are differences of equal variances) and with the other imagined scores. Consequently, in the Gaussian model $(D,\hat g)$ is independent of the rest of $\hat s$ and conditioning on $\hat s$ reduces to conditioning on $\hat g$.
With $D$ and $\delta$ independent, $\operatorname{Var}\hat g=V_{ab}+U_{ab}$ and $\operatorname{Cov}(D,\hat g)=-V_{ab}$, and Gaussian conditioning gives the stated $\Delta_j$ and $\tau_j^2$.
Lowering $\kappa_{ab}$ raises $U_{ab}$, which lowers $\omega_{ab}$ and raises $\tau_j^2=V_{ab}U_{ab}/(V_{ab}+U_{ab})$; with $\mu_a=\mu_b$, $\Delta_j=-\omega_{ab}\hat g_j$ does not decrease for $\hat g_j\ge0$, and part~(ii) gives the claim.

For two candidates with $\mu_a=\mu_b$, the check gains $|D|$ when the leader has the lower checked score; given $|D|=x$ this happens with probability $\Phi(-x/\sqrt{U_{ab}})$.
With $t=\sqrt{V_{ab}/U_{ab}}$,
\[
G_j=2\sqrt{V_{ab}}\int_0^\infty y\,\phi(y)\,\Phi(-ty)\,dy=\sqrt{V_{ab}}\,\phi(0)\Bigl(1-\frac{t}{\sqrt{1+t^2}}\Bigr),
\]
by parts and $\phi(y)\phi(ty)=\phi(0)\phi(\sqrt{1+t^2}\,y)$; and $t/\sqrt{1+t^2}=\sqrt{\omega_{ab}}$.
In an exchangeable menu, the deviations of the imagined scores from their menu mean have the law of those of $K$ independent $\mathcal N(0,(V+U)/2)$ variables. Therefore, the top gap is $\bigl((V+U)/2\bigr)^{1/2}g_0$ with $g_0$ free of $\kappa$, and
$G_j=\E\bigl[f\bigl(-Vg_0/\sqrt{2(V+U)},\,(VU/(V+U))^{1/2}\bigr)\bigr]$.
Both arguments increase with $U$.
\end{proof}

\noindent\textbf{Relation to Theorem~1.}
Theorem~1(i) is part~(i) with $j=j_\sigma$.
Theorem~1(ii) is part~(iii): the monotone statements are in the error correlation before selection, $\kappa_{ab}$, which equals $\kappa_\sigma$ in a two-candidate menu; in larger menus $\kappa_\sigma$ also contains the sharing that selection adds (\cref{app:ind-statement}).

\subsection{Imagining a candidate again}
\label{app:lookagain}

Let $\hat s^{(k)}_i$ be the imagined score after $k$ correction passes, $\ell$ the leader of pass $k$, $\hat g^{(k)}_j$ its gaps, and $\theta_i=\hat s^{(k+1)}_i-\hat s^{(k)}_i$ the change of the error.
With $\operatorname{Var}_w$ the variance over the $K\ge2$ candidates of a decision (divisor $K-1$) averaged over decisions, define the error correlation of the two passes by $1-\zeta_{k+1\mid k}=\operatorname{Var}_w\theta/(2\operatorname{Var}_w\varepsilon^{(k)})$; when both passes have the same error variance, $\zeta_{k+1\mid k}$ is the within-decision correlation of their errors.
Let $\hat s^{(k)}_i=r(y^{(k)}_i)$ with $r(y)=r_c(y)+\sum_\xi w_\xi\mathbf 1[y\in E_\xi]$, $r_c$ $L$-Lipschitz, $w_\xi\ge0$ and $W=\sum_\xi w_\xi$.
Let $q_\xi$ be the expected fraction of candidates whose label of event $\xi$ changes between the passes, and $m_y$ the mean squared move $\E[\frac1K\sum_i\|y^{(k+1)}_i-y^{(k)}_i\|^2]$.

\begin{corollary}[A second correction pass]
\label{cor:ind-reread}
(i)~Pass $k+1$ replaces $\ell$ by $j$ only if $\theta_j-\theta_\ell\ge\hat g^{(k)}_j$.
(ii)~$1-\zeta_{k+1\mid k}\le\frac{K}{K-1}\bigl(L^2m_y+W\sum_\xi w_\xi q_\xi\bigr)/\operatorname{Var}_w\varepsilon^{(k)}$.
\end{corollary}

\begin{proof}
(i)~\Cref{eq:ind-identity-app} with pass $k+1$ as the check reads $\hat s^{(k+1)}_j-\hat s^{(k+1)}_\ell=(\theta_j-\theta_\ell)-\hat g^{(k)}_j$.
(ii)~Split $\theta_i$ into the change of $r_c$, at most $L\|y^{(k+1)}_i-y^{(k)}_i\|$ in absolute value, and the change of the event terms, whose square is at most $W\sum_\xi w_\xi\chi_{\xi i}$ by weighted Cauchy--Schwarz, where $\chi_{\xi i}$ indicates that label $\xi$ of candidate $i$ changes.
Then $\theta_i^2\le2L^2\|y^{(k+1)}_i-y^{(k)}_i\|^2+2W\sum_\xi w_\xi\chi_{\xi i}$, and a variance with divisor $K-1$ is at most $\frac1{K-1}\sum_i\theta_i^2$; averaging over decisions gives the bound.
\end{proof}

A pass that moves the predicted states and event labels little therefore has $\zeta_{k+1\mid k}$ near 1, and by part~(i) changes the choice only where the change of the error difference reaches the imagined gap.
In Kinetix, over \rereadDecisions{} development decisions of the four worlds, $1-\zeta_{2\mid1}$ lies between \rereadOneMinusZetaMin{} and \rereadOneMinusZetaMax{}, while the first correction has $1-\zeta_{1\mid0}$ between \rereadFirstStepLo{} and \rereadFirstStepHi{}.

\subsection{A checker learned from the world model's data}
\label{app:checkers}

Let a learned checker report $c_i=s_i+\eta_i$ with $\eta_i=\rho\,\varepsilon_i+\nu_i$: a copied fraction $\rho$ of the world model's error plus an error of its own.
Its error difference is $\delta^c_j=\eta_\ell-\eta_j$, and its gain over the leader is $G^c_j=\E[D_j\mathbf 1\{c_j>c_\ell\}]$, with $\ell\ne j$ functions of $\hat s$.
(N)~The $\nu_i$ are i.i.d.\ and independent of the checked scores and the world model's errors.
(E)~The checker scores all $K$ candidates and the plan is its maximum; the triples $(s_i,\hat s_i,c_i)$ are jointly Gaussian and exchangeable across candidates, and $\operatorname{Cov}_w(\nu,s)=0$.
Let $\sigma_w^2=\operatorname{Var}_w s$, $C=\operatorname{Cov}_w(\varepsilon,s)$, $\sigma_\eta^2=\operatorname{Var}_w\eta$, and $e_K$ the mean maximum of $K$ independent standard normals; $C<0$ when the world model overrates the worse candidates of a decision.

\begin{corollary}[A checker that copies the world model's error]
\label{cor:ind-checker}
(i)~The checker picks $j$ over $\ell$ exactly when $\delta_j-\delta^c_j>\hat g_j$; a checker with $\eta=\varepsilon$ has $G^c_j=0$ when $\hat g_j\ge0$.
(ii)~Under (N), if $\rho\ge1$ and $\E[D_j\mid\hat g_j]\le0$, then $G^c_j\le0$.
(iii)~Under (E), $\E[s_{\arg\max c}]-\E[s_{\arg\max\hat s}]=\sigma_we_K\bigl(\operatorname{Corr}_w(c,s)-\operatorname{Corr}_w(\hat s,s)\bigr)$; at fixed $\sigma_\eta^2$ its derivative in $\rho$ has the sign of $C(\sigma_\eta^2+\rho C)$. Hence, for $\rho\ge0$, $C<0$ and $\sigma_\eta^2>\rho|C|$ the value falls as $\rho$ grows.
\end{corollary}

\begin{proof}
(i)~$c_j>c_\ell$ means $D_j>\delta^c_j$; insert \cref{eq:ind-identity-app}.
(ii)~By~(i), the checker picks $j$ exactly when $\nu_\ell-\nu_j<(1-\rho)D_j-\rho\hat g_j$. For this reason, by (N) $G^c_j=\E[D_jp_j]$ with $p_j=F_\nu((1-\rho)D_j-\rho\hat g_j)$ and $F_\nu$ the distribution function of $\nu_1-\nu_2$.
For $\rho\ge1$, $p_j$ is non-increasing in $D_j$ at a fixed gap, and Chebyshev's association inequality gives $\E[D_jp_j\mid\hat g_j]\le\E[D_j\mid\hat g_j]\,\E[p_j\mid\hat g_j]\le0$.
(iii)~Under exchangeability, Gaussian conditioning gives $\E[s_i-\bar s\mid x]=\alpha'(x_i-\bar x)$ with $\alpha'=\operatorname{Cov}_w(x,s)/\operatorname{Var}_wx$ for $x\in\{\hat s,c\}$, and the deviations of $x$ have the law of those of $K$ independent $\mathcal N(0,\operatorname{Var}_wx)$ variables. This means that $\E[s_{\arg\max x}]=\E[\bar s]+\sigma_we_K\operatorname{Corr}_w(x,s)$.
With $\operatorname{Cov}_w(c,s)=\sigma_w^2+\rho C$ and $M=\operatorname{Var}_wc=\sigma_w^2+\sigma_\eta^2+2\rho C$,
$\frac{d}{d\rho}\operatorname{Corr}_w(c,s)=C(\sigma_\eta^2+\rho C)/(\sigma_wM^{3/2})$.
\end{proof}

The copied fraction $\rho$ is the one varied in \cref{fig:waste}b; an exact simulator has $\rho=0$ and $\nu=0$.

\subsection{The runner-up of a converged sampler}
\label{app:menus}

Let candidate $i$ have action $a_i\in\R^n$, and let $s_i=\psi(a_i)+\sum_\xi w_\xi\mathbf 1[E_\xi(i)]$ and $\hat s_i=\hat\psi(a_i)+\sum_\xi w_\xi\mathbf 1[\hat E_\xi(i)]$, where $E_\xi(i)$ and $\hat E_\xi(i)$ say that event $\xi$ occurs in the checked and the imagined future.
Let $h=\|a_j-a_\ell\|$, let the smooth error $\varepsilon_\psi=\hat\psi-\psi$ satisfy $|\varepsilon_\psi(a_\ell)-\varepsilon_\psi(a_j)|\le L_\varepsilon h$, and let $d_\xi\in\{0,1,2\}$ count in how many of the two futures $\ell$ and $j$ differ in event $\xi$.

\begin{proposition}[Distance bounds the error difference]
\label{prop:ind-disp}
For any rule that builds the menu and picks $\ell$ and $j$, including CEM or MPPI iterations that read $\hat s$:
(i)~$|\delta_j|\le L_\varepsilon h+\sum_\xi w_\xi d_\xi$, and if $\hat g_j\ge0$ almost surely, $G_j\le\E[L_\varepsilon h+\sum_\xi w_\xi d_\xi]$.
(ii)~If $\ell$ and $j$ share every checked and imagined event, $1-\kappa_j\le\E[L_\varepsilon^2h^2]/m_j$.
\end{proposition}

\begin{proof}
$\delta_j$ is the difference of the smooth errors plus, for each event, a difference of two indicator differences of absolute value at most $d_\xi$; the triangle inequality gives~(i), and $D_j\le\delta_j$ when $\hat g_j\ge0$ gives the bound on $G_j$.
For~(ii), $|\delta_j|\le L_\varepsilon h$. As a result, $\E[\delta_j^2]\le\E[L_\varepsilon^2h^2]$; apply \cref{lem:identity}(ii).
\end{proof}

Part~(ii) also holds over the decisions on which $\ell$ and $j$ share every event.
By contrast, an outside proposal whose error is independent of the leader's has $\E[\delta_j^2]\ge\operatorname{Var}\varepsilon_\ell+\operatorname{Var}\varepsilon_j$ at any distance. Consequently, its error difference stays large where the runner-up's shrinks.

\subsection{Connections to classical results}
\label{app:connections}

Parts (ii) and (iii) of \cref{thm:ind-formal} apply the expected-improvement closed form \citep{jones1998efficient} to the difference of two unknown scores.
They relate to the correlated knowledge gradient \citep{frazier2009knowledge} of checking the leader and one other candidate together: given $\hat s$, the gain equals that knowledge gradient when $\Delta_j\le0$ and exceeds it by $\Delta_j$ otherwise.
That only the difference of two errors helps is also the lesson of forecast combination, where the value of a second forecast is set by the correlation of the two forecast errors and the ratio of their variances \citep{bates1969combination}, and of the ambiguity decomposition, where an ensemble beats its average member by the spread of the members \citep{krogh1995neural}.
Multi-information-source optimization models each cheap source as the target plus a bias drawn from its own Gaussian process, and lets the biases of sources in one group be correlated \citep{poloczek2017multi}.
Choosing the maximum of noisy estimates selects estimates that err upward \citep{smith2006optimizer}; the imagined leader is such a maximum, which is why \ours{} chooses only among checked candidates (\cref{eq:setting-choice}).
What this appendix adds is a bound, built on \cref{eq:ind-identity-app}, that is zero for repeats of the leader under any score distribution and menu rule, and a closed form that shows how the error correlation sets the gain of a check.
Related work on checking world-model plans is discussed in \cref{app:related}.

%% file: sections/D_algorithms.tex
\section{\ours{} in Full}
\label{app:algorithms}
\setcounter{algorithm}{0}\renewcommand{\thealgorithm}{S\arabic{algorithm}}\renewcommand{\theHalgorithm}{S\arabic{algorithm}}

\Cref{alg:yodo} lists the steps of \ours{} at one decision. The source order that Step 2 uses is estimated beforehand on development decisions and sorts the sources by increasing error correlation $\hat\kappa_\sigma$ with the leader (\cref{app:kappa-est}).

\begin{algorithm}[h]
\caption{\ours{} at one decision. Step numbers follow the four panels of \cref{fig:method}.}
\label{alg:yodo}
\small
\begin{algorithmic}[1]
\REQUIRE candidates $a_1,\dots,a_K$ with source labels; world model $(G,F)$; checker $I$; remaining checks $k$; source order fixed before testing
\STATE $\hat s_i\gets r(F(G(x,a_i)))$ for every $i$ \hfill step 1
\STATE $\ell\gets\arg\max_i\hat s_i$;\ $C\gets\{\ell\}$ \hfill step 1
\STATE $D\gets\{j\neq\ell:\hat s_j=\hat s_\ell\}$ (repeats of the leader) \hfill step 2
\STATE order: the outside proposals, random rivals near the leader, $D$, the rest \hfill step 2
\STATE $C\gets C\cup{}$the first $k$ rivals of this order \hfill step 2
\STATE $s_i\gets I(x,a_i)$ for every $i\in C$ \hfill step 3
\STATE \textbf{return} $a_{i^\star}$ with $i^\star=\arg\max_{i\in C}s_i$ \hfill step 4
\end{algorithmic}
\end{algorithm}

\paragraph{Scope.}
\ours{} pays when three conditions hold, which the setting of \cref{sec:setting} and the analysis of \cref{sec:theory} presuppose.
\emph{Coverage:} the menu contains a better candidate in the decisions that matter; a check recovers at most the best candidate checked.
\emph{Fidelity:} the instrument is sharper than the margins it orders, and it scores several candidates from the same current state, which a single real trial cannot do because it cannot replay one state.
\emph{Horizon:} the instrument scores a candidate over a horizon that reaches the events deciding the outcome; in Kinetix the simulator rolls out the same four control steps that the world model imagines.

\subsection{Cost accounting}
\label{app:prot-cost}

In Kinetix, world-model calls are counted per candidate as forward passes.
The draft costs one and the first read one more, and the four relaxed steps along the first direction reuse that read. This means that each rule makes two calls per candidate and \oursCalls{} per decision.
Instrument checks are counted in every setting per decision as the number of unique candidates rolled out by the instrument, the leader included; a full check costs $K$.
In Kinetix, planners with a wider menu are charged their own model calls as logged (\compCalls{} per decision for 80 candidates).
With a check priced at $r$ forward passes, a rule costs its forward passes plus $r$ times its checks per decision, and world-model-free rules cost $r$ times their checks.
In Kinetix, the cheapest world-model-free rule that reaches the success of \ours{} at two and at three checks needs \costFreeChecksOne{} and \costFreeChecksTwo{} checks. As a result, \ours{} is cheaper once $r$ exceeds \costBreakOne{} and \costBreakTwo{}.
Wall-clock in the Kinetix closed-loop runs also contains a diagnostic rollout of all 16 candidates at every decision, kept for the hard-decision statistics, and the machines were shared.
Rules are therefore ranked by these counts, and the Kinetix simulator, cheap here, stands in for an instrument that is costly.

On Meta-World, in the first group, the median decision of \ours{} takes \tdTimeEYodoMs{} ms, against \tdTimeENoneMs{} ms without checks and \tdTimeEAllMs{} ms when every candidate is checked (medians over 200 decisions per rule on one B200 GPU shared with other processes).
Imagining all 18 candidates once takes \tdTimeEImagineMs{} ms and one MuJoCo check about \tdTimeECheckMs{} ms. Consequently, here too the simulator stands in for a costlier checker.

On PushT, the larger LeWM search of \wallEqRounds{} search rounds of 300 candidates each took about 600\,s per decision (mean over 189 decisions on \wallEqStarts{} test starts) and succeeded on \wallEqLargeSuccess{} of them.
\ours{} with DINO-WM's plan took about 230\,s per decision (mean over 158 decisions of a separate timing record) and succeeded on \wallEqYodoSuccess{} of the \wallEqStarts{} (\cref{app:moved-cost}).
Both ran on B200 GPUs shared with other jobs.

As an anchor for such a cost, one iteration of a simulator-in-the-loop search at the settings its authors recommend takes \ssAnnealLo{} to \ssAnnealHi{} seconds of wall-clock for the diffusion-style annealing of DIAL-MPC \citep{xue2025dialmpc} (official code; \ssAnnealSteps{} simulator steps).
For Model-Based Diffusion trajectory optimization \citep{pan2024mbd} (official code; \ssDiffSteps{} simulator steps) it takes \ssDiffLo{} to \ssDiffHi{} seconds.
Both were measured on a Meta-World push start and an assembly start with a peak host memory of \ssMemGB{} GB.

%% file: sections/B_protocols.tex
\section{Experimental Details}
\label{app:protocols}

Every experiment has one protocol card: the world, the candidates, the instrument, the readout and the counting rule.
Most numbers in the paper come from the result files through one script that writes a macro file, and each macro carries the path of its source file.
\Cref{tab:setup} lists the setup of the ten settings of \cref{tab:breadth}.

\paragraph{Task groups and starts.}
The first group of Meta-World tasks consists of assembly, push-wall, pick-place-wall, button-press, push, pick-out-of-hole, drawer-close and window-close, and the setting with the 317M checker uses the first four.
The second group consists of basketball, bin-picking, door-lock, door-unlock, drawer-open, faucet-close, faucet-open and handle-press-side; it was chosen on development episodes by a rule fixed before testing, under which the planner falls short of full success and checking every candidate leaves room to gain.
The third group consists of hand-insert, handle-press, lever-pull, coffee-push, soccer, button-press-wall, box-close and stick-push.
LeWM uses 150 test starts per task: on PushT and Cube, the 50 starts of its official evaluation, which draws start and goal states from the trajectories of the released LeWM dataset, and 100 more drawn in the same way from that dataset, and on Reacher 150 starts drawn in the same way from newly recorded trajectories.

\providecommand{\devStartsMW}{80}\providecommand{\devStartsLeWMEach}{20}
\noindent\textbf{Development starts per setting.}
Every source order, noise level and tuned baseline is fixed on development starts that share no start with the counted test starts of its setting.
Each of the three Meta-World groups has 10 development starts per task, \devStartsMW{} in all, and the first two groups give 8000 decisions each (\cref{app:kappa-est}).
DINO-WM on Wall has \wallDevStarts{} development starts.
ManiSkill3 XArm6 has 50, and the error correlations use 20 of them (500 decisions).
LeWM has \devStartsLeWMEach{} development starts per task, \visDevStartsAll{} in all.
Kinetix has four evaluation keys on its 24 layouts, and NWM has two development positions.

\noindent\textbf{Top-$k$ and Check all on Wall.}
On Wall, top-$k$ and Check all choose among the planner's own 300 final plans, and \ours{} also checks the two outside proposals.
The Wall records of top-$k$ hold the 300 plans only: the earlier records of the two outside proposals contain no imagined score of the same decisions. Therefore, the proposals could not enter the ranking of top-$k$.
Check all rolls out the 300 plans, 100 times the three checks of \ours{}, and never checks the two outside proposals.
On the \wallEps{} test starts, \ours{} succeeds on \wallSrcTwo{} and Check all on \wallAll{}.
The leader fails on \wallRescueLeaderFailed{} of the \wallEps{} starts; all 300 planner plans fail on \wallRescueAllPlannerFailed{} of these, the outside proposals succeed on \wallRescueExternal{}, and Check all succeeds on \wallRescuePlanner{}.

\subsection{Implementation of \ours{} and the baselines}
\label{app:prot-rules}

This subsection specifies how \ours{} and each baseline of \cref{tab:breadth} choose which candidates to check.
All rules share the world model, the checker, the test starts and the number of checks per decision of their setting, including the check of the leader, and all of them choose among the checked candidates by their checked scores.

\paragraph{\ours{}.}
\begin{itemize}
\item \ours{} checks the leader first and then the outside proposals.
In every setting of \cref{tab:breadth}, the outside proposals fit into the remaining checks, and each of them is checked at every decision.
\item In Kinetix, an outside proposal is checked when its imagined score lies within one event weight of the leader's ($1.0$, the score of one predicted success or failure), which holds at almost every development decision.
\item Checks that remain go to the planner's own candidates whose imagined score differs from the leader's, drawn at random; in Kinetix, the draw first uses the candidates within one event weight of the leader.
\end{itemize}

\paragraph{Baselines.}
\begin{itemize}
\item \textbf{Top-$k$ by imagined score} checks the leader and the candidates that follow it in imagined score, skipping repeats of the leader.
On Wall, they are drawn from the planner's 300 plans, and plans with the same actions count once.
\item \textbf{Successive halving} \citep{karnin2013almost} uses the same number of simulator steps as \ours{}.
Its first round checks more candidates, the leader among them, over a short prefix, and the better half is then checked further.
On Wall, it checks four plans for 15 steps and extends the better two by 15 steps (90 steps, as in three full checks).
In Kinetix, it checks four candidates for one step and extends the better two by two steps (eight steps, as in two four-step checks).
\item \textbf{OCBA} \citep{chen2000simulation} spreads the checks according to a mean and a variance per candidate.
The mean is the imagined score.
The variance comes from the model's own ensemble where one exists (the value heads of TD-MPC2 and Newt, and the base model with two retrained seeds in Kinetix).
On Wall and in LeWM, where the model gives one prediction per plan, it is the variance of the imagination error of candidates of the same kind on the development starts.
\item \textbf{Ensemble disagreement} \citep{hansen2024tdmpc2,lakshminarayanan2017simple} checks the candidates on which the ensemble members disagree most.
The members are the value heads of TD-MPC2 and Newt, and in LeWM three models that score the same 302 candidates: the public model and two copies trained further with different seeds (9120 updates each, learning rate $5\times10^{-6}$).
It is not run on Wall, and in Kinetix the seed-disagreement rules spend fewer checks per decision than the equal-check protocol (\cref{app:from-main-alloc}).
\item \textbf{Learned reranker}, modeled on the re-ranking step of value-guided policy steering \citep{nakamoto2024steering}.
Gradient-boosted regression trees predict how much a candidate truly beats the leader from quantities the world model has already computed: the imagined score, its gap to the leader and its rank, the action distance to the leader, the distance between imagined end states where available, and the time in the episode.
The source of a candidate is not a feature.
The trees are trained on development decisions on which every candidate was checked, with hyperparameters chosen by five-fold cross-validation grouped by start, and are locked before testing.
The rule checks the leader and then the candidates with the largest predicted gain, skipping repeats.
\item \textbf{Order by development gain} replaces only the second step of \ours{}, ordering sources by their mean gain on the development starts, and therefore appears in the ablation (\cref{tab:ablation}).
When every outside proposal fits into the remaining checks, it checks the same candidates as \ours{}, as on PushT at all \lwPDevSameDec{} decisions.
\end{itemize}

\paragraph{Shared details.}
\begin{itemize}
\item Every rule restores the start of each check from the same saved state as \ours{}, and in Cube every rule resets the test starts through the same path.
\item In the fourth Meta-World setting, all rules read their checks from the same larger model, which scores with some sampling noise.
\item In Kinetix, the published rules ran in a later version of the closed-loop program, which draws the random fill-in checks with a different key.
\ours{} run in that version succeeds in \evBaseSlOneSameProg{} of 480 episodes, against \evBaseSlOne{} in \cref{tab:breadth}, and remains above every published rule.
\item Replaying a decision gives the same choice, and the checked scores agree up to floating-point noise (below $10^{-5}$ on Wall and about $10^{-3}$ in Kinetix, from GPU matrix products).
\end{itemize}

\subsection{Stability of the source order}
\label{app:kappa-est}

\ours{} uses only the order of the sources, not the values of $\hat\kappa_\sigma$.
To check how many development decisions this order needs, we resampled the development starts of each setting 10{,}000 times and recomputed $\hat\kappa_\sigma$ each time, and we re-estimated the seven-source order from fewer starts.
\begin{itemize}
\item \textbf{ManiSkill3 (three settings).} The hold-still script ($\hat\kappa_\sigma$ from 0.89 to 0.99) comes before the planner's candidates ($\hat\kappa_\sigma\ge0.996$) in every resample, already with 50 decisions on 20 starts.
\item \textbf{Meta-World groups 1 and 2} (80 starts, 8000 decisions each). The order of the script and the policy prior is kept in 97.5\% and 99.5\% of resamples.
\item \textbf{Seven sources} (ten development starts and 1000 decisions per task). In each of the eight tasks, every outside source comes before the planner's runner-up in every resample, while the order among the outside sources is kept in 3\% to 57\% of resamples (\cref{par:multisource}).
\item \textbf{Fewer starts.} Estimating the seven-source order from the first two, five and ten development starts of each task and replaying one remaining check on the 32{,}300 test decisions of the 323 test starts, the orders from two and five starts have mean rank correlations of \msoStabTwoRank{} and \msoStabFiveRank{} with the order from ten starts.
They recover \msoStabTwoPct\%, \msoStabFivePct\% and \msoStabTenPct\% of the check-all gain, against \rone{\msoFigRandomOne}\% for a random order of sources.
\end{itemize}
A second program recomputed every number, and the largest difference is below $10^{-14}$.

\subsection{Setup of the ten settings}
\label{app:moved-setup}

\input{tables/tab_setup}

The outside proposals differ in the input they use and in the cost they add.
The public policy, the 317M prior and DINO-WM's plan are learned models that need no task-specific design.
Four outside proposals act on the planner's observation: the two TD-MPC2 sources, the public policy, and DINO-WM's plan on Cube.
The hold-still script uses no input and commands zero motion. DINO-WM's plan also reads the actuator positions and velocities on PushT and the last three frames and actions on Reacher; \cref{tab:setup} lists the input of each outside proposal.
The MPPI plan on Wall uses the planner's own world model, and its extra rollouts are counted in the cost (\cref{sec:cost}).

A rule is scored by its success rate and by how much of the available gain it recovers.
We report the success rate over the test starts and the \emph{recovered fraction} of the check-all gain.
The \emph{check-all gain} is the success rate that checking every candidate adds over no check on the same starts.
The recovered fraction is the success that a rule gains over no check, divided by the check-all gain.
A recovered fraction of 0\% means that the checks did not help, and 100\% means that the rule does as well as checking every candidate.
A value above 100\% means that a few checks succeed more often than checking all candidates.
Values above 100\% arise because a short-horizon check misjudges candidates whose outcome is decided after the horizon, and among many checked candidates the best short-horizon score often belongs to such a candidate.

On \emph{decision records}, logged decisions on which every candidate was checked, the same ratio uses checked scores instead of success.
We call it the \emph{decision-level recovered fraction} (\cref{fig:kappa-law,fig:sevensource}; \cref{fig:sevensource} is in \cref{app:moved-analysis}).

\subsection{Protocol card: closed-loop Kinetix control}
\label{app:prot-kinetix}

\paragraph{Task and episodes.}
The 24 hand-made medium layouts of Kinetix \citep{matthews2024kinetix} (\texttt{h0} to \texttt{h19} and four arm layouts), each run with the same 20 evaluation keys (key seed 1), give 480 episodes per world and rule.
Success is the environment's own success signal.
Layout outcomes are close to all-or-nothing across keys. As a result, every comparison is also reported layout by layout.

\paragraph{Candidates.}
At each control step the planner holds $K=16$ candidates in a fixed proposal order: candidate 0 is the action of the public generalist policy (parameters fixed, SHA-256 prefix \texttt{6dc777ce}), candidate 1 is the no-op, candidates 2--12 set one motor or thruster, and candidates 13--15 modify the policy's action.
The policy is trained in the true simulator and does not read the world model, which makes candidate 0 the outside proposal.

\paragraph{World model and readouts.}
A learned stop-future graph world \citep{sanchezgonzalez2020learning} imagines the state at the first event or at a horizon of four control steps; each candidate costs two forward passes of the world model, the draft and the first read; the first correction then takes four relaxed steps of size $0.25$ along the direction of that read without further calls, \oursCalls{} calls per decision.
The event-dominant readout scores an imagined future by the predicted probability of success minus that of failure, plus $0.2$ times the reduction of the distance to the goal and, when no event is predicted, the discounted value of the public policy; the geometry readout uses the contact geometry of the imagined state and adds the same discounted policy value when no contact event occurs.
The imagined leader is the candidate with the highest imagined score, ties to the lowest index.

\paragraph{Instrument and counting.}
A check rolls the exact Kinetix simulator out from the current state for the same four control steps and scores the true outcome with the geometry readout; imagined scores use the readout named in each table.
Checks per decision count the unique candidates rolled out, the leader included; the leader is always checked under every rule except no check.
The final choice is the checked candidate with the best checked score.
Rivals whose imagined gap to the leader exceeds one event weight ($1.0$) are eligible only after all others.

\paragraph{Rules.}
\emph{No check} executes the imagined leader.
\emph{Random look, repeats skipped} (the random check, the strongest baseline and the reference of \cref{tab:main} in \cref{sec:pays}) checks the leader and $k$ rivals drawn uniformly from the rivals whose imagined score differs from the leader's by more than $10^{-6}$; \emph{random look, whole menu} draws the $k$ rivals uniformly from all non-leaders, repeats included. Every rule chooses among the candidates it checked.
\emph{\ours{}} checks the leader, then the outside proposal when its imagined score lies within one event weight of the leader's, then the other rivals within one event weight of the leader uniformly at random, then repeats of the leader (imagined score within $10^{-6}$) and the remaining rivals once those are exhausted. The earlier menu-order version took the earliest eligible rival in proposal order at $k=1$ and rivals in proposal order with repeats moved behind the others at $k=2$.
\emph{All checked} checks every candidate.

\subsection{Other settings}

\paragraph{Competitors and learned instruments.}
C-GNS \citep{rubanova2022constraint} and an iterative graph network are trained on the same twelve source tasks and data as the stop-future world.
As planners, each reads 80 structured candidates (\compCalls{} model calls per decision as logged) under the geometry readout; their runs took \compCgnsSec{} and \compIgnSec{} seconds of wall-clock and an estimated \compSteps{} environment steps.
As instruments, each replaces the exact simulator in the check of \cref{app:prot-kinetix}, for the same 16-candidate menu and the same counting rule.

\paragraph{Pixel world models.}
DINO-WM \citep{zhou2024dinowm} on PushT \citep{chi2023diffusion} uses the released checkpoint with a CEM small enough to roll every final candidate out in the simulator (horizon two, 16 candidates per iteration, four elites, two iterations, one executed step); the offline record holds \dinoDecisions{} decisions of 16 candidates (\dinoCands{} candidates) from eight test episodes, each candidate rolled out in the simulator.
DINO-WM has no re-imagination network. Consequently, its first look is a correction head trained for this study: a per-dimension affine map of the predicted patch and proprioceptive latents and the last action, $y=\gamma\odot x+Wa+b$, solved in closed form by ridge regression (ridge $10^{-3}$) on 288 predictions with their true latents from three development starts, with a truth-keeping term of weight $0.5$ chosen among $0$, $0.5$ and $1$ on the fourth; two and four reads apply the same head to its own output two and four times with the action fixed.
JEPA-WM \citep{terver2025jepawm} on Meta-World \citep{yu2019metaworld} reach and reach-wall uses the released checkpoints and planners of the same code base: CEM (official and with four times the samples and iterations), MPPI and gradient planning.
Scenes are screened on 16 development starts by a rule written before any check ran: no-check success between 30\% and 70\%, and among those the largest gap between checking every candidate and the strongest planner whose wall-clock is no lower than that of no check.
Checks score candidates in task units: among checked candidates that reach success the one closest to the goal is executed, and the leader otherwise (\cref{app:prot-mw}).

\subsection{Protocol card: Meta-World reaching test}
\label{app:prot-mw}

\paragraph{Starts.}
Fifty test starts (seeds 20--29, episodes 0--4), disjoint from the 16 development starts (seeds 10, 12, 14, 16, episodes 0--3).
Every rule runs on the same starts in ten chunks of five; a chunk counts only if it exits cleanly and holds exactly one record per start, and a chunk that fails either condition is rerun in a fresh directory.

\paragraph{Planner and menu.}
JEPA-WM with the released Meta-World checkpoint and the official CEM settings: horizon six, 300 candidates per iteration, ten elites, fifteen iterations.
The menu is the final iteration's 300 candidates; the leader is the candidate with the best imagined score.

\paragraph{Proposals.}
MPPI and gradient planning run on the same world model from the same state.
The scripted proposal is Meta-World's own reaching policy evaluated at the true current state and repeated over the horizon, with independent Gaussian noise on every action component, clipped to the action range; it never reads the world model.
Its noise scale is fixed on the development starts by a rule written before testing: the smallest scale at which the noisy script alone succeeds at most as often as CEM without a check and at least 60\% as often.
The rule gives scale \mwScriptNoise{}, at which the script alone succeeds on \mwScriptDev{} of 16 development starts against \mwNoneDev{} for no check. Therefore, the scripted proposal is a weaker planner than the one it assists.

\paragraph{Checks and counting.}
A check rolls a candidate out in the simulator from the restored current state; among the checked candidates that reach success, the one with the smallest final distance to the goal is executed, and when none reaches success the leader's plan is executed.
Random looks add distinct final-iteration CEM candidates to the leader.
Successes are counted per episode, with same-start gains and losses against no check and against the random look with the same number of checks.

\paragraph{Locks.}
Starts, arms, planner settings, wrapper and launcher hashes and the predictions were written before any test episode ran, in two lock files: the first fixes the menu and model-based proposals, the second adds the scripted source with its noise scale.
No development start is a test start, and no episode from a development start enters a test count.

\subsection{Protocol card: TD-MPC2 on Meta-World}
\label{app:prot-tdmpc}
The first four Meta-World columns of \cref{tab:breadth} share this card; \cref{tab:setup} gives their sizes.

\paragraph{World model and menu.}
The world model is the public TD-MPC2 multi-task model with 5M parameters on the 80-task state benchmark \citep{hansen2024tdmpc2}.
At each decision the menu holds the 16 candidates of MPPI's last iteration, scored by the world model's latent reward plus value.

\paragraph{Proposals.}
Two outside proposals of the same length are checkable but never enter the imagined ranking: Meta-World's scripted policy applied to the world model's own observation (the goal-observable state vector of the benchmark) with action noise, and the learned policy prior of the public 317M TD-MPC2 model, which reads the same state as the world model.
The noise of each was fixed per task on 10 development starts: the smallest of six levels at which the proposal alone succeeds no more often than the planner without a check and at least 60\% as often, or, when no level qualifies (the 317M policy on button-press), the level closest to that count.
Over the four tasks of the first admission rule, the proposals alone reach \tdScriptAlone{} and \tdPriorAlone{} of \tdOEps{} on the test starts, against \tdNone{} with no check.

\paragraph{Checks and choice.}
An exact check restores the MuJoCo state, applies the candidate's first three actions, each repeated twice (six environment steps, a horizon fixed on development starts), and restores the state again.
\ours{} checks the leader and the scripted proposal at one remaining check, and adds the 317M proposal at two.
The final choice is the checked candidate with the best checked score, which orders success within the check horizon, then the reward summed over it, then the distance from the end effector to the task's target position (the last decides only between candidates tied on the first two).

\paragraph{Tasks and starts.}
Tasks were admitted by a rule fixed before any test: contact tasks of Meta-World with no-check success in $[0.2,0.8]$ and an all-check gain of at least $0.2$ on 10 development starts, the four with the largest gain; each arm then ran the same 50 test starts per task.
Per-episode seeds are a base seed plus $1000\times$task plus episode, and the development base differed from the test base by one. Hence, nine test starts per task repeat a development start; they are removed from every count, leaving 41 per task.
Four further tasks were admitted by a second rule, also written before any of their tests: no-check success in $[0.2,0.7]$ and an all-check gain of at least $0.2$ on 10 development starts of a separate seed, the four with the largest gain, screening candidates in batches of eight until four qualified (24 screened): push, pick-out-of-hole, drawer-close and window-close.
Ten of their test starts per task (eleven for push) repeat a development start and are removed, leaving 40 (39 for push).
Their proposal noise is that of the most similar first task (push-wall, pick-place-wall and button-press), fixed in the same lock.
\Cref{tab:breadth} sums the eight tasks of the first group. The second and third groups use the same world model, menu, proposals and checks on the tasks listed at the start of this appendix, with 40 test starts per task.

\paragraph{Reference rows and the 317M checker.}
Executing the official MPPI plan of TD-MPC2 as is reaches \tdOfficial{} of \tdOEps{}, against \tdNone{} for the planner with no check.
Checking all candidates checks the 16 menu candidates and both proposals, 18 per decision.
With the 317M model as the instrument the rules and starts are the same and only the checked score changes (\cref{tab:app-tdc}); that family ran its own arms, the no-check arm included (\tdcNone{} of \tdcEps{}), and every comparison stays within one family.

\begin{table}[h]
\centering
\caption{\textbf{TD-MPC2 per task with the 317M model as the instrument} (successes of 41 test starts per task, the nine that repeat a development start removed; the 5M model is the world model). Random: menu candidates added to the leader at random; random check (repeats skipped): menu candidates whose imagined score differs from the leader's, added at random; all: the 16 menu candidates and both proposals.}
\label{tab:app-tdc}
\small
\setlength{\tabcolsep}{2.5pt}
\resizebox{\ifdim\width>\columnwidth\columnwidth\else\width\fi}{!}{%
\begin{tabular}{@{}lccccccc@{}}
\toprule
task & none & random (2) & random (3) & random check (3) & \ours{} (2) & \ours{} (3) & all (18)\\
\midrule
pick-place-wall & 16 & 17 & 16 & 24 & 32 & 35 & 34\\
assembly & 14 & 16 & 19 & 19 & 18 & 33 & 34\\
button-press & 26 & 26 & 30 & 28 & -- & 38 & 36\\
push-wall & 14 & 17 & 18 & 18 & 19 & 34 & 37\\
\bottomrule
\end{tabular}}
\end{table}

\subsection{Protocol card: DINO-WM Wall test}
\label{app:prot-wall}

\paragraph{World, task and planner.}
DINO-WM \citep{zhou2024dinowm} on its Wall task (wall-base) with the released checkpoint, planning from pixels with CEM: horizon \wallCemHorizon{}, \wallCemSamples{} candidates per iteration, \wallCemElites{} elites, \wallCemIters{} iterations, and \wallExecActions{} planned model actions executed per plan; every start holds one plan of \wallRollPerStart{} world-model rollouts.
The menu is the \wallCemSamples{} final candidates and the leader is the candidate with the best imagined score.

\paragraph{Execution and choice.}
Each Wall episode is one decision: every arm plans once and executes the chosen plan of six model steps, thirty simulator steps, which is also the length of every check except in successive halving, which first checks four plans for fifteen simulator steps and then two of them for fifteen more. With no check the planner executes the CEM mean plan; the leader that the other arms check first is the candidate with the best imagined score. An arm that checks acts on the checked candidate with the best true outcome: a candidate that reaches the goal first, and otherwise the one whose final state lies closest to it. The checked plan and the executed plan are the same actions. For this reason, a check sees exactly what the execution will do.

\paragraph{Starts and split.}
The \wallDevStarts{} development starts (seed \wallDevSeed{}, episodes \wallDevEpLo{}--\wallDevEpHi{}) serve to lock the proposal noise and to check the pipeline.
The \wallEps{} test starts are seeds \wallTestSeedLo{}--\wallTestSeedHi{} with \wallTestPerSeed{} episodes each. This means that no test start is a development start; every arm runs the same starts in chunks of one seed, and the start of an episode follows from the benchmark's fixed formula of seed and episode index, recorded in the episode list.

\paragraph{Proposals.}
The scripted route heads for the middle of the door in the wall and then for the goal, computed from the simulator state (current point, wall, door and goal) and never from the world model.
Its Gaussian action noise is locked on the development starts before any test run: the smallest amplitude whose success on the \wallDevStarts{} development starts lies between 30\% and 70\%; amplitudes \wallDevAmps{} reach \wallDevSucc{} of \wallDevStarts{}, and \wallNoiseAmp{} is locked.
The MPPI proposal runs on the same world model and state with \wallMppiIters{} iterations of \wallMppiSamples{} samples, the temperature and standard deviation bounds of the JEPA-WM MPPI proposal (\cref{app:prot-repro}), and reads the world model.

\paragraph{Checks, selection and success.}
A check restores the simulator state of the decision, rolls the candidate plan out, and restores the state again; a start whose restore fails is excluded from every count, and all \wallEps{} starts of every arm restored cleanly.
Among the checked plans the one with task success first and then the smallest distance of the final state to the goal is executed; success is the environment's own \texttt{eval\_state}, the goal distance below \wallSuccRadius{}.

\paragraph{Arms and budget.}
Seven arms: no check; a random look at one and at two remaining checks (the leader plus random menu rivals other than the leader); \ours{} with the scripted route (one remaining check) and with the scripted route and the MPPI proposal (two remaining checks, \wallChecksPerStart{} plans checked per start); every final candidate checked; the scripted route alone.
World-model rollouts per start: \wallRollPerStart{} for no check, the random looks, every candidate checked and \ours{} at one remaining check, and \wallRollTwoPerStart{} for \ours{} at two remaining checks, \wallExtraRollPct\% more, all from the MPPI proposal.

\paragraph{Lock and files.}
The arms, starts, noise amplitude and selection rule were written to a lock file on 2 November 2026 before any test run, together with the SHA-256 prefixes of the measurement entry (\texttt{\wallHashMeasure}), its hooks (\texttt{\wallHashHooks}), the launcher (\texttt{\wallHashLauncher}) and the noise-screening script (\texttt{\wallHashNoise}); results are in \cref{tab:breadth}.
The 100 test starts added later (seeds 134--153) have their own lock file, with a revised hooks file (\texttt{f9fc7368}) and the same measurement entry.

\subsection{Protocol card: ManiSkill3 pick cube with Newt}
\label{app:prot-maniskill}
\paragraph{World, task and planner.}
The world model is the public multi-task Newt checkpoint with 20M parameters \citep{hansen2025newt}, which reads the state; the task is ManiSkill3 pick cube with the XArm6 arm \citep{tao2025maniskill3}, with a four-dimensional action and 25 decisions per episode.
Newt plans with its official MPPI at one eighth of the official sampling budget, one iteration of 64 samples, and the leader is the plan that MPPI returns; the menu holds the planner's candidates of \cref{tab:setup}.

\paragraph{Proposal.}
The outside proposal is a hold-still script that reads no input and commands zero motion; the world model scores and the environment executes the same all-zero action.
Executed alone, the script succeeds on \msPropAlone{} of \msEps{} test episodes.

\paragraph{Starts and error correlation.}
The \msEps{} test starts are the environment seeds 62361106 to 62361305, and the 50 development starts the seeds 51261106 to 51261155.
The error correlations of the two sources come from 500 decisions on 20 development starts: \msKapXaHold{} for the hold-still script and \msKapXaRun{} for the planner's other candidates. As a result, \ours{} checks the script next to the leader at every decision.

\paragraph{Checks and success.}
A check rebuilds the decision's true state by replaying the episode's actions from its start and rolls the candidate out for four simulator steps.
Every rule makes two checks per decision, the leader's included, and success is the task's own success flag in ManiSkill3.

\subsection{Protocol card: LeWM on PushT, Cube and Reacher}
\label{app:prot-lewm}
\paragraph{World model and planner.}
LeWM \citep{maes2026lewm} plans from pixels with the CEM of its released planning library (version 0.1.1): 300 samples, 30 elites and 30 iterations over five action blocks of five environment steps.
The leader is the plan that CEM returns, and the menu holds the 301 planner candidates of \cref{tab:setup}.
The tasks are PushT \citep{chi2023diffusion}, OGBench Cube \citep{park2025ogbench} and Reacher.

\paragraph{Proposals.}
The outside proposal is a plan of DINO-WM \citep{zhou2024dinowm}: on PushT the official DINO-WM CEM planner, which also reads the actuator positions and velocities, on Cube the DINO-WM Cube planner, which reads the planner's observation, and on Reacher a DINO-WM plan that reads the last three frames and actions (\cref{tab:setup}).
The ensemble of the ensemble-disagreement rule is described in \cref{app:prot-rules}.

\paragraph{Starts.}
Each task has \lwEps{} test starts, drawn as described at the start of this appendix.
Starts that are already successful at the first step count as successes for every rule: one on PushT and 52 on Cube.

\paragraph{Checks and success.}
A check restores the true simulator state (on PushT the angle before position and velocity) and rolls the candidate out for 25 environment steps, the length of one plan.
Every rule makes two checks per decision, the leader's included, and success follows the official LeWM evaluation.

\subsection{Protocol card: real-world navigation with NWM}
\label{app:nwm}

\paragraph{Data and positions.}
The positions come from the held-out recordings of RECON \citep{shah2021rapid}: 54 test positions from \nwmDistinctRecordings{} recording segments and two development positions, with no segment shared between development and test.
Each position gives the current image, the goal image and the recorded trajectory between them.

\paragraph{Planner and leader.}
The small model, NWM-S, is the released CDiT-S/2 checkpoint of NWM \citep{bar2025navigation}, with 49M parameters. It plans with the official planner: it draws 193 candidate routes with a fixed seed, imagines each three times, ranks the first 120 by the distance between the imagined final frame and the goal image, and executes the mean of its top five routes, which is the leader.
The larger search ranks the first 149, 164 or 193 routes of the same draw. Consequently, it contains every candidate of the official planner and adds only new ones.

\paragraph{Checks, proposals and compute.}
A check imagines a route three times with NWM-XL, 250 diffusion steps each, and scores it by the same frame distance; the executed route is the checked one with the best score, and every rule checks the leader first.
NoMaD \citep{sridhar2024nomad} proposes routes from the current image and the goal image; \ours{} checks them in order of imagined score, highest first (Step~2 of \cref{sec:method}).
One rollout of NWM-XL costs 14.58 times one of NWM-S in floating-point operations. Therefore, the larger search adds 29, 44 and 73 candidates, the cost of checking the leader and one, two or four more routes.

\paragraph{Metrics.}
As in the evaluation of NWM, we report the absolute trajectory error of the executed route against the recorded trajectory, lower is better; the relative pose error moves the same way: \nwmPaperRpe{} for the official planner, \nwmSearchTwoRpe{} for the larger search and \nwmYodoTwoRpe{} for \ours{} with two remaining checks.
Ties between candidate routes were broken by sorting on the processor at 42 positions and on the graphics card at the original precision at the other 12; the order used at each position is stored with its record.

\providecommand{\nwmSelQualOld}{28}\providecommand{\nwmSelRankTurnOld}{6}\providecommand{\nwmSelRankPoleOld}{5}\providecommand{\nwmSelRankStraightOld}{10}
\noindent\textbf{Choice of the three example positions.}
The three positions of \cref{fig:nwm-routes} were chosen by a rule written before the choice.
The rule keeps the held-out positions at which \ours{} with two remaining checks has a lower route error than both the larger search and top-$k$ by imagined score, and ranks them by the smaller of the two differences.
From the leading positions of this ranking it takes three whose recordings show a turn, a pass by a pole that the images confirm and a straight drive.
When the rule was applied, under the candidate order in use at that time, \nwmSelQualOld{} of the 54 positions met the condition, and the turn, the pole pass and the straight drive ranked \nwmSelRankTurnOld{}, \nwmSelRankPoleOld{} and \nwmSelRankStraightOld{}.
The figure draws the routes that \ours{} executes in the runs of \cref{tab:nwm}; at each of the three positions the executed route has a lower route error than both the larger search and top-$k$.

\providecommand{\nwmCI}[2]{$[\pgfmathprintnumber[fixed,precision=1]{#1},\,\pgfmathprintnumber[fixed,precision=1]{#2}]$}%
\paragraph{Three outside policies.}
The second test uses NoMaD, ViNT and GNM, each proposing a five-waypoint route, on 43 test positions from 32 recording segments, fixed before scoring; in this test NWM-XL imagines each route once.
With one remaining check, the route error of \ours{} minus that of each comparison has these 95\% intervals when whole recording segments are resampled (20{,}000 draws): \nwmCI{\nwmFiveFortyThreeOneImaginedLowSeg}{\nwmFiveFortyThreeOneImaginedHighSeg}\,cm against checking the source with the best imagined score, \nwmCI{\nwmFiveFortyThreeOneRandomLowSeg}{\nwmFiveFortyThreeOneRandomHighSeg}\,cm against a random source order, \nwmCI{\nwmFiveFortyThreeOneRerankLowSeg}{\nwmFiveFortyThreeOneRerankHighSeg}\,cm against the learned reranker and \nwmCI{\nwmFiveFortyThreeOnePlannerLowSeg}{\nwmFiveFortyThreeOnePlannerHighSeg}\,cm against the official planner.

\subsection{Reproducibility details}
\label{app:prot-repro}

\paragraph{graph world model.}
An encode--process--decode graph network \citep{sanchezgonzalez2020learning} with one message-passing round; every module is a three-layer tanh MLP of width 256 with layer normalization, latent width 32, 773{,}259 parameters.
Each node outputs a seven-dimensional motion correction added to constant-velocity extrapolation, three first-event logits (continue, first success, first failure) and a stop-time logit.
The draft reads constant-velocity extrapolation; the re-imagination read appends the candidate future to the node features and rebuilds the edge features from it, with the same weights.
Training uses Adam at a constant learning rate $10^{-4}$ in four stages (225{,}000 updates in total, the last 25{,}000 per world), batches of four same-state groups of 16 candidates, a loss of $0.1$ times the draft loss plus $0.9$ times the mean over four full re-reads, each with masked motion error, the within-group differential error, first-event cross-entropy and $0.1$ times stop-time error.
Correction starts are true futures with tangential noise ($p=0.5$, $\sigma=0.1$) or the model's own stopped drafts; the two input-trust worlds change only $p$ and $\sigma$ (noisy-truth: $p=0.5$, $\sigma=0.03$; held-out: the model's own stopped drafts only), the truth-keeping world adds the loss of reading the true future with weight 1, and the action-contrast world samples groups whose candidates reach at least two first-event classes with probability $0.25$.
Data: twelve large Kinetix tasks (grasp\_easy, catapult, cartpole\_thrust, hard\_lunar\_lander, mjc\_half\_cheetah, mjc\_swimmer, mjc\_walker, h17\_unicycle, chain\_lander, catcher\_v3, trampoline, car\_launch) at execution noise 0 and 0.1, 2{,}048 parallel environments for 256 steps each, with columns 0--1535 for training, 1536--1791 for development and 1792--2047 held back; 17.5 million candidate futures with true outcomes.

\paragraph{Public policy and readouts.}
The outside proposal is the released Kinetix general agent sfl-1m-envs \citep{matthews2024kinetix} (Hugging Face mbeukman/Kinetix-Checkpoints, parameter file SHA256 prefix 6dc777ce; an entity transformer with five-layer actor and critic heads, 786{,}369 parameters); candidate 0 is one sample of its action distribution.
The readouts use the policy's discount $0.995$ per control step and distance-reward coefficient $0.2$.

\paragraph{Kinetix closed loop.}
The 24 medium hand-designed layouts of Kinetix (m/h0 to m/h19 and the four m/arm layouts) are run under 20 evaluation keys split from PRNGKey(1); the three runs of \cref{tab:main} share this one set of 20 test keys. Hence, their differences reflect recompilation of the controller and GPU non-determinism. The development records of the error-correlation estimates use four evaluation keys that the local controller generated from seed 9001, disjoint from every test key of \cref{tab:main}: compared key by key with the \keyTestCount{} test keys on the first-step candidate sets of all 24 layouts, none of the \keyCombosTotal{} combinations of a development key and a test key coincides (\keyCombosIdentical{} identical combinations), and the per-layout agreement of single-step sets between a development key and a test key (\keyCoincideDevTest{}) is at the level between two test keys (\keyCoincideTestTest{}), the overlap of fixed candidate menus. The checker-side records use keys of the first test key group and serve only the checker mechanism.
Episodes last at most 256 control steps; each candidate command is held for four steps of $1/30$~s and the planner replans after every executed step.
Random looks draw their rivals from the evaluation-key chain, and the simulator key for checks is fold\_in(key(91031), step).
Ties in the leader and in the final choice go to the lowest index.

\paragraph{JEPA-WM settings.}
The Meta-World checkpoint mw\_jepa-wm (SHA256 prefix c3297772) combines a DINOv2 ViT-S/14 encoder (22.1M parameters) and a six-layer AdaLN predictor (17.6M) at $224\times224$; code from facebookresearch/jepa-wms at commit 13cf1d9.
CEM uses horizon six, 300 candidates, ten elites and fifteen iterations, and the official planner executes three steps; CEM with four times the samples uses 1{,}200 candidates and 60 iterations; MPPI uses the same sizes with temperature $0.5$ and standard deviation bounds $[0.05, 2.0]$; gradient planning runs 100 steps of learning rate 1.0 with action noise $0.003$.
Episodes last 100 environment steps with frame skip five; success is the environment's own flag (end effector within $0.05$ of the goal).
Random generators for MPPI, random rivals and the scripted noise are seeded per seed, episode and decision; every episode resets the planner's generators.

\paragraph{Hardware.}
All closed-loop and pixel runs used NVIDIA B200 GPUs.

\subsection{Code and result files}
\label{app:prot-code}

The code of each experiment consists of the controller that runs it, the summary script that reads its result files, and the macro generator that writes every number of the paper:
the closed-loop controller with simulator checks (event-dominant and geometry readouts), the controller for the held-out procedure with the locked rule, the seven-world summary script, the mechanism analysis of the proposal order, the competitor and learned-instrument controllers, and the pixel world-model wrappers for DINO-WM and JEPA-WM.
Rerunning a rule under a recompiled controller changes the rounding of near-tied imagined scores: with the same world model, policy, menu, layouts and keys, no check reaches \geoNoneLo{} to \geoNoneHi{} over four controllers under the geometry readout and \evNoneRerunLo{} to \evNoneRerunHi{} over two under the event-dominant readout. For this reason, every comparison in this paper is made within one controller, and the macro file names the controller and run directory of every count.
Every run directory holds its full result file, the exact configuration it ran with, its exit status, a memory log and its standard output; an index file maps every directory to the table cell that uses it.

%% file: tables/tab_setup.tex
\begin{table*}[t]
\centering
\caption{\textbf{Setup of the ten settings}, in the column order of \cref{tab:breadth}. Candidates are the planner's candidates plus the outside proposals, checks per decision include the check of the leader, and the parentheses after each outside proposal give the input it uses. A check sets the simulator to the true state and rolls the candidate out for the given number of simulator steps (steps per check); in the fourth row the larger world model imagines the check instead.}
\label{tab:setup}
\footnotesize
\setlength{\tabcolsep}{2.5pt}
\begin{tabular}{@{}>{\raggedright\arraybackslash}p{0.165\textwidth}>{\raggedright\arraybackslash}p{0.107\textwidth}>{\raggedright\arraybackslash}p{0.085\textwidth}>{\raggedright\arraybackslash}p{0.08\textwidth}ccc>{\raggedright\arraybackslash}p{0.22\textwidth}c@{}}
\toprule
setting & world model & planner & checker & \begin{tabular}[b]{@{}c@{}}steps per\\check\end{tabular} & \begin{tabular}[b]{@{}c@{}}candidates\\{\scriptsize planner's}\\{\scriptsize + outside}\end{tabular} & \begin{tabular}[b]{@{}c@{}}checks per\\decision\end{tabular} & outside proposals (input) & \begin{tabular}[b]{@{}c@{}}test\\episodes\end{tabular}\\
\midrule
Meta-World, group 1 (8 tasks) & TD-MPC2 (5M) & MPPI & simulator & 6 & 16 + 2 & 3 & scripted controller with action noise (planner's observation); policy prior of TD-MPC2 317M (planner's observation) & 323\\
Meta-World, group 2 (8 tasks) & TD-MPC2 (5M) & MPPI & simulator & 6 & 16 + 2 & 3 & the two proposals of the first row & 320\\
Meta-World, group 3 (8 tasks) & TD-MPC2 (5M) & MPPI & simulator & 6 & 16 + 2 & 3 & the two proposals of the first row & 320\\
Meta-World, larger model checks (4 tasks) & TD-MPC2 (5M) & MPPI & TD-MPC2 (317M), imagined & 0 & 16 + 2 & 3 & the two proposals of the first row & 164\\
\addlinespace[2pt]
Wall & DINO-WM & CEM & simulator & 30 & 300 + 2 & 3 & noisy route through the door (true state); MPPI plan (planner's world model) & 150\\
\addlinespace[2pt]
ManiSkill3 pick cube, XArm6 & Newt (20M) & MPPI, 64 samples, 1 iteration & simulator & 4 & 8--9 + 1 & 2 & hold-still script (no input) & 200\\
\addlinespace[2pt]
PushT & LeWM & CEM & simulator & 25 & 301 + 1 & 2 & DINO-WM's plan (images plus actuator state) & 150\\
OGBench Cube & LeWM & CEM & simulator & 25 & 301 + 1 & 2 & DINO-WM's plan (planner's observation) & 150\\
Reacher & LeWM & CEM & simulator & 25 & 301 + 1 & 2 & DINO-WM's plan (last three frames and actions) & 150\\
\addlinespace[2pt]
Kinetix & graph model & structured action menu & simulator & 4 & 15 + 1 & 2 & public policy (planner's observation) & 480\\
\bottomrule
\end{tabular}
\end{table*}

%% file: sections/F_results.tex
\renewcommand{\dmark}{\textsuperscript{$\dagger$}}%
\providecommand{\pctone}[1]{\pgfmathparse{100*(#1)}\pgfmathprintnumber[fixed,precision=1,fixed zerofill]{\pgfmathresult}}
\providecommand{\lawk}[1]{\pgfmathprintnumber[fixed,precision=2,fixed zerofill]{#1}}%
\providecommand{\lawKinOwnDecBase}{11{,}611}\providecommand{\lawKinOwnKapBase}{0.5385}\providecommand{\lawKinOwnShareBase}{0.4955}
\providecommand{\lawKinOwnDecNoisy}{11{,}705}\providecommand{\lawKinOwnKapNoisy}{0.6640}\providecommand{\lawKinOwnShareNoisy}{0.5349}
\providecommand{\lawKinOwnDecHold}{12{,}930}\providecommand{\lawKinOwnKapHold}{0.5750}\providecommand{\lawKinOwnShareHold}{0.5841}
\providecommand{\lawKinPubDecBase}{9{,}030}\providecommand{\lawKinPubKapBase}{0.5695}\providecommand{\lawKinPubShareBase}{0.5230}
\providecommand{\lawKinPubDecNoisy}{8{,}546}\providecommand{\lawKinPubKapNoisy}{0.6653}\providecommand{\lawKinPubShareNoisy}{0.7385}
\providecommand{\lawKinPubDecHold}{9{,}516}\providecommand{\lawKinPubKapHold}{0.5861}\providecommand{\lawKinPubShareHold}{0.6190}
\providecommand{\lawTdDec}{600}\providecommand{\lawJwDec}{277}
\providecommand{\lawLwDecPushT}{154}\providecommand{\lawLwDecCube}{139}\providecommand{\lawLwDecReacher}{152}
\providecommand{\lawNoiseDec}{8000}\providecommand{\lawNoiseEps}{80}\providecommand{\lawNoiseGridLo}{0.01}\providecommand{\lawNoiseGridHi}{3.2}\providecommand{\lawNoiseGridN}{ten}
\providecommand{\lawNoiseTargets}{0.75, 0.85, 0.90 and 0.95}
\providecommand{\sevenPriorSizes}{1M, 5M, 19M, 48M and 317M}
\providecommand{\lawFitLevel}{59}\providecommand{\lawFitKnee}{0.61}\providecommand{\lawFitAtA}{37}\providecommand{\lawFitAtB}{22}\providecommand{\lawFitAtC}{16}
\providecommand{\cgOneAllSuccess}{266}\providecommand{\cgOneAllFails}{57}\providecommand{\cgOneAllOnly}{36}\providecommand{\cgOneYodoOnly}{30}
\providecommand{\cgTwoStarts}{320}\providecommand{\cgTwoAllSuccess}{286}\providecommand{\cgTwoAllFails}{34}\providecommand{\cgTwoAllOnly}{23}\providecommand{\cgTwoYodoOnly}{25}
\providecommand{\sameStartWLCubeEnsWin}{11}\providecommand{\sameStartWLCubeEnsLoss}{1}
\providecommand{\tdTimeEThreeChecksMs}{28}
\providecommand{\lewmEstEmbDim}{192}\providecommand{\lewmEstHidden}{128}\providecommand{\lewmEstEpochs}{300}\providecommand{\lewmEstFramesPerEp}{40}\providecommand{\lewmEstEps}{20}
\providecommand{\lewmEstSplitTrainEps}{16}\providecommand{\lewmEstSplitTrainFrames}{640}\providecommand{\lewmEstSplitHeldEps}{4}\providecommand{\lewmEstSplitHeldFrames}{160}
\providecommand{\lewmEstMedAngOne}{0.04}\providecommand{\lewmEstMedAngTwo}{0.04}\providecommand{\lewmEstMeanAngOne}{0.34}\providecommand{\lewmEstMeanAngTwo}{0.43}
\providecommand{\lewmEstBothSmall}{0.4625}\providecommand{\lewmEstMedVelOne}{1.5}\providecommand{\lewmEstMedVelTwo}{2.4}
\section{Additional Results}
\label{app:results}
\label{app:moved}

Each subsection answers one question raised by \cref{sec:experiments}.
Closed-loop counts in Kinetix are successes of 480 episodes (24 layouts $\times$ 20 evaluation keys).

\subsection{Three common ways of re-evaluating candidates}
\label{app:moved-waste}

\begin{figure}[t]
\centering
\includegraphics[width=0.6\textwidth]{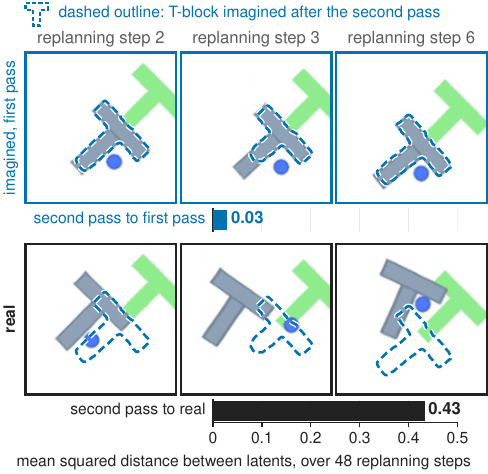}
\caption[From pixels, a second correction pass barely moves the imagined T-block]{\input{figures/fig_reread_pusht_caption}}
\label{fig:reread-pusht}
\end{figure}

Three common ways of spending extra computation produce new scores whose errors closely follow the leader's error. Therefore, these new scores rarely change the decision.
The three ways are imagining again with the same model, checking the planner's own runner-up, and learning a checker from the world model's data.
The pattern resembles language models, where self-correction without outside feedback rarely improves answers \citep{huang2024cannot}.
Imagining again repeats the first imagination's error, the runner-up has nearly the leader's error, and a checker trained on the world model's data repeats part of the world model's error.
In all three ways little error difference remains for a check to reveal (\cref{thm:ind}).
The three paragraphs below show this for each way.

\paragraph{Imagining again.}
Imagining a candidate again with the same model adds almost no new information.
Many world models refine an imagined future with a learned correction pass.
The pass is a network that takes the predicted future as input and returns an improved one, and it can be applied again.
Imagining a candidate again means applying this pass a second time, which we call the \emph{second pass}.
The pass is trained once, on the model's own uncorrected predictions.
The first pass already makes the systematic corrections that the pass has learned.
Applied a second time, the pass finds little left to correct. Hence, the prediction and its error change little.

The error that remains after further passes stops falling at a level fixed at training time, and for DINO-WM it grows again after the second pass (\cref{fig:waste}a, shown in \cref{app:moved-analysis}).
A further pass can change a choice only through the change of its error, and that change is bounded by how far the pass moves the predicted states (\cref{cor:ind-reread}).
On PushT, where DINO-WM plans from images, a second pass leaves the imagined T-block where the first pass put it (\cref{fig:reread-pusht}).
In both world models of \cref{fig:waste}a, a second pass costs another forward pass and changes almost nothing. For this reason, \ours{} imagines each candidate once and spends the computation on checks.

\paragraph{Checking the planner's own candidates.}
The runner-up of a converged sampling planner has a high error correlation with the leader.
A sampling planner such as CEM or MPPI converges. This means that its final candidates lie close to the leader in action space.
When the imagination error changes smoothly with the action, two nearby candidates carry nearly the same error.
The error difference $\delta_j$ of the runner-up, and with it the gain of its check, is therefore bounded by the distance between the two actions (\cref{prop:ind-disp}).
A better-converged search makes this gain smaller.
On OGBench Cube, the world model imagines the leader and the runner-up holding the cube, and both drop it (\cref{fig:teaser}).
An outside proposal comes from a separate controller, outside the search that selected both the leader and the runner-up for their high imagined scores.
The error of an outside proposal therefore differs more from the leader's (\cref{sec:theory,sec:analysis}).

\paragraph{Learning a checker from the world model's data.}
A checker learned from the world model's data copies part of the world model's error.
The checker's error on a candidate is a \emph{copied fraction} $\rho$ of the world model's error plus an error of its own (\cref{cor:ind-checker}).
A copied fraction of 0 means that the checker's error is unrelated to the world model's, and a copied fraction of 1 means that the checker repeats the world model's error.
The copied part points in the same direction as the world model's error and confirms the leader's overestimated score. As a result, only the checker's own error can reverse the ranking.
As $\rho$ approaches one, the copied part blocks the corrections that a check should make, and the checker's own noise only reshuffles rankings that were right.
Checking then becomes worse than not checking.

A much larger checker copies little of the world model's error, and a checker of the same capacity copies most of it.
A much larger checker trained on the same data avoids the mistakes that the small model makes from limited capacity.
The largest TD-MPC2 model \citep{hansen2024tdmpc2} checking the smallest one is such a case.
The learned reranker of \cref{sec:setup}, as in value-guided policy steering \citep{nakamoto2024steering}, chooses which candidates the exact checker evaluates instead of scoring them.
Its inputs are the world model's outputs. Consequently, its choices follow the world model's error as well.
A checker is useful to the extent that its error is independent of the world model's.

One design follows from the three results: imagine once, skip the repeats of the leader, and check where the errors differ.

\subsection{Main results}
\label{app:moved-results}

\begin{figure*}[t]
\centering
\includegraphics[width=\textwidth]{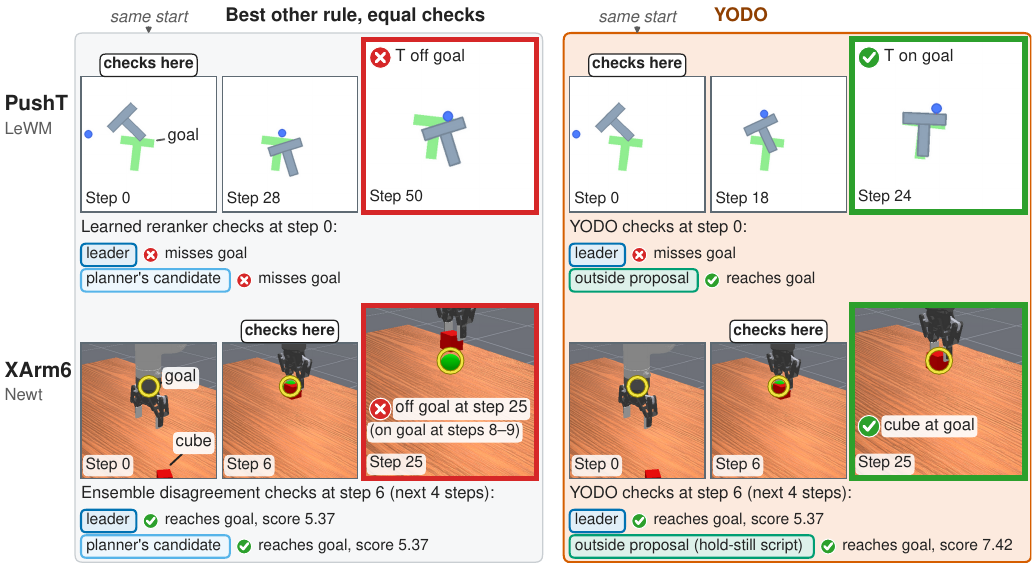}
\caption[From the same start, the best other rule checks the planner's own candidates and fails, while YODO checks an outside proposal and succeeds]{\input{figures/fig_samestart_caption}}
\label{fig:samestart}
\end{figure*}

\ours{} also wins more starts than the best other method of each setting.
Among the starts that only one of the two methods solves, \ours{} has the larger share in each of the nine settings with per-start records (all but Kinetix).
On the first Meta-World group, for example, \ours{} alone solves \sameStartWLMWaWin{} starts and the other method alone solves \sameStartWLMWaLoss{}.
On PushT and Reacher, \ours{} fails none of the starts that the other method solves.
\Cref{fig:samestart} follows such starts.

\noindent\textbf{Starts that only one method solves, in every setting.}
Each row compares \ours{} with the strongest other method of the setting in \cref{tab:breadth}, run on the same starts with the same checker and the same number of checks.
\begin{center}
\footnotesize
\setlength{\tabcolsep}{5pt}
\begin{tabular}{@{}llcc@{}}
\toprule
setting & other method & \ours{} only & other only\\
\midrule
Meta-World, group 1 & ensemble disagreement & \sameStartWLMWaWin & \sameStartWLMWaLoss\\
Meta-World, group 2 & ensemble disagreement & \sameStartWLMWbWin & \sameStartWLMWbLoss\\
Meta-World, group 3 & ensemble disagreement & \sameStartWLMWSetThreeWin & \sameStartWLMWSetThreeLoss\\
Meta-World, larger model checks & ensemble disagreement & \sameStartWLMWcWin & \sameStartWLMWcLoss\\
Wall & OCBA & \sameStartWLWallWin & \sameStartWLWallLoss\\
ManiSkill3 XArm6 & ensemble disagreement & \sameStartWLXArmWin & \sameStartWLXArmLoss\\
PushT & learned reranker & \sameStartWLPushTWin & \sameStartWLPushTLoss\\
OGBench Cube & ensemble disagreement & \sameStartWLCubeEnsWin & \sameStartWLCubeEnsLoss\\
Reacher & random checking & \sameStartWLReacherWin & \sameStartWLReacherLoss\\
\bottomrule
\end{tabular}
\end{center}
On Wall the difference is one start, and on PushT, Cube and Reacher the other method solves at most one start that \ours{} fails.

\begin{figure}[t]
\centering
\includegraphics[width=0.6\textwidth]{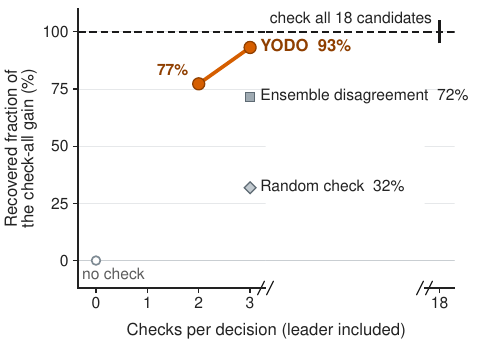}
\caption[Checking a sixth of the candidates recovers most of the gain of checking all of them]{\input{figures/fig_cost_caption}}
\label{fig:cost}
\end{figure}

A few checks recover most of the gain of checking every candidate.
\ours{} equals or exceeds checking every candidate with far fewer checks on Meta-World group 2, Wall and PushT (\cref{tab:breadth}).
Checking every candidate picks the highest of many short-horizon scores, and that score can belong to a candidate that fails after the horizon (\cref{sec:results}).
Checking every candidate leaves starts unsolved that \ours{} solves with a sixth of the checks.
On the first Meta-World group, Check all succeeds on \cgOneAllSuccess{} of \tdEEps{} starts and fails on the other \cgOneAllFails{}; \ours{} solves \cgOneYodoOnly{} of those \cgOneAllFails{} starts, and Check all solves \cgOneAllOnly{} starts that \ours{} fails.
On the second group, Check all succeeds on \cgTwoAllSuccess{} of \cgTwoStarts{} starts and fails on \cgTwoAllFails{}; \ours{} solves \cgTwoYodoOnly{} of those \cgTwoAllFails{}, and Check all solves \cgTwoAllOnly{} starts that \ours{} fails.
On the first group of Meta-World tasks, three checks per decision recover most of the gain of checking all 18 candidates, far more than random checking (\cref{fig:cost}).
On the same starts, \ours{} succeeds in \tdESlTwoVsDedupTwoGain{} episodes in which random checking fails, and random checking succeeds in \tdESlTwoVsDedupTwoLoss{} episodes in which \ours{} fails.

With a larger checker and on a second group of tasks, three checks recover nearly all of the check-all gain.
When the 317M model is the checker, three checks recover \tdcSlTwoRec\% of its check-all gain, against \tdcDedupTwoRec\% for random checking.
On the second group of Meta-World tasks, three checks even do slightly better than checking all 18 candidates.

In the image-based settings, \ours{} recovers more of the check-all gain than the best other method of each setting.
LeWM ranks 302 candidates per decision on PushT, Cube and Reacher, and two checks cover fewer than one candidate in a hundred.
Two checks recover these fractions of the gain of checking all candidates:

\begin{itemize}
\item PushT: \tvRecYodoPushT\% for \ours{} and \tvRecBestOtherPushT\% for the best other method.
\item Cube: \tvRecYodoCube\% for \ours{} and \tvRecBestOtherCube\% for the best other method.
\item Reacher: \tvRecYodoReacher\% for \ours{} and \tvRecBestOtherReacher\% for the best other method.
\end{itemize}

Which candidates are checked matters more than how many are searched.
Spending the same world-model calls on a larger search helps little (\cref{sec:cost} compares running time).
The success rates on the \lwEps{} starts of each task are:

\begin{itemize}
\item PushT: \pctone{\lwPYodo/\lwEps}\% for \ours{} and \pctone{\lwCostPNoCheck/\lwEps}\% for a larger LeWM search with the same world-model calls (\cref{app:moved-cost}).
\item Cube: \pctone{\lwCYodo/\lwEps}\% for \ours{} and \pctone{\lwCostCNoCheck/\lwEps}\% for the larger search.
\item Reacher: \pctone{\lwRYodo/\lwEps}\% for \ours{} and \pctone{\lwCostRNoCheck/\lwEps}\% for the larger search.
\end{itemize}
\noindent Checking the runner-up of that larger search changes its success rate by less than one point.

Holding still has a lower error correlation with the leader than Newt's own candidates.
Newt's own candidates include an MPPI plan and the action of its policy, and both are trained with the world model.
At each decision one of the two is the leader, and the other has an error correlation of \msKapXaRun{}, against \msKapXaHold{} for holding still.

The error difference scales with one minus the error correlation (\cref{sec:theory}).
Only \pgfmathparse{1-\msKapXaRun}\pgfmathprintnumber[fixed,precision=3,fixed zerofill]{\pgfmathresult}{} of the summed squared errors of the two candidates remains in the error difference of Newt's other candidate.
For holding still, \pgfmathparse{1-\msKapXaHold}\pgfmathprintnumber[fixed,precision=3,fixed zerofill]{\pgfmathresult}{} remains, more than fifty times as much.
\ours{} checks the source with the lower error correlation first. Therefore, it gives the remaining check to holding still.

A single outside proposal that uses only the planner's observation already gives \ours{} its lead over random checking.
On the first group of Meta-World tasks, \ours{} with the 317M policy prior as its only outside proposal succeeds in \tvPriorRandMWa\% of episodes, against \tvYodoMWa\% with both outside proposals and \tvRandomMWa\% for random checking.

\begin{figure}[t]
\centering
\includegraphics[width=0.6\textwidth]{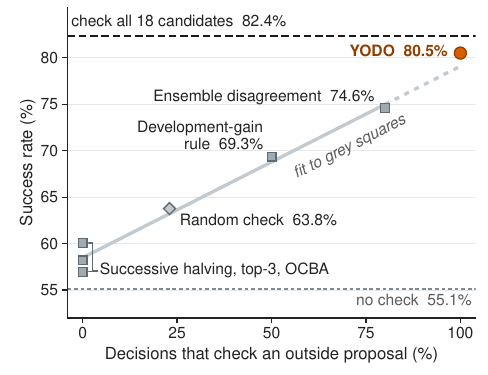}
\caption[Success grows with how often a rule checks an outside proposal]{\input{figures/fig_allocators_caption}}
\label{fig:allocators}
\end{figure}

\phantomsection\label{app:from-main-alloc}

Rules based on the uncertainty of the world model also stay below random checking in Kinetix.
Four further rules check the candidates whose outcome the world model is least sure of.
All four stay below random checking at one remaining check, at most \tvKinEntropy\% against \tvKinRandom\%, while \ours{} reaches \tvKinYodo\%.
The value of a check comes from the error difference between a candidate and the leader.
The uncertainty of the world model about a candidate carries little information about that error difference.
The table below gives every rule for Kinetix with one remaining check per decision, on the 480 test episodes of \cref{tab:main}.
The ensemble holds the base world model and its two retrained seeds; seed disagreement checks the rivals whose imagined scores vary most across the three, and its upper-confidence-bound variant those with the highest mean plus one standard deviation.
Flip probability combines event entropy with a margin ratio, the step between a candidate's draft and its first correction divided by the clearance of the corrected future from the nearest event boundary, calibrated on development data.
Event entropy and the two seed-disagreement rules spend fewer checks per decision than the others (last column). Hence, they differ from the equal-check protocol of \cref{tab:breadth}, where the ensemble-disagreement cell of Kinetix is left empty.

\begin{center}
\small
\textbf{Rules for one remaining check in Kinetix} (480 test episodes; success rate in \%; mean checks per decision, the leader's check included)\\[3pt]
\begin{tabular}{@{}lcc@{}}
\toprule
rule & success rate (\%) & checks per decision\\
\midrule
No check & \tvKinNoCheck & 0\\
Random checking, repeats of the leader skipped & \tvKinRandom & 2.0\\
Flip probability (margin ratio and event entropy) & \tvKinFlip & 2.0\\
Event entropy & \tvKinEntropy & 1.9\\
Seed disagreement \citep{lakshminarayanan2017simple} & \tvKinSeed & 1.8\\
Seed disagreement, upper confidence bound \citep{kalyanakrishnan2012pac} & \tvKinSeedUcb & 1.3\\
\ours{} & \tvKinYodo & 2.0\\
Check all (short-horizon check) & \tvKinCheckAll & 16\\
\bottomrule
\end{tabular}
\end{center}

\paragraph{Searching in the simulator.}
Searching directly in the simulator does worse than planning with the world model.
Three published planners search directly in the simulator: predictive sampling \citep{howell2022predictive}, DIAL-MPC \citep{xue2025dialmpc} and model-based diffusion \citep{pan2024mbd}.
Each planner is tuned on development starts.
Each planner stays below the world model without any check at every budget we gave it, up to the simulator steps of checking all 18 candidates (\cref{tab:directsim}).
A short search in the true dynamics lacks the value that the world model assigns beyond the horizon.
\ours{} keeps that value in the candidates it checks: the world model's long-horizon ranking produces the leader, and the simulator only checks a few candidates.
The world model is therefore still needed when a simulator is at hand.

\input{tables/tab_search}

The chosen route, eight waypoints after the start, is scored by its \emph{route error}.
The route error is the root-mean-square distance in centimeters between the waypoints of the chosen route and the corresponding points of the recorded route.
A lower error means that the chosen route stays closer to the route the robot actually drove.

The outside proposals are the routes of NoMaD \citep{sridhar2024nomad}, a navigation policy trained apart from both world models.
On its own, NoMaD has a route error of \nwmAloneAteCm{}\,cm, slightly worse than the official planner's \nwmPaperAteCm{}\,cm.
NoMaD's routes still help because the small NWM misjudges them in a different way from its own routes.

\begin{figure*}[t]
\centering
\includegraphics[width=\textwidth]{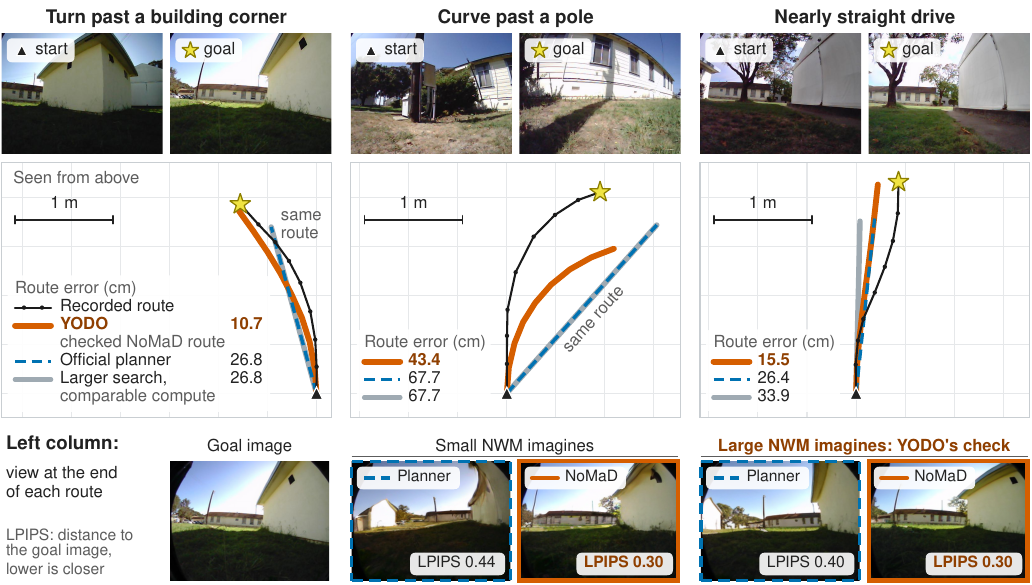}
\caption[On real recordings, the checked NoMaD routes that YODO chooses stay close to the recorded route]{\input{figures/fig_nwm_routes_caption}}
\label{fig:nwm-routes}
\end{figure*}

\ours{} chooses routes closer to the recorded route than the other rules do.
With one remaining check, the route error of \ours{} is \nwmYodoOneAteCm{}\,cm, and with two it is \nwmYodoTwoAteCm{}\,cm, both about a fifth below the official planner.
Against a larger search with comparable compute, \ours{} comes closer to the recorded route at \nwmYodoTwoVsSearchBetter{} of the \nwmPositions{} positions (\cref{tab:nwm,fig:nwm-routes}).

\ours{} keeps the lowest error at every budget.
The error of the larger search rises to \nwmSearchFourAteCm{}\,cm as the small NWM ranks more of its own candidates.

The order of sources also matters on these scenes.
A second test adds two more outside policies, ViNT \citep{shah2023vint} and GNM \citep{shah2023gnm}, and uses their five-waypoint routes for all three policies.
With one remaining check, checking the source with the lowest error correlation gives a route error \nwmFiveImagGainCm\,cm lower than checking the source with the best imagined score.
The route error is also \nwmFiveRandGainCm\,cm lower than with a random source order and \nwmFivePlannerGainCm\,cm lower than with the official planner.
All three differences are averages over 43 test positions.

The other rules check the small model's own routes with the same large-model rollouts.
The learned reranker comes closest to \ours{}, at \nwmRerankTwoAteCm{}\,cm with two remaining checks.
Ensemble disagreement checks the routes whose repeated imaginations by the small model disagree most.
Successive halving, OCBA and ensemble disagreement come close to the larger search.
Action diversity checks the planner's routes that differ most in their actions.
Random checking, top-$k$ and action diversity spend their checks on more of the small model's own routes, whose errors follow the leader's, and among more routes the one that the large NWM scores best more often carries the large NWM's own error.
With these rules, the route error ends higher than that of the official planner without checks (\cref{tab:nwm}).

\input{tables/tab_nwm}

\subsection{Decision records}
\label{app:moved-analysis}

Outside proposals have a lower error correlation than the planner's own candidates even at the same action distance from the leader.
In the range of action distances where both kinds of candidate are frequent (\kapBinOutsideTwoCount{} outside and \kapBinPlannerTwoCount{} own candidates), outside proposals have an error correlation of \rthree{\kapBinOutsideTwo}, against \rthree{\kapBinPlannerTwo} for the planner's own candidates.
The error correlation is lower for the outside proposals in each of the eight tasks.
Adding Gaussian noise of growing size to the leader's action moves a candidate smoothly from the range of the planner's own candidates toward that of the outside proposals.
The error correlation of the noisy candidate falls and its recovered fraction rises at every step (diamonds in \cref{fig:kappa-law}).

\noindent\textbf{Points of Figure~9.}
The 26 points of \cref{fig:kappa-law} are 26 combinations of a setting and a kind of candidate, measured on logged decisions of four world models on which every candidate of the menu was checked.
A point is placed at the error correlation $\hat\kappa$ of its kind of candidate with the leader (\cref{eq:kappa-main}) and at the decision-level recovered fraction of one check of that kind (\cref{app:moved-setup}).
The rows below list the points.
Where a row gives three values, they follow the order base, noisy-truth and held-out world for Kinetix and PushT, Cube and Reacher for LeWM.
\begin{center}
\footnotesize
\setlength{\tabcolsep}{4pt}
\begin{tabular}{@{}llccc@{}}
\toprule
setting & kind of candidate (symbol) & decisions & $\hat\kappa$ & recovered (\%)\\
\midrule
TD-MPC2 & runner-up (circle) & \lawTdDec & \lawk{\twKapTDRun} & \indShareTDRun\\
 & random other candidate (circle) & \lawTdDec & \lawk{\twKapTDRand} & \indShareTDRand\\
 & scripted controller (triangle) & \lawTdDec & \lawk{\twKapTDScr} & \indShareTDScr\\
 & 317M policy prior (triangle) & \lawTdDec & \lawk{\twKapTDPri} & \indShareTDPri\\
 & leader plus noise of \tdMidOneNoise, \tdMidTwoNoise, \tdMidThreeNoise, \tdMidFourNoise\ (diamonds) & \lawNoiseDec & \tdMidOneKappaR, \tdMidTwoKappaR, \tdMidThreeKappaR, \tdMidFourKappaR & \tdMidOneSharePct, \tdMidTwoSharePct, \tdMidThreeSharePct, \tdMidFourSharePct\\
JEPA-WM & runner-up (circle) & \lawJwDec & \lawk{\twKapJWRun} & \indShareJWRun\\
 & random other candidate (circle) & \lawJwDec & \lawk{\twKapJWRand} & \indShareJWRand\\
Kinetix & hand-built candidate (circles) & \lawKinOwnDecBase, \lawKinOwnDecNoisy, \lawKinOwnDecHold & \lawk{\lawKinOwnKapBase}, \lawk{\lawKinOwnKapNoisy}, \lawk{\lawKinOwnKapHold} & \pctz{\lawKinOwnShareBase}, \pctz{\lawKinOwnShareNoisy}, \pctz{\lawKinOwnShareHold}\\
 & public policy (triangles) & \lawKinPubDecBase, \lawKinPubDecNoisy, \lawKinPubDecHold & \lawk{\lawKinPubKapBase}, \lawk{\lawKinPubKapNoisy}, \lawk{\lawKinPubKapHold} & \pctz{\lawKinPubShareBase}, \pctz{\lawKinPubShareNoisy}, \pctz{\lawKinPubShareHold}\\
 & repeats of the leader (circle) & --- & 1 & 0\\
LeWM & runner-up (circles) & \lawLwDecPushT, \lawLwDecCube, \lawLwDecReacher & \lawk{\visKapPushTSecond}, \lawk{\visKapCubeSecond}, \lawk{\visKapReacherSecond} & \pctz{\visMechPushTSecondRecover}, \pctz{\visMechCubeSecondRecover}, \pctz{\visMechReacherSecondRecover}\\
 & nearest candidate (circles) & \lawLwDecPushT, \lawLwDecCube, \lawLwDecReacher & \lawk{\visKapPushTNear}, \lawk{\visKapCubeNear}, \lawk{\visKapReacherNear} & \pctz{\visMechPushTNearRecover}, \pctz{\visMechCubeNearRecover}, \pctz{\visMechReacherNearRecover}\\
 & DINO-WM's plan (triangles) & \lawLwDecPushT, \lawLwDecCube, \lawLwDecReacher & \lawk{\visKapPushTExternal}, \lawk{\visKapCubeExternal}, \lawk{\visKapReacherExternal} & \pctz{\visMechPushTExternalRecover}, \pctz{\visMechCubeExternalRecover}, \pctz{\visMechReacherExternalRecover}\\
\bottomrule
\end{tabular}
\end{center}
The runner-up is the candidate with the second-highest imagined score, and the random other candidate is an equal-weight average over all candidates except the leader and its repeats.
In LeWM, the nearest candidate is the planner's candidate whose action is closest to the leader's, with each action dimension scaled by its spread over the decision's candidates.
The repeats of the leader share its error and recover nothing. For this reason, they form one point at $(1,0)$ for the three Kinetix worlds.

The decisions come from different record sets.
The TD-MPC2 points use \lawTdDec{} decisions of six episodes on assembly and push-wall, with the leader that the first check of \ours{} takes, a three-step horizon and discounts $1$, $0.95$ and $0.9025$.
The JEPA-WM points use \lawJwDec{} decisions of the Meta-World reaching runs in which every candidate was checked.
The Kinetix points use the development records of the three worlds (four evaluation keys on the 24 layouts).
The LeWM points use the decisions of the main-table runs that left a complete menu; starts that succeed at the first step leave none.

The four diamonds perturb the TD-MPC2 leader that the first check of \ours{} takes.
Independent Gaussian noise of standard deviation $\sigma$ is added to each of the four action components that Meta-World uses, at each of the three control steps, and the action is clipped to $[-1,1]$.
The noisy candidates were scored on \lawNoiseDec{} development decisions (\lawNoiseEps{} episodes on the eight tasks of group 1), with the 18 original candidates as the reference menu.
We tried \lawNoiseGridN{} sizes from \lawNoiseGridLo{} to \lawNoiseGridHi{} and kept the four whose error correlations lie closest to \lawNoiseTargets{}: $\sigma=\tdMidOneNoise$, $\tdMidTwoNoise$, $\tdMidThreeNoise$ and $\tdMidFourNoise$.
The sizes were chosen on the same decisions that the points use.

\noindent\textbf{Fit.}
The curve of \cref{fig:kappa-law} is the least-squares non-increasing step function through the 26 points, each with weight 1, found by pooling adjacent points that violate the order.
Each pooled block is placed at the mean $\hat\kappa$ and mean recovered fraction of its points, neighbouring blocks are joined by straight lines, and the curve stays flat beyond the first and last block.
The curve stays within five percentage points of \lawFitLevel\% up to $\hat\kappa=\lawFitKnee$ and then falls to \lawFitAtA\% at $0.74$, \lawFitAtB\% at $0.87$ and \lawFitAtC\% at $0.97$, and to 0 at $1$.

\phantomsection\label{app:waste-more}
The same split between the planner's own candidates and outside proposals appears when the world models plan from pixels.
The pixel world model JEPA-WM \citep{terver2025jepawm} concentrates its CEM candidates as tightly as TD-MPC2 does, and its runner-up has an error correlation of \twKapJWRun{}.
LeWM, which also plans from pixels, shows the split on PushT, Cube and Reacher.
Over the three tasks, the error correlations and the recovered fractions range as follows.

\begin{itemize}
\item The LeWM runner-up has an error correlation of \visKapSecondLo--\visKapSecondHi{} and recovers \visRecSecondLo--\visRecSecondHi\% of the check-all gain with one check.
\item DINO-WM's plan has an error correlation of \visKapExternalLo--\visKapExternalHi{} and recovers \visRecExternalLo--\visRecExternalHi\%.
\end{itemize}

On the \visDevStartsAll{} development starts that fix the order of \ours{}, DINO-WM's plan also has the lower error correlation in each task.
Pooled over the three tasks, the values are \visDevKapAllExternalR{} for DINO-WM's plan and \visDevKapAllSecondR{} for the runner-up.

\noindent\textbf{The seven sources.}
The seven sources of the first Meta-World group are the scripted controller, five policy priors of public TD-MPC2 models and the planner's runner-up.
The scripted controller is Meta-World's own scripted policy applied to the planner's observation, with Gaussian action noise fixed per task on development starts (\cref{app:prot-tdmpc}).
The five priors are the policy heads of the released multi-task TD-MPC2 models trained on the 80 tasks, with \sevenPriorSizes{} parameters; the 5M prior belongs to the planning model, and the set holds every released size.
The runner-up is the candidate with the second-highest imagined score among the 16 candidates of the planner.
Each source proposes a plan as long as the check, three control steps.
The main-table setting of the group uses two of the seven sources, the scripted controller and the 317M prior.

\begin{figure}[t]
\centering
\includegraphics[width=0.6\textwidth]{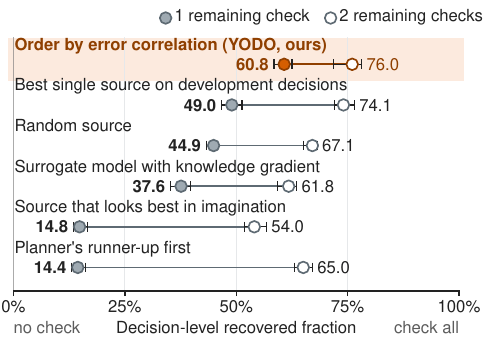}
\caption[With seven sources, the order by error correlation recovers the most]{\input{figures/fig_sevensource_caption}}
\label{fig:sevensource}
\end{figure}

On the test decisions, checking the source with the lowest error correlation recovers the largest fraction of the check-all gain.
The fraction exceeds that of the single best source chosen on development decisions and that of a random source (\cref{fig:sevensource}).
The order in \cref{fig:sevensource} and in \cref{fig:seven-source} of the main text is estimated from ten development starts per task and recovers \msoStabTenPct\%.
Fewer starts give a weaker order: estimated from the first two starts per task, it recovers \msoStabTwoPct\%, above the \rone{\msoFigRandomOne}\% of a random source and level with the \rone{\msoFigAloneOne}\% of the best single development source, and from five starts \msoStabFivePct\% (\cref{app:kappa-est}).
The source whose candidates look best in imagination recovers as little as the runner-up, because a high imagined score often reflects an error shared with the leader.

A surrogate model, as used in multi-source optimization, recovers less than checking a random source.
We fit a Gaussian process to the imagination errors of the development decisions and, at each decision, check the candidate with the largest knowledge gradient \citep{frazier2009knowledge}.
With one remaining check, the surrogate recovers \rone{\surKGKGOne}\%, against \rone{\msoFigRandomOne}\% for a random source and \rone{\surKGTaskKappaOne}\% for the order by error correlation; the numbers for two remaining checks are in \cref{fig:sevensource}.

\begin{figure*}[t]
\centering
\includegraphics[width=\textwidth]{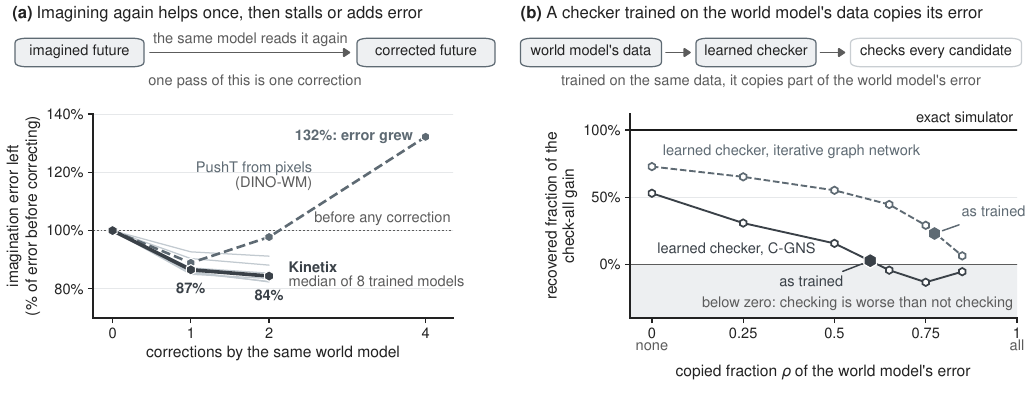}
\caption[Imagining again and a checker trained on the world model's data repeat the world model's error]{\input{figures/fig_waste_caption}}
\label{fig:waste}
\label{fig:waste-reread}
\label{fig:waste-menu}
\label{fig:waste-checker}
\end{figure*}

\paragraph{Further correction passes.}
A second correction pass removes little more error and changes no choice.
The corollary on repeated correction passes (\cref{cor:ind-reread}) predicts both results.
Across \mechEightWorlds{} training variants of the graph world model, the first pass removes \mechTrustAllSmallFirstDrop--\mechTrustDraftOnlyFirstDrop\% of the imagination error (\cref{fig:waste}a).

A second pass removes only \srMseLo--\srMseHi\% more error and does not improve the choice of the planner.
In none of the \mechEightWorlds{} variants does a second pass pick the candidate with the best checked score more often than the first pass.
With DINO-WM on PushT, a second pass does not improve the choice either.
The second pass leaves the imagined T-block where the first pass put it, while the real push turns the block (\cref{fig:reread-pusht}).
Further passes raise the error (\cref{fig:waste}a).

\phantomsection\label{app:from-main-reread}
Extra passes also fail to help in closed-loop control.
In Kinetix, the first correction adds \swFirstGainLo{} to \swFirstGainHi{} successes over the uncorrected model in each configuration.
A further pass changes no configuration by more than \swRereadMaxAbs{} episodes.

\paragraph{Learned checkers and rerankers.}
A learned checker or reranker trained on the world model's data copies the world model's error.
The gain of checking falls with the copied fraction (\cref{sec:waste-checker}).
To test this, we trained two learned contact simulators, C-GNS \citep{rubanova2022constraint} and an iterative graph network, on the same data as the world model.
For each trained checker, we split its measured error into the part that follows the world model's error and the rest, and recombine the two parts with weight $\rho$ at a fixed total error size.
As $\rho$ rises, the gain that the checker recovers falls (\cref{fig:waste}b).
An exact simulator copies none of the world model's error.

Shuffling the learned checker's errors among the candidates of a decision removes the part copied from the world model.
Each candidate then carries the error of another candidate, which no longer lines up with the world model's error on that candidate.
With this shuffled checker, checking helps again in closed-loop Kinetix.
The shuffled-checker test uses its own planner configuration. This means that its no-check success differs from \cref{tab:breadth}.
The success rates of this test are:

\begin{itemize}
\item Checking every candidate with C-GNS succeeds in \pctone{\fidCgnsAll/480}\% of the episodes, fewer than the \pctone{\instrCgnsNone/480}\% reached without any check.
\item Checking every candidate with the shuffled checker succeeds in \pctone{\fidCgnsShufAll/480}\%.
\end{itemize}

The learned reranker has the same limitation when it chooses what to check.
The inputs of the reranker are what the world model computes for each candidate.
On development decisions, the one outside proposal is rarely the single candidate with the largest gain among several hundred. As a result, the reranker learns to rank outside proposals low.
On Reacher, the reranker ranks DINO-WM's plan below another candidate in all 225 test decisions, at a median rank of 222, while \ours{} checks that plan every time and succeeds on 17 more starts.

\subsection{Qualitative results}
\label{app:moved-qual}

\ours{} succeeds on starts where the best other method fails, by checking an outside proposal at the first decision where the two rules differ.
In \cref{fig:samestart}, we follow two such test starts, with the same number of checks for both rules.
There, the learned reranker on PushT and ensemble disagreement on XArm6 check the leader and further candidates of the planner.
The planner's further candidates fail or, on XArm6, score no better than the leader.
\ours{} checks the leader and an outside proposal, finds that the outside proposal does better and executes it.
The two runs diverge from that step.

The same pattern appears within single decisions on OGBench Cube and on ManiSkill3.
\Cref{fig:teaser} shows one decision on OGBench Cube.
Run in the simulator, LeWM's leader and its runner-up both drop the cube, and of the 302 candidates only the plan of DINO-WM places it on the goal.
On ManiSkill3 with the XArm6 arm, \ours{} checks the hold-still script next to the leader at every step (\cref{fig:holdstill}).

\phantomsection\label{app:from-main-qual}
On Wall, the two outside proposals turn more failures of the leader into successes than all of the planner's own candidates would.
The CEM leader and its runner-up imagine nearly the same route, and both overshoot the goal.
The MPPI plan, an outside proposal, stops at the goal.
Across the \wallEps{} test starts, \ours{} succeeds on \qualWallGain{} starts on which the planner without checks fails.
On \qualWallSwap{} of them, \ours{} replaces a failing leader with the MPPI plan.

Most of the leader's failures on Wall cannot be fixed by any of the planner's own candidates.
Across the same starts, the leader that \ours{} checks fails at \wallRescueLeaderFailed{} of them.
At \wallRescueAllPlannerFailed{} of these starts, all 300 of the planner's own candidates fail as well.

The two outside proposals succeed on \wallRescueExternal{} of the leader's failures, and checking all of the planner's own candidates would succeed on \wallRescuePlanner{}.
The no-check row of \cref{tab:breadth} executes the planner's mean plan (\cref{sec:setting}), which fails at \wallRescueNoCheckMeanFailed{} starts.

\subsection{Ablation}
\label{app:moved-ablation}

On LeWM decision records, only checking outside proposals first raises the recovered fraction.
Each decision has one check besides the leader's, and adding random checking or skipping repeats leaves the recovered fraction unchanged.
The decision records give the decision-level recovered fraction, whose values are lower than the success-based ones of \cref{sec:results}.
The decision-level recovered fraction rises from \pctz{\visAblPushTSkipRepeat}\% to \pctz{\visAblPushTExternalFirst}\% on PushT, from \pctz{\visAblCubeSkipRepeat}\% to \pctz{\visAblCubeExternalFirst}\% on Cube and from \pctz{\visAblReacherSkipRepeat}\% to \pctz{\visAblReacherExternalFirst}\% on Reacher.

Removing any part of \ours{} lowers the success rate.
The drop appears in every case of \cref{tab:ablation}.
The lower half of \cref{tab:ablation} removes one part of \ours{} at a time.
Without the world model's ranking (Kinetix), the checker compares the public policy's outside proposal with a random candidate.
Without the checker (Meta-World), the world model ranks the outside proposals by imagined score.
Without the error correlation, the order follows the development gain of each rank position.
On development starts, the development-gain rule records the average gain of checking the $k$-th ranked own candidate and of checking each outside proposal, and at test time it checks the entries with the largest recorded gain.
On Meta-World, the development-gain rule checks an outside proposal in only \alDevProp\% of decisions (\cref{fig:allocators}).

\subsection{Inexact checkers}
\label{app:moved-twins}

\paragraph{Noisy state for the checker.}
Every position from which the checker starts carries Gaussian noise with a standard deviation of 0.5\,cm per axis.
\Cref{tab:noise-check} gives each of the eight Meta-World tasks.
On the same starts, \ours{} alone succeeds on \noiseCkAllVsRandomWins{} starts where random checking fails and fails on \noiseCkAllVsRandomLosses{} where random checking succeeds; against ensemble disagreement the counts are \noiseCkAllVsEnsembleWins{} and \noiseCkAllVsEnsembleLosses{}.

\begin{table}[h]
\centering
\small
\caption{\textbf{With half a centimeter of noise on the state the checker starts from, \ours{} stays ahead on Meta-World.} Successes out of ten test starts per task; all four methods in one batch on the same starts, the planner without checks run in the same batch.}
\label{tab:noise-check}
\begin{tabular}{lcccc}
\toprule
Task & \ours{} & Ensemble disagreement & Random checking & No check\\
\midrule
assembly & \noiseCkAssemblyYodo & \noiseCkAssemblyEnsemble & \noiseCkAssemblyRandom & \noiseCkAssemblyUnchecked\\
button press & \noiseCkButtonYodo & \noiseCkButtonEnsemble & \noiseCkButtonRandom & \noiseCkButtonUnchecked\\
pick place wall & \noiseCkPickWallYodo & \noiseCkPickWallEnsemble & \noiseCkPickWallRandom & \noiseCkPickWallUnchecked\\
push wall & \noiseCkPushWallYodo & \noiseCkPushWallEnsemble & \noiseCkPushWallRandom & \noiseCkPushWallUnchecked\\
push & \noiseCkPushYodo & \noiseCkPushEnsemble & \noiseCkPushRandom & \noiseCkPushUnchecked\\
pick out of hole & \noiseCkPickHoleYodo & \noiseCkPickHoleEnsemble & \noiseCkPickHoleRandom & \noiseCkPickHoleUnchecked\\
drawer close & \noiseCkDrawerYodo & \noiseCkDrawerEnsemble & \noiseCkDrawerRandom & \noiseCkDrawerUnchecked\\
window close & \noiseCkWindowYodo & \noiseCkWindowEnsemble & \noiseCkWindowRandom & \noiseCkWindowUnchecked\\
\midrule
Total & \textbf{\noiseCkAllYodo} & \noiseCkAllEnsemble & \noiseCkAllRandom & \noiseCkAllUnchecked\\
\bottomrule
\end{tabular}
\end{table}

\paragraph{State estimated from images.}
On Reacher, a small network trained on development episodes reads the joint angles and velocities of the arm from the planner's image, and the checker starts each check from this estimate.
On the \lewmEstN{} test starts of \cref{tab:breadth}, \ours{} succeeds on \lewmEstOursN{} (\lewmEstOursPct\%), the learned reranker on \lewmEstRerankN{}, random checking on \lewmEstRandomN{} and the planner without checks on \lewmEstDirectN{}.
On the same starts, \ours{} alone succeeds on \lewmEstRerankGain{} starts where the learned reranker fails and fails on \lewmEstRerankLoss{} where it succeeds.
These runs use their own launch script; the planner without checks gives the same outcome on every start as in \cref{tab:breadth}, where the checker starts from the true state.

The estimator is a two-layer perceptron on the fixed \lewmEstEmbDim{}-dimensional LeWM embedding of the image: \lewmEstHidden{} hidden units with a GELU activation, and six outputs, the sine and cosine of each joint angle and the standardized angular velocities.
The LeWM weights stay fixed, and the perceptron is trained for \lewmEstEpochs{} epochs with AdamW (learning rate $10^{-3}$, weight decay $10^{-3}$) on \lewmEstFramesPerEp{} evenly spaced frames from each of the \lewmEstEps{} development episodes of the Reacher dataset.
The checker starts from the estimated angles and velocities and from the goal angles estimated from the goal image.
On a split of the same episodes into \lewmEstSplitTrainEps{} for training (\lewmEstSplitTrainFrames{} frames) and \lewmEstSplitHeldEps{} held out (\lewmEstSplitHeldFrames{} frames), the median angle error on the held-out frames is \lewmEstMedAngOne{} rad for the first joint and \lewmEstMedAngTwo{} rad for the second, and the mean is \lewmEstMeanAngOne{} and \lewmEstMeanAngTwo{} rad, since a few frames are wrong by up to about $\pi$.
Both joint angles are within $0.05$ rad on \pctz{\lewmEstBothSmall}\% of the held-out frames.
The median angular-velocity error is \lewmEstMedVelOne{} and \lewmEstMedVelTwo{}\,rad/s, because one image does not fix the velocity.
The runs of the table use the estimator trained on all \lewmEstEps{} development episodes.

\begin{figure*}[t]
\centering
\includegraphics[width=\textwidth]{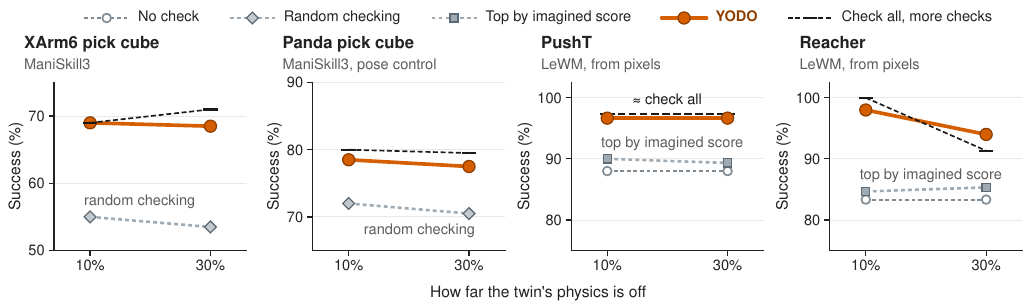}
\caption[With an inexact twin as the checker, YODO stays ahead]{\input{figures/fig_twin_caption}}
\label{fig:twin}
\end{figure*}

\ours{} remains better than random checking when the checker is an inexact digital twin.
A real robot would have an inexact twin. Consequently, \cref{fig:twin} replaces the simulator by twins with wrong physics or noisy state.
In every panel of \cref{fig:twin}, \ours{} stays above random checking and above the top-$k$ rule, both of which make as many checks per decision.
\ours{} also stays close to checking every candidate with the twin.
The twins of ManiSkill3 pick cube have friction and density off by 10\% or 30\%.
LeWM's twins raise the mass of the T-block on PushT by 10\% or 30\% and lower its rotational inertia by the same fraction; on Reacher they lower the masses and inertias of the links and raise the joint damping by 10\% or 30\%. A check runs in the twin, and the executed action runs in the original environment.

The lead of \ours{} over random checking holds on the XArm6 arm at the larger physics offset.
At a 30\% offset, \ours{} succeeds on \msTwXaPhysThirtyYodoPct\% of the \msEps{} starts against \msTwXaPhysThirtyRandPct\% for random checking.

\ours{} also keeps its lead over random checking with the Kinetix twins.
In Kinetix, the twins have friction and density off by 10\% or 30\%, or 1\% noise on the state set in the twin.
With one remaining check, \ours{} succeeds on \twinFormalPhysicalTenViewOneOursPct\%, \twinFormalPhysicalThirtyViewOneOursPct\% and \twinFormalStateNoiseOneViewOneOursPct\% of the 480 Kinetix episodes with these three twins, against \twinFormalPhysicalTenViewOneRandomPct\%, \twinFormalPhysicalThirtyViewOneRandomPct\% and \twinFormalStateNoiseOneViewOneRandomPct\% for random checking.

An inexact twin only has to rank the few checked candidates, the leader and the outside proposals, in the right order.
The Kinetix twins order \pctz{\dtOrdLo}--\pctz{\dtOrdHi}\% of the decisive comparisons the same way as the exact simulator (\cref{tab:twin}).
A decisive comparison involves two candidates whose true scores differ clearly.

\ours{} stays ahead of random checking across checkers from an exact simulator to a larger world model.
The range combines the twins with the larger checker of \cref{tab:breadth} and the large NWM of \cref{tab:nwm}.

\subsection{Computational cost}
\label{app:moved-cost}

Apart from the outside proposals, \ours{} adds no world-model computation.
\ours{} also needs only a fraction of the checks of checking everything (\cref{fig:cost}).
In Kinetix, every rule uses the same \oursCalls{} forward passes of the world model per decision.
At one remaining check, \ours{} uses \evCheckShareOne\% of the checks of checking everything.

Choosing which candidates to check adds no measurable time.
On Meta-World assembly, a decision with two remaining checks takes \simTimeOursTwoS{}\,s under \ours{}, \simTimeRerankTwoS{}\,s under the learned reranker and \simTimeHalvingTwoS{}\,s under successive halving (medians over 200 decisions per rule on two development starts); this timing run is separate from the one of \cref{app:prot-cost}. Therefore, the absolute times of the two runs differ.
On the first Meta-World group, a decision takes \tdTimeENoneMs{}\,ms without checks and \tdTimeEYodoMs{}\,ms under \ours{} (\cref{app:prot-cost}); the three checks of \ours{} account for \tdTimeEThreeChecksMs{}\,ms of the difference, and random checking makes the same three checks per decision at about \tdTimeECheckMs{}\,ms each.

A larger search with the same world-model calls stays below \ours{}.
The extra candidates of the larger search come from the same world model and repeat its error (\cref{sec:waste}).
When the outside proposal is another world model's plan, the calls of that model count as well.
On PushT, Cube and Reacher, \ours{} makes \lwCostPForwards{} world-model calls per decision for LeWM's planning and DINO-WM's plan together.
The larger LeWM search of \cref{app:moved-results} uses the same number of calls, and checking its runner-up changes its success rate by at most one start in 150.

The outside proposal adds its own running time, the main cost of \ours{} when the outside proposal is another world model's plan.
DINO-WM's plan takes \lwCostPExternalSeconds{}\,s per decision on PushT, against \lwCostPNoCheckSeconds{}\,s for the larger LeWM search with equal world-model calls.
Under a tight time budget, a cheaper outside proposal, such as a script or a policy, is preferable.

A larger LeWM search with at least the running time of \ours{} still stays below \ours{} on PushT.
With \wallEqRounds{} search rounds, each decision of the larger search takes longer than a decision of \ours{} with DINO-WM's plan (\cref{app:prot-cost}).
Over the \wallEqStarts{} test starts, the larger search succeeds on \wallEqLargeSuccess{} and \ours{} on \wallEqYodoSuccess{}.

In Kinetix, a rule can also skip the world model and check candidates in the simulator only.
The cheapest such rule that reaches the success of \ours{} at two checks needs \costFreeChecksOne{} checks.
In place of the extra simulator checks, \ours{} spends \oursCalls{} forward passes of the world model. Hence, \ours{} is cheaper as soon as one check costs more than \costBreakOne{} forward passes (\cref{app:prot-cost}).

\subsection{Closed-loop Kinetix control}
\label{sec:pays}

\begin{table}[t]
\centering
\caption{\textbf{Closed-loop Kinetix control at one remaining check, every row from one controller.} Successes of 480 per world (recovered fraction of the all-check gain); checks include the leader's, and every row chooses among the candidates it checked. Random check (random look, repeats skipped; the strongest baseline): rivals whose imagined score differs from the leader's; whole menu: rivals from all non-leaders, repeats included; \ours{}: the outside proposal, then rivals within one event weight of the leader at random; the last row: episodes \ours{} gains and loses against the random check, summed over the 24 layouts of each world. Bold: best of the rows shown. The worlds are the training variants of \cref{app:prot-repro}; the first two served development, and held-out ran once with the rule locked.}
\label{tab:main}
\small
\setlength{\tabcolsep}{2.2pt}
\resizebox{\ifdim\width>\columnwidth\columnwidth\else\width\fi}{!}{%
\begin{tabular}{@{}lcccc@{}}
\toprule
Rule & checks & base & noisy-truth & held-out\\
\midrule
no check & 0 & \evBaseNone & \evNoisyNone & \evHoldNone\\
random check: random look, repeats skipped & 2 & \evBaseDedupROne\,{\scriptsize(\evBaseRecDedupROne)} & \evNoisyDedupROne\,{\scriptsize(\evNoisyRecDedupROne)} & \evHoldDedupROne\,{\scriptsize(\evHoldRecDedupROne)}\\
random look, whole menu & 2 & \evBaseRandOne\,{\scriptsize(\evBaseRecRandOne)} & \evNoisyRandOne\,{\scriptsize(\evNoisyRecRandOne)} & \evHoldRandOne\,{\scriptsize(\evHoldRecRandOne)}\\
\ours{} & 2 & \textbf{\evBaseSlOne}\,{\scriptsize(\evBaseRecSlOne)} & \textbf{\evNoisySlOne}\,{\scriptsize(\evNoisyRecSlOne)} & \textbf{\evHoldSlOne}\,{\scriptsize(\evHoldRecSlOne)}\\
\ours{} vs.\ random check, per-layout gains / losses summed over layouts & 2 & {\scriptsize $+$\evBaseSlOneVsDedupROneGain\ / $-$\evBaseSlOneVsDedupROneLoss} & {\scriptsize $+$\evNoisySlOneVsDedupROneGain\ / $-$\evNoisySlOneVsDedupROneLoss} & {\scriptsize $+$\evHoldSlOneVsDedupROneGain\ / $-$\evHoldSlOneVsDedupROneLoss}\\
\midrule
all checked & 16 & \evBaseAll & \evNoisyAll & \evHoldAll\\
\bottomrule
\end{tabular}}
\end{table}

The random check is the strongest baseline, and \ours{} leads it at one remaining check in the base, noisy-truth and held-out worlds.
With one remaining check \ours{} recovers \evSumRecSlOnePct\% of the all-check gain and the random check \evSumRecDedupROnePct\%.
A random look over the whole menu spends checks on repeats of the leader, and recovers \evSumRecRandOnePct\% and \evSumRecRandTwoPct\%; it stays in \cref{tab:main} as one row.

\subsection{Choosing only among checked candidates}
\label{app:res-checked}

Each controller of \cref{tab:main} was copied once with a single switch for the final choice and run twice per rule and world, once choosing among checked candidates only and once over checked and imagined scores together; menu, checks, world model and keys are the same, and on a one-layout, one-key replay the checked copy takes the original controller's action at every step.
\Cref{tab:app-checked} shows the mixed choice losing episodes in every cell, under both the event-dominant and the geometry readout.
This is the optimizer's curse \citep{smith2006optimizer}: an unchecked rival wins a mixed choice exactly when its imagination errs upward by more than its true deficit.

\begin{table}[h]
\centering
\caption{\textbf{Final choice switched alone} (successes of 480, checked / mixed). Each row uses one controller copy; only the set over which the final maximum is taken differs. The checked column is that copy's own rerun of the rule; its controller build and random draws differ from \cref{tab:main}. For this reason, only comparisons within a row are made (\cref{app:prot-code}). The worlds are defined in \cref{app:prot-repro}; the last column is the base world under the geometry readout.}
\label{tab:app-checked}
\small
\setlength{\tabcolsep}{3pt}
\resizebox{\ifdim\width>\columnwidth\columnwidth\else\width\fi}{!}{%
\begin{tabular}{@{}lccccc@{}}
\toprule
rule & base & action-contrast & noisy-truth & held-out & base, geometry\\
\midrule
random look, 2 checks & 287 / 285 & 322 / 307 & 297 / 259 & 324 / 296 & 355 / 339\\
\ours{}, 2 checks & -- & -- & -- & 374 / 343 & 380 / 350\\
\ours{}, 3 checks & -- & 373 / 360 & 390 / 359 & 393 / 370 & 401 / 380\\
\bottomrule
\end{tabular}}
\end{table}

\subsection{Competitors and learned instruments}
\label{app:res-comp}

\begin{table}[h]
\centering
\caption{\textbf{Parts, instruments and competitors} (base world, geometry readout, successes of 480). World calls: world-model calls per decision; checks: mean per decision, leader included. Rows with the exact simulator are the reference a check can reach. Here \ours{} checks the leader and the public policy's proposal, and only the leader when the proposal leads (\geoPropLeadPct\% of decisions).}
\label{tab:budget}
\small
\setlength{\tabcolsep}{3pt}
\resizebox{\ifdim\width>\columnwidth\columnwidth\else\width\fi}{!}{%
\begin{tabular}{@{}lcccc@{}}
\toprule
Rule & instrument & checks & world calls & success\\
\midrule
no check & -- & 0 & \oursCalls & \geoNone\\
random, choice among checked & exact & 2 & \oursCalls & \geoRandOne\\
random, choice among checked & exact & 3 & \oursCalls & \geoRandTwo\\
\ours{}, leader and proposal & exact & \geoSlOneChecks & \oursCalls & \geoSlOne\\
all checked & exact & 16 & \oursCalls & \geoAll\\
\midrule
C-GNS planner, 80 candidates & -- & 0 & \compCalls & \compCgns\\
iterative graph planner, 80 candidates & -- & 0 & \compCalls & \compIgn\\
\bottomrule
\end{tabular}}
\end{table}

\begin{table}[h]
\centering
\caption{\textbf{Competitors that plan with their own learned simulators} (base world, geometry readout). The two planners read 80 structured candidates; calls are their own model calls as logged. The last row checks all 16 candidates of our menu with the exact simulator.}
\label{tab:app-comp}
\small
\begin{tabular}{@{}lcccc@{}}
\toprule
& successes of 480 & world calls per decision & wall-clock (s) & checks\\
\midrule
C-GNS planner, 80 candidates & \compCgns & \compCalls & \compCgnsSec & --\\
iterative graph planner, 80 candidates & \compIgn & \compCalls & \compIgnSec & --\\
\midrule

exact simulator as instrument, all checked & \geoAll{} & \oursCalls & -- & 16\\
\bottomrule
\end{tabular}
\end{table}

\Cref{tab:budget,tab:app-comp} list the instruments and competitors of the base world under the geometry readout. With one remaining check, \ours{} reaches \geoSlOne{} when the exact simulator checks. When noise is added to each checked score at a scale of 1, 4 and 16 median development margins, it reaches \oursNoiseOne{}, \oursNoiseFour{} and \oursNoiseSixteen{}; one margin is the median true score gap of a comparison on development decisions.
Our world model reading the same 80-candidate menu without checks reaches \menuEightyNone{}. This means that menu width explains part of the competitors' \compCgns{} and \compIgn{}.

\paragraph{Digital twins.} The checker is the simulator with every layout's friction and density drawn off by 10\% or 30\%, or with Gaussian noise of 1\% of each state's scale on the restored state. As a result, its rollouts err as a calibrated but imperfect twin would (base world, 480 episodes each, \cref{tab:twin}). Every rule keeps its gain over no check. The \ours{} columns record an earlier version whose fallback, after the outside proposals, checked the planner's candidates in menu order; the final \ours{}, run on the same three twins with one remaining check, succeeds on \twinFormalPhysicalTenViewOneOursSuccess{}, \twinFormalPhysicalThirtyViewOneOursSuccess{} and \twinFormalStateNoiseOneViewOneOursSuccess{} episodes, against \twinFormalPhysicalTenViewOneRandomSuccess{}, \twinFormalPhysicalThirtyViewOneRandomSuccess{} and \twinFormalStateNoiseOneViewOneRandomSuccess{} for random checking that skips repeats in the same runs (\cref{app:moved-twins}, which also describes the ManiSkill3 and LeWM twins). Random checking that skips repeated candidates reaches 342--352 with one remaining check and 394--402 with two, at or above this earlier YODO in two of the three twins ($\dagger$ in \cref{tab:twin}).

\begin{table}[h]
\centering
\caption{\textbf{Digital twins as the instrument} (base world; successes of 480). Ordered: fraction of decisive comparisons the twin orders as the exact simulator does. Checks per decision in parentheses; random, no repeats: random checking that skips repeated candidates; YODO with the earlier menu-order fallback; \dmark: at or above YODO with the same checks.}
\label{tab:twin}
\small
\setlength{\tabcolsep}{2pt}
\resizebox{\ifdim\width>\columnwidth\columnwidth\else\width\fi}{!}{%
\begin{tabular}{@{}lccccccccc@{}}
\toprule
twin & ordered & none & random (2) & random (3) & \shortstack{random,\\no repeats (2)} & \shortstack{random,\\no repeats (3)} & \ours{} (2) & \ours{} (3) & all (16)\\
\midrule
friction, density $\pm$10\% & 0.95 & 244 & 294 & 339 & 352 & 402\dmark & 353 & 392 & 422\\
friction, density $\pm$30\% & 0.88 & 244 & 294 & 329 & 350\dmark & 400\dmark & 337 & 381 & 429\\
state noise 1\% & 0.93 & 242 & 284 & 321 & 342 & 394 & 356 & 400 & 414\\
\bottomrule
\end{tabular}}
\end{table}

\subsection{Seven sources in closed loop}
\label{app:seven-closed}

\Cref{fig:sevensource} orders seven sources on recorded decisions.
We also ran the order in closed loop on 320 new test starts of the same eight Meta-World tasks (40 per task), with the seven sources in the menu and the leader plus two further checks per decision; successive halving spends the same simulator steps on 5, 3 and 1 candidates with shorter rollouts (\cref{tab:seven-closed}).
Successive halving and the learned reranker succeed more often than the order by error correlation ($\dagger$ in \cref{tab:seven-closed}).
Most of the difference comes from assembly and pick-out-of-hole, where the error correlation of a source barely ranks the gain of its single check on development decisions. Consequently, the order spends the second check on a source that recovers little.
Two variants of the order, one that ranks a source by the imagined gap of its candidate and one that ranks the second source by its error correlation with the first checked one, change the total by $+11$ and $-9$ successes.

\begin{table}[h]
\centering
\caption{\textbf{Seven sources in closed loop} (TD-MPC2, eight Meta-World tasks, 320 new test starts; successes). Every rule checks the leader and two further candidates per decision, except successive halving, which spends the same simulator steps on 5, 3 and 1 candidates. \dmark: at or above \ours{}.}
\label{tab:seven-closed}
\small
\begin{tabular}{@{}lc@{}}
\toprule
rule & successes of 320\\
\midrule
\ours{}, order by error correlation & \ubSevenNewShared\\
\ours{}, order by imagined gap & \ubSevenNewGap\\
\ours{}, second source by error correlation with the first & \ubSevenNewConditional\\
Learned reranker \citep{nakamoto2024steering} & \ubSevenNewLearned\dmark\\
Successive halving \citep{karnin2013almost} & \ubSevenNewHalving\dmark\\
\bottomrule
\end{tabular}
\end{table}

\paragraph{Outside source against the planner's runner-up.}
The whole-episode comparison in \cref{sec:analysis} of the main text comes from a separate closed-loop run on \msoClCount{} test starts of the same eight tasks, with one remaining check per decision after the leader's.
Checking the outside source with the lowest error correlation succeeds on \msoClOtherSourceSuccess{} starts, a random outside source also on 237, the outside source with the best imagined score on 234 and the MPPI runner-up on \msoClPlannerSuccess{}; the planner without the further check succeeds on 178.
Start by start, the outside source succeeds where the runner-up fails on \msoClOtherVsPlannerWins{} starts and fails where the runner-up succeeds on \msoClOtherVsPlannerLosses{} (one-sided sign test, $p=3\times10^{-10}$).
Among outside sources, the order by error correlation and a random order tie in this run, each succeeding on 40 starts where the other fails.

\subsection{Two hard Meta-World tasks}
\label{app:res-mwfour}
\ours{} leads every checking rule on two hard Meta-World tasks, dial turn and plate slide side (\cref{tab:mwfour}).
The planner is the TD-MPC2 multitask model of \cref{tab:breadth}, and each task has 100 test starts.
Every rule checks the leader and two further candidates per decision.
The outside proposals are a noisy scripted controller and a multitask policy prior, of 1M parameters on dial turn and 48M on plate slide side.
On plate slide side, \ours{} succeeds on \mwFourSideYodo{} starts, against \mwFourSideRerank{} for the strongest other rule, the learned reranker, and \mwFourSideAll{} for checking every candidate.
On dial turn, \ours{} succeeds on \mwFourDialYodo{} starts, against \mwFourDialDisagreement{} for ensemble disagreement.

Per start, \ours{} alone solves \mwFourSideRerankWin{} starts on plate slide side and the learned reranker alone solves \mwFourSideRerankLoss{}.
On dial turn the counts are \mwFourDialDisagreementWin{} and \mwFourDialDisagreementLoss{} against ensemble disagreement, and the bootstrap interval of the difference in success rate over common starts runs from $-1$ to $10$ points; on plate slide side it runs from $12$ to $32$ points.
On dial turn the noisy script alone also succeeds on \mwFourDialScript{} starts, the same count as \ours{}.

The two tasks and their check horizons were fixed on 20 development starts per task by a rule written before the test runs.
The rule kept tasks that are hard for the planner without checks and on which \ours{} leads the strongest rule on development starts.
For dial turn it chose the horizon with the largest development lead among 3, 6 and 12 steps, the shorter on ties, which gave 12 steps; plate slide side uses 3 steps.
Unlike \cref{tab:breadth}, a tie in checked score keeps the leader, whereas the main table also compares the distance to the goal.

\input{tables/tab_mwfour}

\subsection{ManiSkill3 Panda: a boundary}
\label{app:res-panda}
On the Panda arm of ManiSkill3 pick cube, under position control and under pose control, the best rules equal or pass \ours{}, and these two columns set the boundary of the comparison in \cref{tab:breadth}.
Newt's 20M world model plans with MPPI at one eighth of its official sampling budget; the menu holds the planner's two candidates and a hold-still script that commands zero motion, a check restores the true simulator state and rolls the candidate out for four steps, and every rule makes two checks per decision, the leader included, on \msEps{} test episodes per column (\cref{tab:panda-boundary}).
Successive halving reaches \msPaSH{} and \msPeSH{} successes against \msPaYodo{} and \msPeYodo{} for \ours{}, and ensemble disagreement reaches \msPaVH{} and \msPeVH{}.

\input{tables/tab_panda}

\paragraph{Boundary of the comparison.}
The planner offers only two candidates here, and four simulator steps already tell a good plan from a bad one; a rule that looks at all three candidates, such as successive halving, then equals or passes \ours{}.
With the elite menu of up to 10 candidates, \ours{} also stays below the strongest other rule: \msPaEliteYodo{} against \msPaEliteSH{} successes for successive halving under position control, and \msPeEliteYodo{} against \msPeEliteTopk{} for top-$k$ under pose control, of \msEps{} episodes each.

\subsection{Limitations}
\label{app:moved-conclusion}

\ours{} works within four limits, and two of them concern the checker.
First, \ours{} needs a checker whose errors differ from the world model's.
A simulator, a digital twin or a larger model meets this condition, and checks from short rollouts on the real system are a natural next step.
A learned checker has errors of its own, and each additional check gives those errors another chance to favor a worse route; on recorded navigation, the error of \ours{} rises slightly with more remaining checks (\cref{tab:nwm}).
Second, a check starts from a state estimate that may be noisy.
A noisy state estimate can make a check underrate a good plan and favor a cautious one.
Averaging checks over the noise, or switching away from the leader only when the checked gain exceeds a margin, addresses this case.

The other two limits concern where a check can help.
Third, a check helps only where a decision can still change.
When nearly every candidate already succeeds, or none can, there is little for a check to improve.
When the planner offers only a few candidates that a short check already separates, the checking rules perform alike; on the ManiSkill3 Panda arm, with two candidates, successive halving and ensemble disagreement equal or exceed \ours{} (\cref{app:res-panda}).
Planners that keep more diverse candidates could increase the number of decisions where a check helps.
Fourth, outside proposals add less when the errors of the planner's own candidates already differ from the leader's.
In a hand-built set of candidates, whose errors differ from one another, outside proposals add less beyond skipping repeats and choosing among checked candidates.
Proposal sources that reach the leader's quality on more decisions would help most.

%% file: figures/fig_reread_pusht_caption.tex
\textbf{From pixels, a second correction pass barely moves the imagined T-block, while the real T-block ends elsewhere.}
DINO-WM on PushT, one test episode: the leader's final frame at three replanning steps, decoded with DINO-WM's released decoder and enlarged around the T-block.
Each bar compares the two futures shown in the row above the bar, as the mean squared distance between their DINO-WM latents over the leaders of \pushReadLeaders{} replanning steps; green T: goal; blue dot: pusher.%

%% file: figures/fig_samestart_caption.tex
\textbf{From the same start, the best other rule checks the planner's own candidates and fails, while \ours{} checks an outside proposal and succeeds.}
Each row is one test start with the same number of checks for both rules, PushT with LeWM and ManiSkill3 XArm6 with Newt; the outside proposal is DINO-WM's plan on PushT and the hold-still script on XArm6.
On XArm6 every checked candidate reaches the goal within the four simulated steps of a check, and each rule executes the one with the higher checked score, the return over those four steps.%

%% file: figures/fig_cost_caption.tex
\textbf{Checking a sixth of the candidates recovers most of the gain of checking all of them.}
First group of eight Meta-World tasks (the planner's 16 candidates and 2 outside proposals); the horizontal axis skips 4 to 17 checks.
\ours{} checks the leader and the scripted controller at two checks and adds the 317M policy prior at three; random checking skips repeats of the leader; ensemble disagreement, with TD-MPC2's value heads as members, is the best published rule of \cref{fig:allocators}.%

%% file: figures/fig_allocators_caption.tex
\textbf{Success grows with how often a rule checks an outside proposal.}
First group of eight Meta-World tasks (\tdEEps{} test starts; the planner's 16 candidates and 2 outside proposals); every rule chooses three candidates to check, with the same checker and the same final choice among the checked candidates.
\ours{} checks the leader and both outside proposals; the three published rules at 0\% rank the planner's candidates (OCBA: optimal computing budget allocation); the development-gain rule checks the rank positions that gained most on the development starts; ensemble disagreement uses TD-MPC2's value heads.
Grey line: least-squares fit to the five grey squares.%

%% file: tables/tab_search.tex
\begin{table}[t]
\centering
\caption{\textbf{At the same simulator steps, checking with the world model beats searching in the simulator.} Meta-World, 8 tasks, success rate (\%) on 323 test starts. Three published planners search directly in the simulator, each tuned on development starts; with 6 times the simulator steps of \ours{} they stay below \ours{} and below the world model without any check. Bold: best in each column (ties are all bold); --: not run.}
\label{tab:directsim}
\footnotesize
\setlength{\tabcolsep}{4pt}
\begin{tabular}{lcccc}
\toprule
 & \multicolumn{4}{c}{simulator steps per decision}\\
\cmidrule(l){2-5}
Method & 0 & 18 & 36 & 108\\
 & {\scriptsize\textcolor{randc}{(0 checks)}} & {\scriptsize\textcolor{randc}{(3 checks)}} & {\scriptsize\textcolor{randc}{(6 checks)}} & {\scriptsize\textcolor{randc}{(18 checks)}}\\
\midrule
\multicolumn{5}{l}{\scriptsize\itshape Search in the simulator}\\
Predictive sampling \citep{howell2022predictive} & -- & 23.8 & \textbf{27.6} & 34.7\\
DIAL-MPC \citep{xue2025dialmpc} & -- & 18.6 & 25.1 & 30.0\\
Model-based diffusion \citep{pan2024mbd} & -- & 18.0 & \textbf{27.6} & 36.2\\
\midrule
\multicolumn{5}{l}{\scriptsize\itshape World model + checks}\\
No check & 55.1 & -- & -- & --\\
Random checking & -- & 63.8 & -- & --\\
\rowcolor{oursbg}\ours{} (ours) & -- & \textbf{80.5} & -- & --\\
Check all (short-horizon check) & -- & -- & -- & \textbf{82.4}\\
\bottomrule
\end{tabular}
\end{table}

%% file: figures/fig_nwm_routes_caption.tex
\textbf{On real recordings, the checked NoMaD routes that \ours{} chooses stay close to the recorded route, and at the building corner both NWMs imagine the chosen route ending at the goal view.}
Three held-out RECON positions, one per column. Top: the start and goal images.
Middle: routes seen from above, from the start (triangle) to the goal (star); black is the recorded route, blue dashed the official planner of the small NWM, grey a larger search with comparable compute, and orange the NoMaD route that \ours{} chooses after the large NWM checks it. The boxes give the route error in centimeters (\cref{tab:nwm}).
Bottom, left column only: the goal image and the view that each NWM imagines at the end of the planner's route (blue dashed frame) and of the chosen NoMaD route (orange frame).
At the end of the planner's route both NWMs show only a strip of the white building at the image edge, and at the end of the NoMaD route both show it on the right, as in the goal image.
The official planner chooses among its own candidates, which do not include NoMaD's routes.
The number in each image is the LPIPS distance \citep{zhang2018unreasonable} to the goal image, the score that the planner and the check use; it is 0 for identical images. As a result, lower is closer. Each image shows one rollout; the planner and the check rank routes by the mean over three rollouts.%

%% file: tables/tab_nwm.tex
\begin{table}[t]
\centering
\caption{\textbf{On recorded real-world navigation, checking NoMaD's routes gives a lower route error than a larger search with comparable compute.}
RECON \citep{shah2021rapid}, 54 held-out positions; route error, the root-mean-square distance between the eight waypoints of the chosen route and the recorded trajectory, in centimeters (lower is better).
The small NWM imagines and the large NWM checks; columns give the remaining checks after the leader. With more remaining checks, the large NWM compares more routes, and its own errors decide the winner more often. Therefore, the route error of \ours{} rises slightly.
The larger search uses the compute of the leader's check and the remaining checks for more candidates of the small model; \ours{} uses about a fifth more, because the small model also scores NoMaD's routes. All other rows use the same large-model rollouts as \ours{}. Ensemble disagreement checks the routes whose repeated imaginations by the small model disagree most, and action diversity the routes that differ most in their actions. Bold: lowest error in each column; grey: a reference outside the comparison; --: not applicable.}
\label{tab:nwm}
\footnotesize
\setlength{\tabcolsep}{5pt}
\begin{tabular}{lcccc}
\toprule
 & \multicolumn{4}{c}{remaining checks per decision}\\
\cmidrule(l){2-5}
Method & 0 & 1 & 2 & 4\\
\midrule
Official planner, no check \citep{bar2025navigation} & \textbf{\nwmPaperAteCm} & -- & -- & --\\
Larger search, comparable compute & -- & \nwmSearchOneAteCm & \nwmSearchTwoAteCm & \nwmSearchFourAteCm\\
Random checking & -- & \nwmRandOneAteCm & \nwmRandTwoAteCm & \nwmRandFourAteCm\\
Top-$k$ by imagined score & -- & \nwmTopkOneAteCm & \nwmTopkTwoAteCm & \nwmTopkFourAteCm\\
Successive halving \citep{karnin2013almost} & -- & \nwmShOneAteCm & \nwmShTwoAteCm & \nwmShFourAteCm\\
OCBA \citep{chen2000simulation} & -- & \nwmOcbaOneAteCm & \nwmOcbaTwoAteCm & \nwmOcbaFourAteCm\\
Ensemble disagreement & -- & \nwmEnsOneAteCm & \nwmEnsTwoAteCm & \nwmEnsFourAteCm\\
Action diversity & -- & \nwmDivOneAteCm & \nwmDivTwoAteCm & \nwmDivFourAteCm\\
Learned reranker \citep{nakamoto2024steering} & -- & \nwmRerankOneAteCm & \nwmRerankTwoAteCm & \nwmRerankFourAteCm\\
\rowcolor{oursbg}\ours{} (ours) & -- & \textbf{\nwmYodoOneAteCm} & \textbf{\nwmYodoTwoAteCm} & \textbf{\nwmYodoFourAteCm}\\
\midrule
\textcolor{randc}{NoMaD alone \citep{sridhar2024nomad}} & \textcolor{randc}{\nwmAloneAteCm} & -- & -- & --\\
\bottomrule
\end{tabular}
\end{table}

%% file: figures/fig_sevensource_caption.tex
\textbf{With seven sources and one remaining check, the order by error correlation recovers the most, and the source that looks best in imagination recovers about a quarter as much.}
Recorded decisions of TD-MPC2 on eight Meta-World tasks (323 test starts); each row is a rule for which source to check, and a remaining check simulates one candidate besides the leader. Rows are sorted by the result with one remaining check.
Filled dots: one remaining check; open dots: two remaining checks. Decision-level recovered fraction (gain in checked score): no check 0\%, check all 100\%; lines: 95\% intervals. Closed-loop results on new test starts: \cref{app:seven-closed}.%

%% file: figures/fig_waste_caption.tex
\textbf{Imagining again (a) and a checker trained on the world model's data (b) both repeat the world model's error, as the runner-up of \cref{fig:kappa-law} does.}
(a)~Error left in the imagined future after each correction pass, as a percentage of the error before any pass. The Kinetix curves flatten after the first pass, and the DINO-WM error grows again from the second pass on. Thin grey lines: \mechEightWorlds{} trained Kinetix models; thick line: their median; dashed line: DINO-WM on PushT, measured at 0, 1, 2 and 4 passes.
(b)~Recovered fraction of the check-all gain when a learned checker checks every candidate. We vary only the copied fraction $\rho$, the share of the world model's error contained in the checker's error, and keep the checker's total error fixed. Below zero, checking is worse than not checking. Small open points: the checkers of this sweep; large filled points: C-GNS (constraint-based graph network simulator~\citep{rubanova2022constraint}) and an iterative graph network as trained.%

%% file: figures/fig_twin_caption.tex
\textbf{With a digital twin whose physics is off by 10\% or 30\% as the checker, \ours{} stays ahead of random checking and of the top-$k$ rule, in 3D and from pixels.}
Each panel gives the success rate in the true simulator when the twin checks the candidates; look at the orange line staying above the grey ones.
ManiSkill3 pick cube (XArm6 and Panda): the twin's friction and density are off; PushT: the twin's block is heavier; Reacher: the twin's links are lighter and its joints more damped.
Grey diamonds: random checking (ManiSkill3 panels); grey squares: the top-$k$ rule by imagined score (pixel panels), each with as many checks as \ours{}; open circles: no check; black dashed: checking every candidate with the same twin. Each vertical axis spans at least 25 points and starts at a different value.%

%% file: tables/tab_mwfour.tex
\begin{table}[h]
\centering
\caption{\textbf{Two hard Meta-World tasks} (TD-MPC2, 100 test starts per task; successes). Every rule checks the leader and two further candidates per decision; successive halving spends the same simulator steps. \dmark: at or above \ours{}.}
\label{tab:mwfour}
\small
\begin{tabular}{@{}lcc@{}}
\toprule
rule & dial turn & plate slide side\\
\midrule
No check & \mwFourDialBase & \mwFourSideBase\\
Random checking & \mwFourDialRandom & \mwFourSideRandom\\
Top-$k$ by imagined score & \mwFourDialTop & \mwFourSideTop\\
Successive halving \citep{karnin2013almost} & \mwFourDialHalving & \mwFourSideHalving\\
OCBA \citep{chen2000simulation} & \mwFourDialBudget & \mwFourSideBudget\\
Ensemble disagreement & \mwFourDialDisagreement & \mwFourSideDisagreement\\
Action diversity & \mwFourDialDiversity & \mwFourSideDiversity\\
Learned reranker \citep{nakamoto2024steering} & \mwFourDialRerank & \mwFourSideRerank\\
\ours{} & \textbf{\mwFourDialYodo} & \textbf{\mwFourSideYodo}\\
\midrule
Check all (reference) & \mwFourDialAll & \mwFourSideAll\\
Policy prior alone (reference) & \mwFourDialPrior & \mwFourSidePrior\\
Noisy script alone (reference) & \mwFourDialScript\dmark & \mwFourSideScript\\
\bottomrule
\end{tabular}
\end{table}

%% file: tables/tab_panda.tex
\begin{table}[h]
\centering
\caption{\textbf{On the Panda arm, successive halving and ensemble disagreement equal or pass \ours{}, and with the elite menu \ours{} stays below the strongest other rule.} Success rate (\%) on 200 test starts per column, ManiSkill3 pick cube with Newt's 20M world model, two checks per decision with the leader included, four simulator steps per check. Upper block: the planner's two candidates and the hold-still script, shared by all rules of a column. Lower block: elite menu of up to 10 candidates per decision, with \ours{} and the strongest other rule of each column. Bold: best; underline: second best; grey rows are references outside the comparison; \dmark: at or above \ours{} with the same checks.}
\label{tab:panda-boundary}
\footnotesize
\setlength{\tabcolsep}{6pt}
\begin{tabular}{lcc}
\toprule
{\scriptsize\textcolor{randc}{world model}} & \multicolumn{2}{c}{{\scriptsize\textcolor{randc}{Newt}}}\\
 & \multicolumn{2}{c}{\scriptsize ManiSkill3 pick cube, Panda}\\
\cmidrule(lr){2-3}
 & {\scriptsize position control} & {\scriptsize pose control}\\
{\scriptsize\textcolor{randc}{checks per decision}} & {\scriptsize\textcolor{randc}{2}} & {\scriptsize\textcolor{randc}{2}}\\
{\scriptsize\textcolor{randc}{candidates per decision}} & {\scriptsize\textcolor{randc}{3}} & {\scriptsize\textcolor{randc}{3}}\\
{\scriptsize\textcolor{randc}{test starts}} & {\scriptsize\textcolor{randc}{200}} & {\scriptsize\textcolor{randc}{200}}\\
\midrule
No check (planner as is) & 86.0 & 74.0\\
\textcolor{randc}{Outside proposal alone (no world model)} & \textcolor{randc}{0.5} & \textcolor{randc}{0.0}\\
\midrule
\multicolumn{3}{l}{\scriptsize\itshape Same number of checks as \ours{}}\\
Random checking & 82.0 & 71.5\\
Top-$k$ by imagined score \citep{bai2026visualpatchworld} & 80.0 & 70.0\\
Successive halving \citep{karnin2013almost} & \textbf{90.0}\dmark{} & \textbf{81.5}\dmark{}\\
OCBA \citep{chen2000simulation} & 86.0 & 74.0\\
Ensemble disagreement \citep{hansen2024tdmpc2,lakshminarayanan2017simple} & \underline{88.5}\dmark{} & \underline{80.0}\dmark{}\\
Learned reranker \citep{nakamoto2024steering} & 85.0 & 76.5\\
\midrule
\rowcolor{oursbg}\ours{} (ours) & \underline{88.5} & 79.5\\
\midrule
\multicolumn{3}{l}{\scriptsize\itshape\textcolor{randc}{Reference rows: more checks, or no world model}}\\
\textcolor{randc}{Check all (short-horizon check)} & \textcolor{randc}{90.5} & \textcolor{randc}{81.0}\\
\midrule
\multicolumn{3}{l}{\scriptsize\itshape Elite menu, up to 10 candidates per decision}\\
\rowcolor{oursbg}\ours{} (ours) & 85.5 & 77.0\\
Strongest other rule & 93.0\dmark{} {\scriptsize\textcolor{randc}{(successive halving)}} & 83.5\dmark{} {\scriptsize\textcolor{randc}{(top-$k$)}}\\
\bottomrule
\end{tabular}
\end{table}

%% file: sections/H_related.tex
\section{Extended Related Work}
\label{app:related}

The paper asks where the checks of a world-model planner should go and with which checker.
We place prior work along the five streams of world-model efficiency, then discuss the family of systems that propose with a policy and score with a model, world models used as checkers, the theory of selection, and contemporaneous work.

\paragraph{Cheaper models.}
One stream makes imagination itself cheaper, for example by training autoregressive video diffusion to generate in few steps and in real time \citep{huang2025selfforcing}.
A cheaper model lowers the cost of imagining every candidate; where the checks should go is the question of this paper.

\paragraph{Policies in place of search.}
Model-based agents amortize planning into an actor trained in imagination \citep{hafner2023dreamerv3} or combine a learned value with short-horizon search \citep{hansen2024tdmpc2,schrittwieser2020mastering}, and probabilistic ensembles plan by sampling \citep{chua2018deep}.
These agents spend test-time computation on horizon and width; the policy they learn is also a natural independent source of proposals.

\paragraph{Better planners.}
Planners search a learned model with the cross-entropy method \citep{rubinstein1999cross}, MPPI \citep{williams2017information} or gradients, in the feature space of a fixed pretrained visual encoder \citep{zhou2024dinowm} or with joint-embedding predictive world models \citep{terver2025jepawm}.
More search with a learned model can lower returns \citep{hamrick2021role}, which is one face of the gap between model accuracy and decision quality; latent world models choose reliably only for targets near the end of their imagined rollout \citep{planninglimits2026}.
Learned contact simulators spend computation on message-passing steps and solver iterations \citep{sanchezgonzalez2020learning,rubanova2022constraint}; they are our competitors over a wider menu and our learned checkers. Planning from pixels with a learned video or latent model goes back to visual foresight and PlaNet \citep{finn2017deep,hafner2019planet}; the checks studied here sit on top of any such planner's menu.

\paragraph{More test-time computation by looking again.}
Iterative amortized inference refines a posterior by repeated encoder steps \citep{marino2018iterative}; deep equilibrium models solve for the fixed point of one layer \citep{bai2019deep}; adaptive computation time and learned halting let a network choose how many steps to spend \citep{graves2016adaptive,banino2021pondernet}.
In world models, iterative controllers refine imagined plans \citep{leplanner2026} and weight-tied recursion refines latent predictions \citep{deepjepa2026}.
Looped World Models go further and treat iterative latent depth as a scaling axis for world simulation, separate from model size and data, with depth adapted to each step \citep{lu2026looped}.
Our measurements concern re-reading a finished imagination: in our worlds repeated reads leave the error unchanged or raise it, and a further read shares nearly all of its error with the previous one (\cref{cor:ind-reread}).
In language models, self-correction without outside feedback degrades \citep{huang2024cannot}, self-improvement is governed by the gap between generating and checking \citep{song2024mind}, and models fix errors attributed to others far more readily than their own \citep{tsui2025selfcorrection}.

\paragraph{Thinking on demand.}
A meta-reasoning agent can learn when to plan and when to act reactively from a policy's uncertainty \citep{labiosa2026when}, and a lightweight checking module lets a world action model compare its imagined future with real observations during execution and decide whether to continue the plan or replan \citep{ffdc2026}.
These choices are made across decisions; \ours{} decides which candidates to check inside one decision, and its per-decision budget is the place where the two meet (\cref{sec:method}).

\paragraph{Propose with a policy, score with a model.}
A growing family of robot systems samples actions from a policy, scores them with a learned model and executes the best.
Navigation world models simulate trajectories sampled from an external policy or planned from scratch and rank them by whether the imagined observations reach the goal \citep{bar2025navigation}.
Predictive world models trained on demonstrations and exploration order the action proposals of a fixed diffusion policy \citep{qi2025inference}.
Value-guided policy steering re-ranks a generalist policy's candidate actions with an offline value function \citep{nakamoto2024steering}.
FOREWARN predicts the latent future of each candidate plan and lets a vision-language model, aligned to those latents, judge the outcomes \citep{wu2025foresight}.
DreamSteer samples action sequences from a vision-language-action policy and from motion primitives, predicts their outcomes with a latent world model and executes the one a value model prefers \citep{cui2026dreamsteer}.
Each takes the maximum of learned scores, where the optimizer's curse applies \citep{smith2006optimizer}: the chosen score is biased upward, and a candidate whose imagination errs upward wins.
Whenever some candidates are checked, the remedy is to choose only among the checked ones (\cref{app:res-checked}).
Imperfect world models are exploitable, ranking two policies opposite to the true dynamics, which is unavoidable over large policy sets \citep{bhamidipaty2026imperfect}.

\paragraph{The closest design.}
VisualPatchWorld fits an executable code world model by probing and plans with it inside model-predictive control; on contact-rich pushing it closes most of its remaining gap by checking a shortlist of promising plans in a physics engine \citep{bai2026visualpatchworld}.
Its shortlist follows the model's own ranking.
\ours{} spends its first check on the proposal the model did not make, which \cref{thm:ind-formal}(i) motivates: a check gains only through the error that the checked candidate does not share with the leader, and the planner's own candidates near the leader share most of it (\cref{prop:ind-disp}).

\paragraph{World models as checkers.}
Action-conditioned video world models now serve as stand-ins for the real world when evaluating robot policies: WorldGym rolls policies out in an autoregressive video model and scores them with a vision-language model \citep{quevedo2025worldgym}; Ctrl-World ranks generalist policies with a multi-view controllable world model \citep{guo2025ctrlworld}; a Veo-based simulator predicts how Gemini Robotics policies rank under nominal and out-of-distribution conditions and exposes unsafe behavior through red teaming \citep{geminirobotics2025veo}.
These checkers rank whole policies; \ours{} decides which candidates to check inside one decision.

\paragraph{Allocation, metareasoning and selection.}
Best-arm identification spends samples on arms whose confidence intervals overlap the leader's \citep{evendar2006action,kalyanakrishnan2012pac,kaufmann2016complexity}; ranking and selection allocates a simulation budget among alternatives \citep{chen2000simulation,frazier2008knowledge}, selects within an indifference zone \citep{bechhofer1954single,kim2001fully}, makes the final choice from second-stage samples \citep{rinott1978two}, orders replications by their value of information \citep{chick2001new} and values correlated alternatives jointly \citep{frazier2009knowledge}; multi-information-source optimization combines cheap biased sources with an expensive accurate one \citep{poloczek2017multi}, the structure of a world model with an instrument; greedy allocation is within $1-1/e$ of the best allocation for monotone submodular objectives, fixed or adaptive \citep{nemhauser1978analysis,golovin2011adaptive}; rational metareasoning spends computation by its value \citep{russell1991principles,hay2012selecting,howard1966information}; Pandora's rule orders inspections by reservation value \citep{weitzman1979optimal}; margin-based active learning queries points near a boundary \citep{tong2001support}; speculative decoding checks drafts with a larger model \citep{leviathan2023fast}; branch and bound prunes branches whose bound cannot beat the incumbent \citep{land1960automatic}.
\Cref{app:connections} states the connections to expected improvement, the knowledge gradient, forecast combination, ensembles, multi-source optimization and the optimizer's curse; the other families are cited for context. The choice among checked candidates is two-stage selection, and the gain of one check is the correlated knowledge gradient for one rival of the leader. At the root of a search tree, Gumbel MuZero samples actions without replacement from the policy prior and spends simulations by sequential halving, choosing only among the actions it visited \citep{danihelka2022gumbel}; metareasoning for tree search allocates rollouts by the simple regret of the final choice \citep{tolpin2012mcts}, and computation selection can itself be learned \citep{callaway2018learning}. These spend a budget of simulations among actions the planner already ranks; \ours{} asks which candidates the world model's own scores can rank, and orders its checks by the error correlation of the candidates' source.

\paragraph{Contemporaneous work.}
The following studies were made public on or after 2026-09-15; we cite and discuss them as contemporaneous.
Beyond Visual Quality samples candidate actions for world action models, imagines their outcomes and selects among them; an oracle selector would raise success from 68.9\% to 79.2\% in a same-state analysis, practical selectors based on visual quality, physical consistency, task progress or learned value recover little of it, and the selection opportunity is concentrated in few decisions \citep{wamplanning2026}.
Error correlation gives one account of both findings: candidates that share the leader's error rarely change the decision, and the model's own scores cannot single out the ones that do.
D-JEPA identifies a decision-local prediction gap, where a candidate forecast to land nearer the goal performs worse, and trains a latent world model on how candidate futures compare \citep{liu2026djepa}; this is a training-side answer to the gap that \ours{} addresses at test time.
Dual-Frontier acts on a world model only when the predicted advantage exceeds a certified bound on decision-relevant error and otherwise spends evidence on checking the model \citep{zhu2026dualfrontier}.
Best-of-N for world action models shows that estimating each candidate from a single run inflates the selectable gain, the selection bias the optimizer's curse names, and that in two of the world action models tested imagined futures carry outcome information about candidates with no detectable loss against real futures, information an existing value head leaves unused \citep{gao2026bestofn}.
This fits our results: our finding concerns what the model's own scores and error bounds can rule out, and theirs says a better readout of the same imagination can recover more, which points to training the first correction for decisions.
What a world model must distinguish for planning orders the information a representation must keep \citep{wei2026distinguish}.
The planning limits of latent world models show reliable choice only near the end of the imagined rollout \citep{planninglimits2026}, which the horizon condition of \cref{app:algorithms} states for the checker.

\paragraph{Objective mismatch.}
The likelihood of a dynamics model and the return of its planner can decouple \citep{lambert2020objective}, and aligning them remains open \citep{wei2024unified}.